\documentclass[]{jingdong}
\usepackage[utf8]{inputenc}
\usepackage[T1]{fontenc}
\usepackage{amsmath,amssymb}
\usepackage{array}
\usepackage{makecell}
\usepackage{adjustbox}
\usepackage{xspace}

\newcommand{\benchmark}{JoyBench\xspace}

\newcommand{\pizerofive}{\ensuremath{\pi_{0.5}}\xspace}
\newcommand{\groot}{GR00T-N1.7\xspace}
\newcommand{\gptastra}{GPT-6-Astra\xspace}

\DeclareRobustCommand{\todo}[1]{{\color{red}\bfseries\upshape TODO:\if\relax\detokenize{#1}\relax\else\ #1\fi}}

\titleformat*{\paragraph}{\normalfont\bffont\bfseries\sffamily\upshape\color{black}}

\title{JoyBench 1.0: A Benchmark and Paired Egocentric Dataset for Long-Horizon Robotic Manipulation}
\author{JoyBench Team}
\abstract{
Long-horizon robotic manipulation requires coordinating sequential interactions across diverse objects, evolving physical states, and multiple work areas, yet existing benchmarks rarely unify scalable, reproducible simulation with real-world egocentric human demonstrations. Leveraging JD Cloud's real-world scenarios and resources, we introduce \benchmark, a simulation benchmark paired with a large-scale egocentric dataset for long-horizon household manipulation. \benchmark defines 20 multistage tasks spanning fixed-base, single-room mobile, and cross-room mobile manipulation. To support scalable data generation and standardized benchmarking, we build FastSim, a unified multi-backend simulation platform backed by over 100 modeled household scenes and 4,000 annotated assets; FastSim automates layout generation, robot demonstration synthesis, and physics-based evaluation that jointly scores whole-task success, subgoal dependencies, and execution quality. Alongside simulation, \benchmark provides over 1,000 hours of annotated human egocentric demonstrations across 135 household task types, aligned with the benchmark through all 11 shared atomic actions. Evaluating \pizerofive and \groot policies alongside a closed-loop \gptastra agent reveals substantial headroom: the strongest baseline (\pizerofive) reaches only 15.1\% overall success rate, the agentic model excels at simple pick-and-place but struggles with precision-critical manipulation, and no method completes any mobile manipulation task. By bridging reproducible simulation with action-aligned human demonstrations, \benchmark establishes a foundation for studying egocentric-to-robot transfer in complex long-horizon manipulation. Homepage: \url{fastsim-benchmark.github.io/JoyBench}
}

\patchcmd{\mymaketitle}{\begin{tcolorbox}}
{
\noindent\begin{minipage}{\linewidth}
  \centering
  \includegraphics[width=\linewidth,height=9.0cm,keepaspectratio]{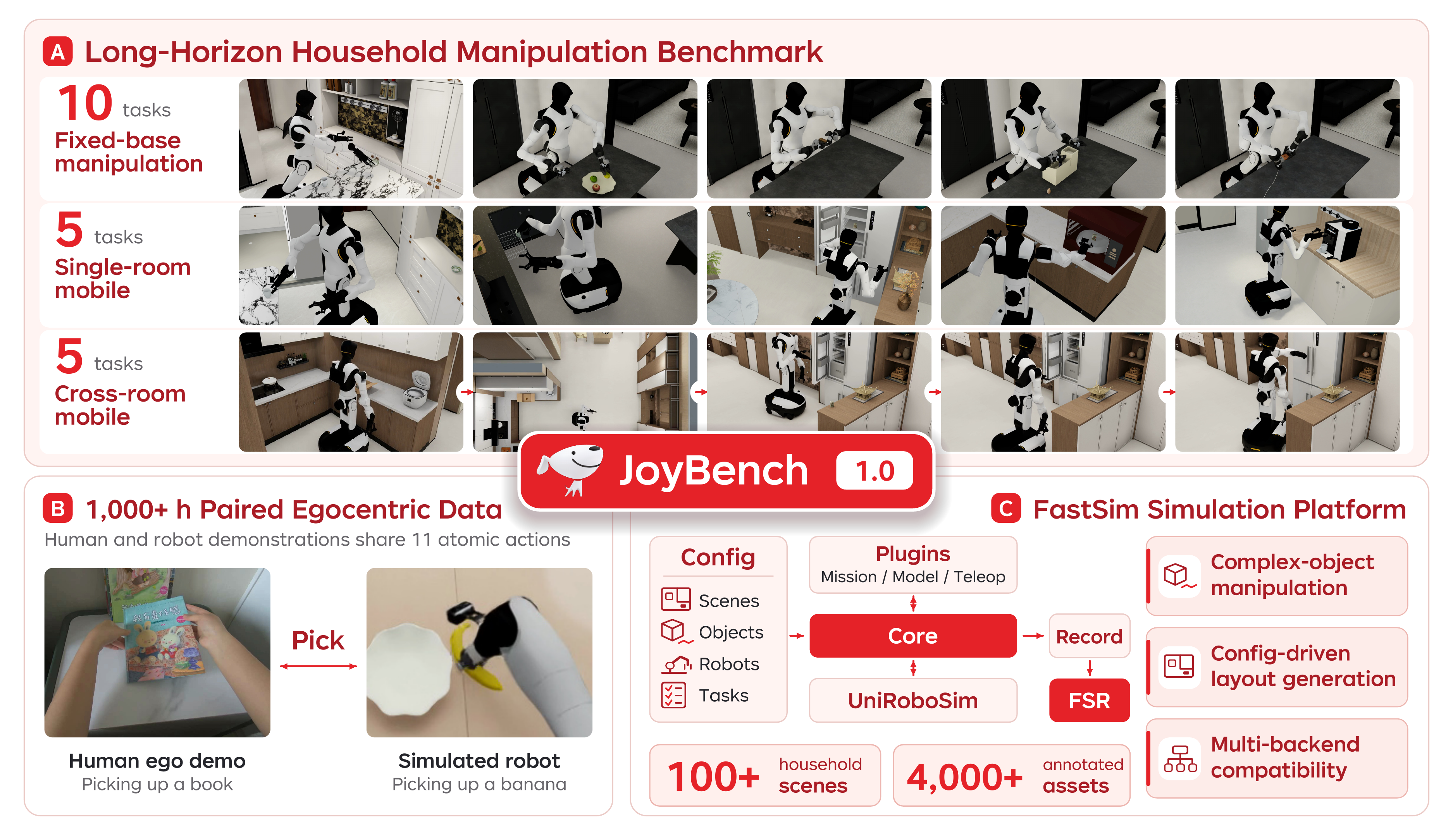}
  \captionsetup{font=footnotesize,skip=3pt}
  \captionof{figure}{JoyBench 1.0 combines a long-horizon household manipulation benchmark, paired human egocentric data, and FastSim for configurable data generation and evaluation. Panel B shows the pickup action in both demonstrations.}
  \label{fig:joybench-overview}
\end{minipage}\par
\begin{tcolorbox}}
{}{\PackageError{JoyBench}{Cannot insert the overview before the abstract}{Check the title layout in jingdong.cls.}}

\begin{document}
\maketitle
\clearpage
\section{Introduction}
\label{sec:introduction}

To complete complex tasks independently, robots often need to manipulate several objects in sequence toward a common goal, sometimes across multiple work areas~\cite{shridhar2020alfred,szot2021habitat2}. Long-horizon manipulation is challenging because one interaction can change the object states on which later actions depend, and in settings such as homes, differences in objects and layouts can change how the same goal is achieved~\cite{mees2022calvin,li2023behavior}. Learning long-horizon manipulation therefore calls for large demonstration datasets that preserve the links between actions and their outcomes within each task and capture how the same task is performed under different conditions~\cite{wang2023mimicplay,khazatsky2024droid}. Simulation platforms can systematically vary object configurations and spatial layouts, generate robot trajectories with observations and control actions at scale, and let different models execute tasks autonomously under consistent conditions~\cite{james2020rlbench,mandlekar2023mimicgen,nasiriany2024robocasa}. Human egocentric demonstrations capture how people organize and sequence these actions in diverse real-world environments without requiring a robot during collection~\cite{damen2018epickitchens,grauman2024egoexo4d}. Linking human demonstrations and simulated tasks through the basic actions they share makes it possible to study whether human experience transfers to robots on complete long-horizon tasks that combine those actions~\cite{wang2023mimicplay,kareer2024egomimic}.

RoboCasa365~\cite{nasiriany2026robocasa365} provides manipulation tasks and robot demonstrations in diverse simulated kitchens, while Ego4D~\cite{grauman2022ego4d} records everyday human activities from a first-person perspective in real environments. Drawing on JD Cloud's access to JD's diverse real-world scenarios across retail, logistics, industry, and home services, we focus on household task design and human demonstration collection. To study these two forms of experience in the context of specific robot tasks, we introduce \textbf{\benchmark}, a simulation benchmark for long-horizon robotic manipulation paired with human egocentric demonstrations. For a given task, researchers can use the companion \textbf{FastSim} platform to generate robot demonstrations and run manipulation policies, and use the task's atomic actions to identify human demonstrations that involve the relevant skills.

\benchmark comprises 20 long-horizon manipulation tasks, with 10 single-room fixed-base tasks, five single-room mobile tasks, and five cross-room mobile tasks. All three categories require the robot to establish and maintain the object states needed for subsequent interactions, and they differ in the spatial extent of those interactions. Even at a fixed coffee workstation, for example, the robot must place the cup under the spout and wait for dispensing to finish before retrieving it. In the mobile variants, the same goal spans multiple work areas, so the robot must also carry the cup to the coffee machine and keep it steady while delivering the prepared drink to its destination (Figure~\ref{fig:long-horizon-task}).

We developed \textbf{FastSim} to generate robot demonstrations for these multistage tasks at scale. \benchmark draws on a library of over 100 modeled household scenes and over 4,000 annotated simulation assets. Given a task configuration, FastSim screens object layouts and robot stations for compatibility with successive interactions, then uses motion planning, physical validation, and trajectory recording to generate complete demonstrations automatically from different initial conditions. The same task definitions support model evaluation, where an evaluator uses the interaction history and final physical state to assess whole-task success and execution quality separately.

The human egocentric dataset accompanying \benchmark contains \textbf{over 1,000 hours of demonstrations across 135 household task types}. Subtask annotations with temporal boundaries document how people organize the steps of an activity, and frame-by-frame pose estimates for both hands capture how they perform the interactions. Human demonstrations cover \textbf{all 11 atomic actions} used in the 20 simulation tasks (Table~\ref{tab:paired-data-statistics}). Pairing at the level of these actions gives researchers a common set of skills for studying whether pretraining on egocentric demonstrations transfers to robot manipulation~\cite{nair2023r3m,kareer2024egomimic}, even when humans and robots handle different objects and follow different trajectories.

We evaluate three methods on \benchmark. We fine-tune \pizerofive~\cite{pi2025pi05} and \groot~\cite{nvidia2026gr00t17} for each task using its simulated demonstrations, while the \gptastra~\cite{openai2026gpt6astra} agent calls robot-control tools in a closed loop guided by observations and execution feedback. The results indicate that both leading robot-specific models and agents built on general-purpose foundation models pretrained at scale still struggle to turn progress on individual steps into successful completion of complex, long-horizon household manipulation tasks.

\begin{samepage}
    Our work makes three contributions.
    \begin{itemize}
        \item \textbf{\benchmark, a diverse and challenging benchmark for long-horizon robotic manipulation,} provides 20 multistage tasks spanning fixed-base manipulation at a workstation and mobile manipulation within and across rooms. By coupling dependent subgoals with object states that must persist across interactions, it offers a rigorous test of a robot's ability to sustain progress toward complete household goals.
        \item \textbf{The FastSim simulation platform} integrates configuration-driven scene generation, automatic robot demonstration synthesis, and physics-based policy evaluation into a unified, scalable workflow under shared task definitions. A library of over 100 household scenes and over 4,000 annotated assets supports varied \benchmark task configurations, while an independent physical evaluator assesses both whole-task success and execution quality.
        \item \textbf{The large-scale, richly annotated human egocentric dataset paired with the simulation tasks} provides over 1,000 hours of real-world demonstrations across 135 household task types, covering all 11 atomic actions used in the benchmark. Fine-grained subtask annotations and frame-by-frame hand poses capture activity structure and interaction details, providing a substantial resource for studying the transfer of human experience to robots.
    \end{itemize}
\end{samepage}

\section{Related Work}
\label{sec:relatedwork}

\paragraph{Household benchmarks.}
Household benchmarks evaluate sustained interaction with objects and environments. ALFRED~\cite{shridhar2020alfred} studies instruction following through compositional household tasks, while BEHAVIOR~\cite{srivastava2022behavior} and BEHAVIOR-1K~\cite{li2023behavior} formalize everyday activities with explicit goals and physical interactions. RoboCasa~\cite{nasiriany2024robocasa} and RoboCasa365~\cite{nasiriany2026robocasa365} provide kitchen environments, atomic and composite tasks, and robot demonstration datasets. AI2-THOR~\cite{kolve2017ai2thor} provides interactive indoor environments. Habitat 2.0~\cite{szot2021habitat2} addresses mobile rearrangement, Habitat 3.0~\cite{puig2023habitat3} extends simulation to human--robot collaboration, and ManipulaTHOR~\cite{ehsani2021manipulathor} combines visual navigation with arm-based object manipulation. Manipulation suites emphasize task diversity, language-conditioned skill sequences, and transfer across tasks, as in RLBench~\cite{james2020rlbench}, CALVIN~\cite{mees2022calvin}, and LIBERO~\cite{liu2023libero}. RoboDojo~\cite{chen2026robodojo} provides manipulation evaluation in simulation and the real world.

However, the original AI2-THOR~\cite{kolve2017ai2thor} interface invokes object interactions through high-level APIs, while Habitat 2.0~\cite{szot2021habitat2} and ManipulaTHOR~\cite{ehsani2021manipulathor} use abstract grasp attachment rather than contact-based grasp formation. \benchmark provides a 20-task simulation suite with contact-based grasping, organized by fixed-base execution, movement within a room, and movement across rooms. Long-horizon household goals and dependent subgoals apply to all three categories. Table~\ref{tab:benchmark-comparison} compares support for manipulation with contact-based grasping, simulation backends, spatial coverage, and accompanying data resources of representative household benchmarks.

\begin{table}[!htbp]
    \centering
    \caption{Comparison with household robotics benchmarks.}
    \label{tab:benchmark-comparison}
    \footnotesize
    \setlength{\tabcolsep}{2.5pt}
    \renewcommand{\arraystretch}{1.15}
    \begin{tabular}{@{}
        >{\raggedright\arraybackslash}m{0.160\linewidth}
        >{\centering\arraybackslash}m{0.130\linewidth}
        >{\centering\arraybackslash}m{0.120\linewidth}
        >{\centering\arraybackslash}m{0.070\linewidth}
        >{\centering\arraybackslash}m{0.175\linewidth}
        >{\centering\arraybackslash}m{0.130\linewidth}
        >{\centering\arraybackslash}m{0.150\linewidth}@{}}
        \toprule
        \textbf{Benchmark} & \textbf{Manipulation interaction} & \textbf{Simulation backend} & \textbf{Multi-room} & \textbf{Scene scale} & \textbf{Robot-free data} & \textbf{Training data} \\
        \midrule
        RoboCasa365~\cite{nasiriany2026robocasa365} & $\checkmark$ & MuJoCo~\cite{todorov2012mujoco} & $\times$ & 2,500+ kitchen scenes; 3,200+ object assets & $\times$ & Teleop: 600+\,h; Gen: 1,600+\,h \\
        \addlinespace[4pt]
        BEHAVIOR-1K~\cite{li2023behavior} & $\checkmark$ & Isaac Sim~\cite{nvidia2026isaacsim} & $\checkmark$ & 50+ household scenes; 10,000+ object assets & $\times$ & Teleop: 1,200+\,h \\
        \addlinespace[4pt]
        Habitat 2.0~\cite{szot2021habitat2} & $\times$ & Bullet~\cite{bulletphysics} & $\checkmark$ & 1 apartment scene; 111 layouts & $\times$ & $\times$ \\
        \addlinespace[4pt]
        AI2-THOR~\cite{kolve2017ai2thor} & $\times$ & Unity~\cite{unityphysics} & $\checkmark$ & 120 single-room scenes; 10,000 household scenes & $\times$ & $\times$ \\
        \addlinespace[4pt]
        ManipulaTHOR~\cite{ehsani2021manipulathor} & $\times$ & Unity~\cite{unityphysics} & $\times$ & 30 kitchen scenes & $\times$ & $\times$ \\
        \midrule
        \textbf{JoyBench (Ours)} & $\checkmark$ & Isaac Sim~\cite{nvidia2026isaacsim} / MuJoCo~\cite{todorov2012mujoco} / PyBullet~\cite{coumans2021pybullet} & $\checkmark$ & 100+ multi-room scenes; 4,000+ annotated assets & 1,000+\,h paired egocentric data & Configuration-driven Gen: 500+\,h \\
        \bottomrule
    \end{tabular}
    \par\smallskip
    \begin{minipage}{\linewidth}
        \footnotesize Teleop: teleoperated; Gen: generated. 
    \end{minipage}
\end{table}

\paragraph{Simulation data production and evaluation.}
Simulation connects task construction, robot demonstration generation, and repeatable evaluation. Modular environments such as robosuite~\cite{zhu2020robosuite} and ManiSkill2~\cite{gu2023maniskill2} support reusable manipulation tasks and learning interfaces, while ProcTHOR~\cite{deitke2022procthor} scales interactive environments through procedural generation. MimicGen~\cite{mandlekar2023mimicgen} and SkillMimicGen~\cite{garrett2025skillmimicgen} expand demonstration datasets by adapting recorded interactions to new contexts. RoboCasa365~\cite{nasiriany2026robocasa365} combines human-teleoperated and synthetically generated robot demonstrations, while Genie Sim 3.0~\cite{yin2026geniesim} integrates scene construction, data generation, and policy evaluation.

These pipelines center on scaling scenes and demonstrations. Long-horizon household tasks place two further requirements on the platform: dependent interactions must remain physically valid across stages, and data generation and policy evaluation must apply the same outcome criteria. FastSim meets both through a modular platform for simulation data production and policy evaluation. Its configuration-driven runtime connects scene resources, task and control plugins, physical outcome checks, and trajectory recording, allowing demonstration generation and policy rollouts to use shared task definitions and traceable execution records.

\paragraph{Human egocentric demonstrations and robot datasets.}
Human demonstrations capture visual context and motion during everyday activities without requiring a robot during recording. EPIC-KITCHENS~\cite{damen2018epickitchens} documents everyday kitchen interactions, Ego4D~\cite{grauman2022ego4d} covers diverse first-person activities, and Ego-Exo4D~\cite{grauman2024egoexo4d} adds synchronized first- and third-person views of skilled activities. For robot learning, EgoMimic~\cite{kareer2024egomimic} combines human egocentric observations with robot demonstrations, while EgoVLA~\cite{yang2025egovla} transfers supervision from egocentric human videos to robot manipulation. Portable demonstration interfaces also support policy learning from data collected without operating a robot during recording~\cite{chi2024umi,han2026hilumi}. Robot demonstration datasets provide a complementary source of action supervision: BridgeData V2~\cite{walke2023bridgedata} and DROID~\cite{khazatsky2024droid} collect manipulation trajectories across tasks and environments, and Open X-Embodiment~\cite{oneill2024oxe} aggregates data across robot platforms.

Nevertheless, the distributions of large-scale embodiment-free human datasets~\cite{damen2018epickitchens,grauman2022ego4d,grauman2024egoexo4d} remain largely unpaired with those of simulation evaluation benchmarks. \benchmark provides over 1,000 hours of paired human egocentric data for studying household manipulation. Shared atomic actions connect the human demonstrations to the simulation benchmark, with fine-grained subtask annotations and hand-pose estimates documenting human execution.

\paragraph{Robot policies and language-guided execution.}
Imitation learning methods predict action sequences from observations to support temporally extended control~\cite{zhao2023learning,chi2023diffusionpolicy,zhang2026hipolicy}. At a broader scale, RT-1~\cite{brohan2023rt1} learns language-conditioned control from diverse robot demonstrations, and RT-2~\cite{zitkovich2023rt2} incorporates knowledge from vision-language pretraining. OpenVLA~\cite{kim2025openvla} and Octo~\cite{ghosh2024octo} provide pretrained policies that can be adapted to downstream robot tasks, while $\pi_0$~\cite{black2410pi0} and $\pi_{0.5}$~\cite{pi2025pi05} study generalist manipulation and open-world generalization. Language-guided execution offers another approach: SayCan~\cite{ichter2023saycan} grounds skill selection in robotic affordances, PaLM-E~\cite{driess2023palme} incorporates embodied observations into multimodal language reasoning, and Code as Policies~\cite{liang2023codeaspolicies} generates programs that invoke perception and control interfaces. These approaches differ in how they represent actions and organize execution. \benchmark integrates representative pretrained robot policies adapted through task-specific fine-tuning and an agentic execution method, and evaluates and analyzes their performance on long-horizon household tasks through whole-task success and subtask completion.

\begingroup
\setlength{\parskip}{6pt}
\section{FastSim Data Production and Evaluation Platform}
\label{sec:fastsim}

FastSim connects configurable household tasks to robot demonstration generation and policy evaluation for \benchmark. Its workflow combines layout generation, a plugin architecture centered on Mission, and motion synthesis with articulated-object control, particle fluids, and deformable-surface simulation. UniRoboSim supplies the common simulation interface. Figure~\ref{fig:fastsim-overview} shows how task configurations become executable instances and recorded episodes with physical outcome measurements.

\begin{figure}[!htb]
    \centering
    \includegraphics[width=\linewidth]{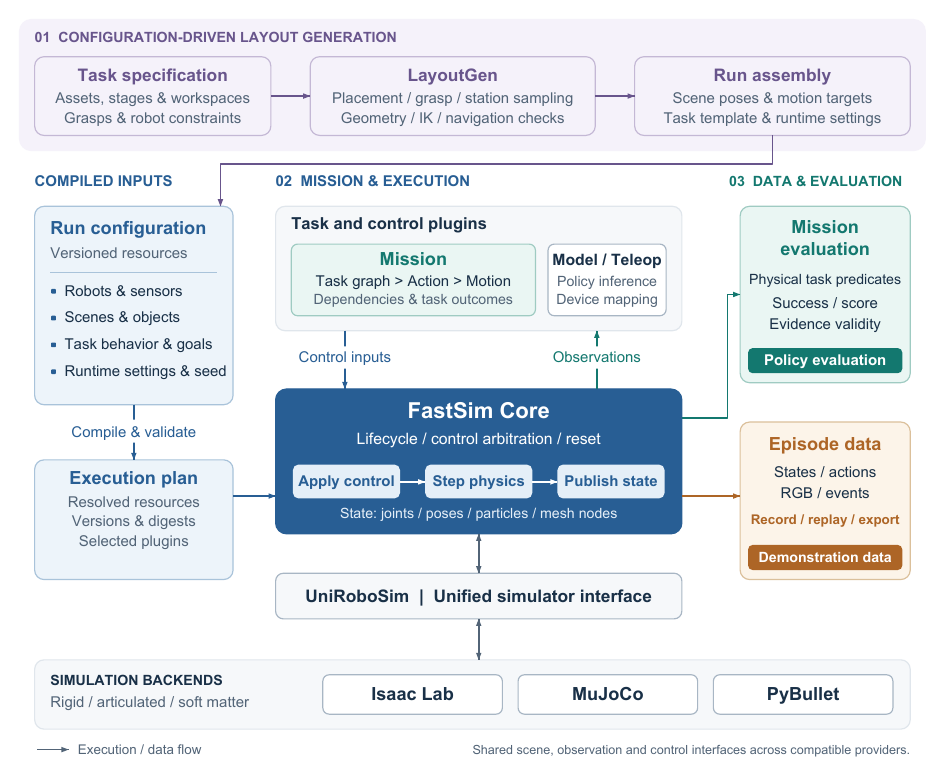}
    \captionsetup{font=footnotesize,skip=4pt}
    \caption{FastSim workflow. Configuration-driven layout generation supplies task instances to the plugin-based runtime. Mission organizes execution and physical evaluation; shared state and recording services produce episode data. UniRoboSim connects the runtime to the selected simulation backend.}
    \label{fig:fastsim-overview}
\end{figure}

\subsection{Configuration-Driven Layout Generation}
\label{sec:layout-generation}
\label{sec:fastsim-core}

\paragraph{Task specification.}
LayoutGen instantiates reusable task specifications as concrete object arrangements and robot workstations. Inputs describe scene assets, candidate objects, initial and target workspaces, task stages, grasp annotations, and robot constraints. Workspaces delimit placement and interaction regions, while grasp annotations specify candidate end-effector poses. LayoutGen samples these spatial assignments while preserving object identities and the interaction sequence, allowing the same household activity to be instantiated across multiple arrangements with corresponding robot stations and manipulation targets.
\endgroup\par

\paragraph{Constraint-aware layout construction.}
Layout construction couples placement feasibility with the requirements of successive interactions. For region-based inputs, the pipeline initializes task objects and clutter, samples placements within the declared workspaces, and checks support surfaces, object containment, and scene collisions. It propagates object states through successive stages so that each transfer begins from the preceding arrangement. Static inverse kinematics then evaluates grasp and station candidates against joint limits, self-collision, and surrounding geometry. Candidate combinations retain compatible grasps across transfers, while mobile tasks additionally check navigation routes using the robot and carried-object footprints. For authored layouts, the pipeline preserves initial object poses and the action graph while selecting compatible grasps, target poses, and stations. Both paths produce concrete spatial assignments together with their geometric and kinematic checks.

\paragraph{Run assembly and compilation.}
The selected layout is bound to a complete task template through explicit scene-pose and motion-target assignments. This produces a FastSim Run that combines the spatial instance with task behavior, robot and solver settings, sensor selection, and runtime parameters. FastSim compiles the Run by resolving component versions and backend-specific resources, validating plugin bindings, and constructing an immutable execution plan. Resource digests and randomization seeds identify the inputs associated with each episode. The resulting plan carries the selected scene and execution components into simulation, where Mission interprets the task program and coordinates its physical execution.

\subsection{Plugin Architecture and Mission}
\label{sec:fastsim-plugins}

\paragraph{Shared runtime services.}
FastSim separates shared simulation services from task-specific behavior through independently installed plugins. Core manages scene initialization, simulation stepping, state publication, and control arbitration; plugins use these services to implement task execution, policy inference, and human operation. A Run selects the required plugins and binds their roles to scene entities, observations, and control resources. This allows a task to combine a Mission controller, physical evaluation, and recording within one runtime.

\subsubsection{Mission for Task Execution and Evaluation}
\label{sec:fastsim-mission}

\paragraph{Hierarchical task representation.}
Mission connects the platform to \benchmark's task definitions through a hierarchy of Mission, Action, and Motion. A Mission represents the complete workflow as a graph; Actions express operations such as picking, placing, navigating, and opening a door; Motions implement their ordered physical steps. For example, a pick Action expands into a motion to the grasp pose followed by gripper closure, while subsequent Actions specify lifting, transport, and placement. Each Action binds its goals to a robot, an end-effector when applicable, and a solver profile. Standard Actions provide reusable recipes, and custom Actions compose ordered Motions for task-specific interactions.

\paragraph{Long-horizon execution.}
The Mission graph organizes these operations into long-horizon behavior through named outcomes, conditional branches, explicit dependencies, and reusable subgraphs. Sequential edges express an interaction order, prerequisite relations delay an operation until required steps have completed, and fork--join structures coordinate multiple branches. Resource reservations serialize operations that share physical joints or manipulated objects. Simulation-time waits accommodate processes such as dispensing, while configured deadlines and recovery routes govern execution progress. This structure preserves the relationships among navigation, manipulation, and device interaction as the same task program is instantiated across different layouts.

\paragraph{Physical task evaluation.}
Mission also supplies the physical evaluation machinery used to connect demonstration production with benchmark testing. During demonstration generation, its execution plugin drives the task graph and exposes action progress. During policy evaluation, the Model plugin controls the robot, while a read-only Mission evaluator observes the physical states associated with the source task's goals and dependencies. Measurements such as object placement, gripper configuration, and articulated-joint displacement support action-level diagnostics and task-level aggregation. Success, graded quality, and evidence validity are reported alongside the observed state history. Section~\ref{sec:physical-evaluation} presents the scoring framework, and Appendix~\ref{sec:appendix-fastsim} lists task-specific physical measurements.

\subsubsection{Supporting Plugins}
\label{sec:fastsim-supporting-plugins}

\paragraph{Control, recording, and inspection.}
Model and Teleop connect policy inference and device inputs to the shared control interface. Record stores observations, states, actions, and events in FSR, while Replay supports trajectory inspection and re-execution. Server exposes run control, scene queries, and live observations to remote clients; Visualizer and Interactive Debug provide planning overlays, entity inspection, and pause/step tools. These plugins compose with Mission through Core services, supporting demonstration collection, policy evaluation, and task development.

\subsection{Demonstration Generation with Complex-Object Interactions}
\label{sec:simulation-data}
\label{sec:fastsim-operation}
\label{sec:complex-object-manipulation}

Demonstration generation executes the instantiated Mission against the evolving simulation state. Before a motion, the execution adapter captures the robot configuration, relevant object poses, and planning geometry; the selected solver computes controls, which are checked and submitted through Core. Simulation advances the physical scene and publishes observations for subsequent motions and outcome checks. Repeating this process across configured layouts produces task-conditioned robot trajectories with corresponding physical measurements. Record stores the selected observations, robot states, applied actions, and task events on the simulation timeline, supporting trajectory inspection, outcome-based selection, and export. Demonstrations are organized by \benchmark's 20 tasks for task-specific policy training, with training and evaluation episodes kept separate.

\paragraph{Rigid and articulated manipulation.}
Motion generation combines cuRobo~\cite{sundaralingam2023curobo} for collision-aware arm planning, Lula~\cite{nvidia2026lula} for kinematic and Cartesian motion routines, and navigation planning for base movement. Solver profiles bind these routines to the robot model, active joints, and motion constraints. For articulated objects, whole-body quadratic-programming control coordinates the robot with the object's joint motion. A door interaction uses the measured hinge configuration and a retained grasp or specified pushing contact to update robot targets along the door's motion path, subject to joint and collision constraints. Completion checks use the measured door angle and contact conditions, connecting the generated trajectory to the resulting articulated state.

\paragraph{Fluid interactions.}
Particle-fluid components extend data generation to activities involving dispensing and liquid transfer. Scene configurations define the source distribution, material parameters such as density, viscosity, and surface tension, and emitter placement and limits. Mission composes robot positioning with ordered dispensing motions, while particle-state queries expose the evolving fluid distribution. In coffee preparation, the evaluation machinery reads the button's physical displacement and tracks particle growth inside the receiving cup using cup geometry and particle samples from a common simulation state. These observations connect robot and device interaction to changes in the fluid scene and can be retained alongside the robot trajectory for inspection and task evaluation.

\paragraph{Deformable objects.}
Cloth-like objects are represented as deformable surfaces with configurable mesh geometry and material properties. The backend advances their shape under gravity and physical contact, and FastSim exposes node positions and velocities through the shared state interface. These states describe local deformation and the evolving spatial extent of the object, complementing the joint and rigid-pose measurements used in other interactions. Task configurations bind the deformable component, its initial placement, and the robot behavior within the same application workflow. Together, articulated states, particle distributions, and deformable meshes provide physical descriptions suited to the different object changes encountered in complex household activities.

\subsection{UniRoboSim Compatibility}

\paragraph{Multiple simulation backends.}
\label{sec:fastsim-backends}
UniRoboSim connects FastSim to Isaac Lab, MuJoCo, and PyBullet through common scene, entity, sensor, control, and simulation-lifecycle interfaces. Each Run selects a backend, and component resolution chooses its corresponding asset representation. Capability checks match the configured entities and operations to the selected provider, including Isaac Lab's particle-fluid and deformable support. Task and control plugins consequently share an application interface across backend integrations, with resource variants retaining a common logical asset identity.

\paragraph{Multiple control modes.}
\label{sec:fastsim-control}
At the application level, Mission, Model, and Teleop plugins translate planned motions, policy outputs, and device inputs into timed commands for explicit robot targets. FastSim arbitrates these commands and forwards them through UniRoboSim, whose backend adapters map supported joint-position, velocity, and effort commands to native controllers. Shared joint identities, units, coordinate conventions, and timing preserve command meaning across this path. Demonstration generation, learned-policy execution, and human operation thereby reuse scene initialization, observation access, and recording.

\section{JoyBench Benchmark}
\label{sec:benchmark}

Built on FastSim, \benchmark brings together household environments, configurable tasks, and a physical evaluation framework. We describe the environment resources and robot interface, task design, and evaluation specification below. 

\subsection{Household Environments and Robot Interface}
\label{sec:simulation-framework}

\begin{figure}[!htbp]
    \centering
    \captionsetup[subfigure]{font=footnotesize,skip=2pt}
    \begin{subfigure}{\linewidth}
        \centering
        \clipbox{0 {.5\height} 0 0}{%
            \includegraphics[width=\linewidth]{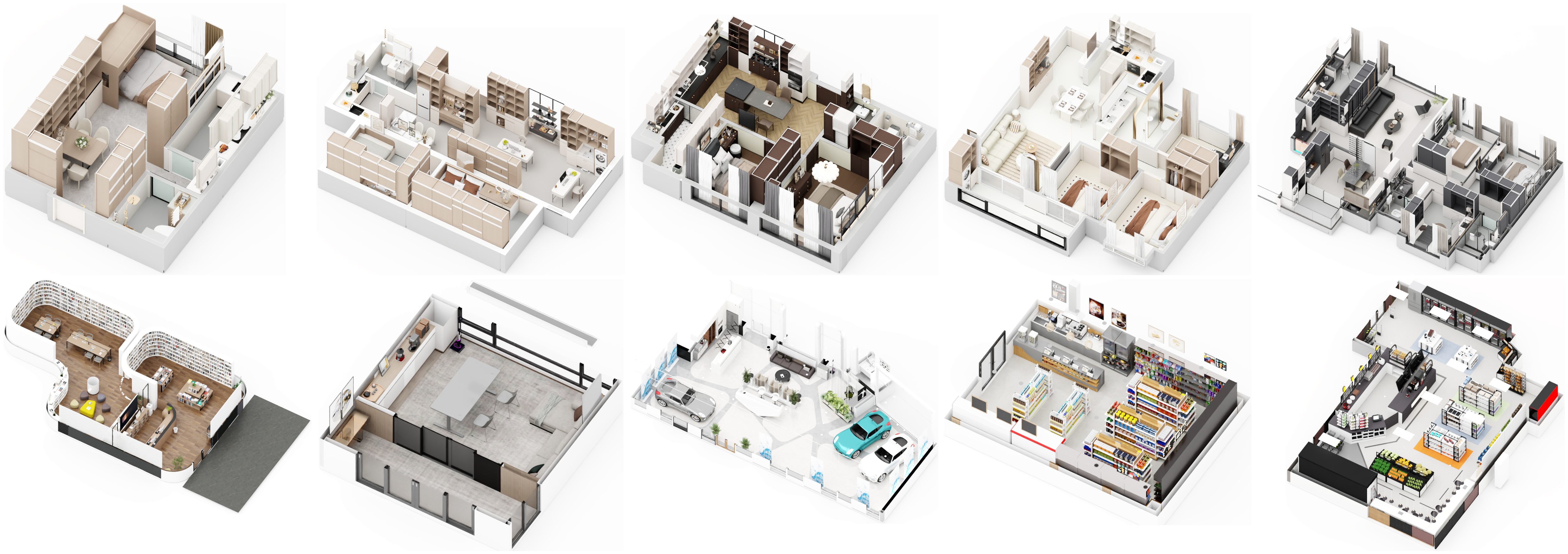}%
        }
        \caption{Household layouts}
    \end{subfigure}\par\smallskip
    \begin{subfigure}{\linewidth}
        \centering
        \includegraphics[width=\linewidth]{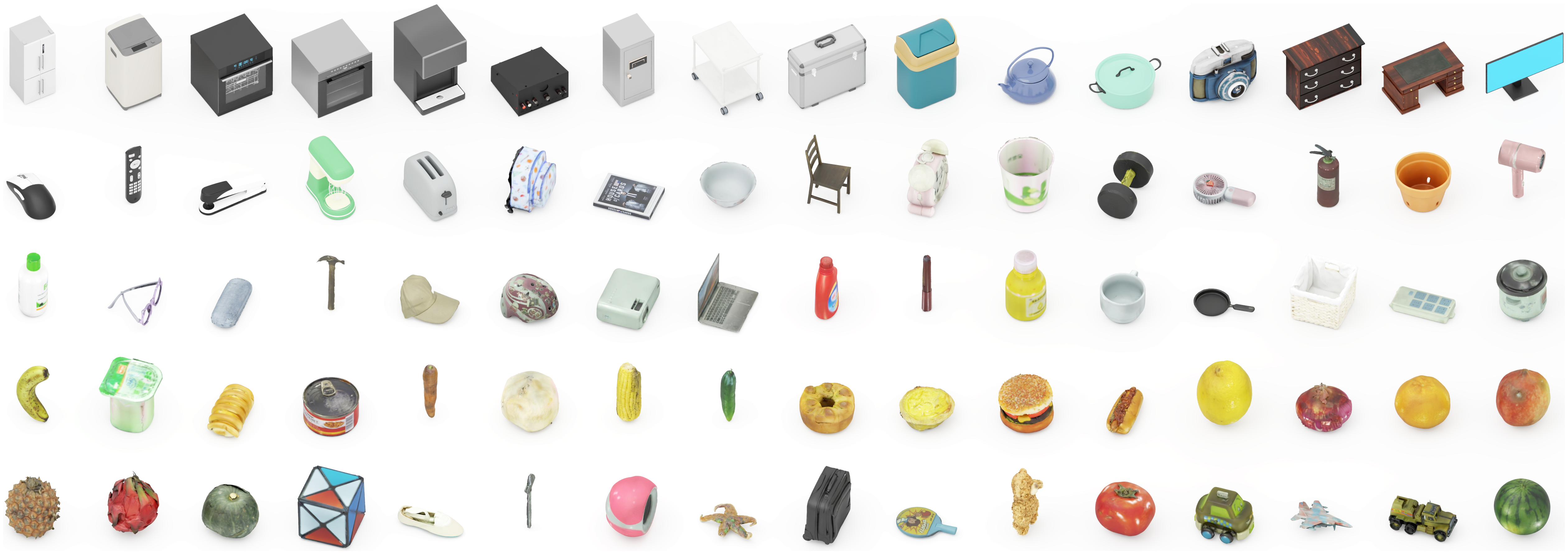}
        \caption{Object assets}
    \end{subfigure}
    \captionsetup{font=footnotesize,skip=4pt}
    \caption{Five multi-room household layouts and 80 object assets used in \benchmark. The assets include appliances, furniture, kitchenware, and food items.}
    \label{fig:household-resources}
\end{figure}

\paragraph{Household scenes and assets.}
\label{sec:scenes}
\benchmark draws on a library of over 100 modeled multi-room household scenes and over 4,000 annotated assets. Scenes cover kitchens, living rooms, bedrooms, and bathrooms. The asset library includes everyday objects, furniture, storage units, and appliances that support household interactions. Figure~\ref{fig:household-resources} shows example layouts and objects from this library.

\FloatBarrier

\paragraph{Configuration-driven execution.}
A task configuration specifies the scene, relevant objects, initial state, task goals, execution constraints, and success conditions. In the \texttt{fastsim/2} Run format, \texttt{backend} selects the simulator provider, \texttt{runtime} specifies physics and control rates and the random seed, and \texttt{scenario} and \texttt{plugins} bind scene resources and execution components. FastSim resolves this configuration into the execution plan described in Section~\ref{sec:fastsim-core}. The benchmark reuses task definitions across demonstration generation and policy evaluation, with separate training and evaluation seeds. 

\paragraph{Robot embodiment and policy interface.}
\label{sec:interfaces}
Policy adapters connect model-specific observations and actions to the common environment. FastSim's configured SDK adapter packages named observation channels with their shapes, data types, units, and coordinate frames, together with the task instruction and simulation timestamp. Model outputs are action sequences with an explicit target, action space, units, and inter-frame duration; the adapter maps each sequence to an authorized robot control group. The supplied G2 evaluation profile includes two seven-joint arms, base and body joint observations, and head, left-hand, and right-hand RGB views. All evaluations in this paper use the G2 profile; other embodiments can be bound through the same adapter configuration. Activities that require movement are evaluated as locomanipulation: base motion supports a sequence of object interactions directed toward a household goal. 

\subsection{Task Design}
\label{sec:task-taxonomy}

\paragraph{Task categories.}
The evaluation suite contains 20 long-horizon household tasks: 10 single-room fixed-base tasks, five single-room mobile manipulation tasks, and five cross-room mobile manipulation tasks.
Table~\ref{tab:task-composition} summarizes the composition, spatial scope, and horizon statistics of the three task categories.

\begin{table}[!htb]
\par\vspace{4pt}
\noindent\begin{minipage}{\linewidth}
    \setlength{\parskip}{0pt}
    \centering
    \captionsetup{position=top,skip=4pt}
    \caption{\textbf{Task composition and horizon statistics by mobility category.} The last three columns show the mean across tasks, with the minimum and maximum in brackets. Durations are the mean execution times reported in the training task specifications (Appendix~\ref{sec:appendix-tasks}).}
    \label{tab:task-composition}
    \small
    \setlength{\tabcolsep}{4pt}
    \renewcommand{\arraystretch}{1.05}
    \begin{tabular*}{\linewidth}{@{\extracolsep{\fill}}lcccc@{}}
        \toprule
        \textbf{Category} & \textbf{Tasks} & \textbf{Objects} & \textbf{Subtasks} & \textbf{Mean task duration (s)} \\
        \midrule
        Single-room fixed-base & 10 & 2.80 [2, 4] & 3.90 [2, 6] & 34.06 [11.30, 74.29] \\
        Single-room mobile & 5 & 2.80 [2, 4] & 7.20 [5, 9] & 90.29 [58.42, 149.30] \\
        Cross-room mobile & 5 & 3.20 [3, 4] & 9.40 [8, 14] & 175.14 [71.77, 308.42] \\
        \midrule
        \textbf{Overall} & 20 & 2.90 [2, 4] & 6.10 [2, 14] & 83.39 [11.30, 308.42] \\
        \bottomrule
    \end{tabular*}
\end{minipage}
\par\vspace{4pt}
\end{table}

All three categories require sequences of interactions with dependent subgoals. They distinguish the spatial scope and mobility requirements of household execution.

\paragraph{Single-room fixed-base manipulation.}
Ten tasks require long-horizon household manipulation at a fixed workstation within one room. The robot base remains stationary while the manipulators execute a sequence of object interactions, preserve intermediate states, and satisfy dependent subgoals.

\paragraph{Single-room mobile manipulation.}
Five tasks require the robot to move between work areas within one room while performing a sequence of object interactions. Base motion supports access to the relevant objects and work surfaces, and success depends on completing the household goal and its subgoal dependencies.

\paragraph{Cross-room mobile manipulation.}
Five tasks extend mobile manipulation sequences across rooms. Objects and intermediate task states connect interactions in different locations, so success depends on completing the household activity as a whole. For example, the cross-room microwave task has 14 subtasks: the robot retrieves milk from a refrigerator, stages it on a counter, returns to close the refrigerator, and subsequently loads and starts the microwave (Appendix~\ref{sec:appendix-cross-room}). This category evaluates long-horizon locomanipulation through task outcomes and subtask completion.

\begin{figure}[!htbp]
    \centering
    \includegraphics[width=\linewidth]{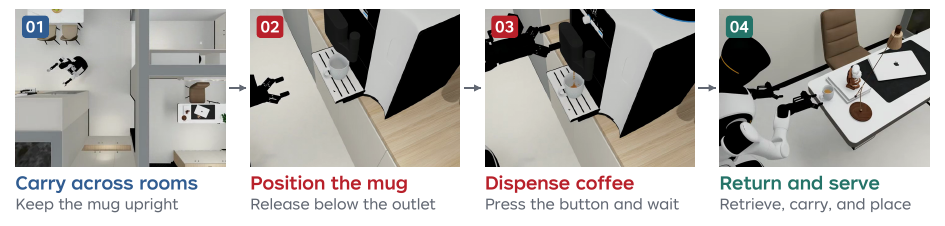}
    \caption{A representative long-horizon, cross-room mobile manipulation task: \textit{Prepare and Serve Coffee}. The robot carries a mug to a coffee workstation in another room, positions it for dispensing, then retrieves the filled mug and returns to the delivery table.}
    \label{fig:long-horizon-task}
\end{figure}

\paragraph{Goals and subtask dependencies.}
Task design is motivated by activities such as meal cleanup, storage replenishment, and returning belongings to their appropriate locations. Each task is specified by its initial conditions, goal conditions, valid subgoals, and dependencies. Completion of an earlier interaction must establish the conditions required for a later one, and the evaluator credits a subgoal only when its declared prerequisites hold (Section~\ref{sec:physical-evaluation}). Figure~\ref{fig:long-horizon-task} shows a representative cross-room coffee service task that combines object transport, appliance operation, and final placement across rooms. 

\paragraph{Success conditions and termination.}
Task and subtask completion are evaluated using predicates on the simulator state. The unified protocol requires all necessary goals, declared process constraints, and final-state conditions to hold within budget without human intervention, supported by valid physical evidence. Previously achieved goals that must persist are checked again at the task's terminal state. Success, budget exhaustion, controller failure, system error, and cancellation are recorded as distinct outcome categories. The physical evaluator separates success, quality scores, and evidence validity (Section~\ref{sec:physical-evaluation}).

\paragraph{Randomization and reset.}
Each task configuration declares the randomization axes (object poses, layout, and initial robot station). LayoutGen admits only sampled layouts that pass geometric feasibility, inverse kinematics, and, for mobile tasks, navigation compatibility, so that each instance admits reachable grasps and a traversable route (Section~\ref{sec:layout-generation}). Randomization never changes a task's mobility category, and fixed-base episodes keep the base stationary during execution. Reset restores the sampled initial state, clears interaction and evaluator history, and reinitializes the robot. Each episode records its configuration, seed, initial state, key events, outcome, and execution time.

\paragraph{Training and evaluation separation.}
For each task, robot training demonstrations and evaluation rollouts use separate splits. Task-specific policies are evaluated on their corresponding task under held-out initial conditions and object variations. The paired egocentric dataset documents human execution of household actions as a companion resource. 

\subsection{Physical Evaluation Framework}
\label{sec:physical-evaluation}

Long-horizon evaluation must distinguish an executed action from its physical effect and determine whether earlier results survive later interactions. Our framework connects a frozen task specification to online physical evidence, atomic judgments, and episode-level outcomes. It separates three outputs: Boolean success, graded quality, and evidence validity. The evaluator implements the unified atomic and long-horizon scoring rules below. Appendix~\ref{sec:appendix-evaluation-details} provides parameter values, exception-handling procedures, and task-specific physical measurements.

\paragraph{Atomic Evaluation Criteria.}
Each atomic task is evaluated along two complementary dimensions: action execution ($E$) and object state ($O$). Execution indicators describe required effectors and processes, motion constraints, and efficiency; object-state indicators describe instance identity, pose, holding, release, containment, and preservation of earlier results. Physical evidence must establish the required effects: a gripper-closing command alone does not establish a grasp, and an object entering a target region does not establish a stable placement. These dimensions make intermediate progress and failure locations interpretable.

\paragraph{Atomic Scoring.}
We quantify atomic performance with separate success and quality terms. For an atom with sufficient evidence, let $s\in\{0,1\}$ indicate whether all necessary physical conditions, required processes, prerequisites, and hard constraints are satisfied within budget. The applicable indicators from the two dimensions above form a fixed set $\mathcal{M}$, with quality values $q_i\in[0,q_{\max}]$ and positive relative weights $w_i$. With success weight $\lambda_{\mathrm{s}}$ and quality weight $\lambda_{\mathrm{q}}$, its score is
\begin{equation}
    S_{\mathrm{atom}} = \lambda_{\mathrm{s}}s + \lambda_{\mathrm{q}}\frac{\sum_{i\in\mathcal{M}}w_iq_i}{q_{\max}\sum_{i\in\mathcal{M}}w_i}.
    \label{eq:atomic-score}
\end{equation}
Execution and object-state indicators are pooled into one weighted average and normalized by the same denominator, so the quality term stays on a fixed scale as the applicable indicator set changes. The weights satisfy $\lambda_{\mathrm{s}}+\lambda_{\mathrm{q}}=S_{\max}$, where $S_{\max}$ is the common score maximum. Successful atoms score in $[\lambda_{\mathrm{s}},S_{\max}]$; failed atoms score in $[0,\lambda_{\mathrm{q}}]$. Success is determined by physical predicates, independently of the quality contribution. Appendix~\ref{sec:appendix-evaluation-hyperparameters} gives the parameter values and design. Indicator applicability, thresholds, and efficiency references are frozen before evaluation. Missing indicators remain unknown; if necessary evidence is missing, the episode cannot be scored as a success.

\paragraph{Dependencies and state persistence across atomic tasks.}
Long-horizon evaluation links atomic tasks through prerequisites that specify when each task becomes eligible for assessment. A task may require all necessary upstream conditions or any one of the permitted alternatives, as declared in its specification. Each assessment binds the relevant object and effector to a distinct attempt, so returning to a region or regrasping an object requires new evidence. State requirements spanning multiple atomic tasks are checked throughout their prescribed intervals; for example, a carried cup must remain held from grasp establishment until its permitted release. Goals that must persist are checked again at the end of the episode: stored objects must still be correctly placed after the cabinet closes.

\paragraph{Long-horizon scoring.}
The unified partial-completion score combines final goals, atomic performance, and process constraints:
\begin{equation}
    S_{\mathrm{long}} = \lambda_G G + \lambda_A A + \lambda_C C,
    \label{eq:long-horizon-score}
\end{equation}
where $G\in[0,1]$ is final-state completion over predefined semantic goal groups, $A\in[0,1]$ is the mean atomic score divided by $S_{\max}$, and $C\in[0,1]$ is the satisfaction rate of prescribed process constraints. Their nonnegative weights satisfy $\lambda_G+\lambda_A+\lambda_C=S_{\max}$ and are specified in Appendix~\ref{sec:appendix-evaluation-hyperparameters}. Goal grouping and applicable atoms are fixed before testing. Strict task success separately requires all necessary goals, process constraints, and final-state conditions to hold within budget with valid evidence. Mission applies Equations~\ref{eq:atomic-score} and~\ref{eq:long-horizon-score} alongside the independent success and validity outputs.

\section{Paired Human Egocentric Dataset}
\label{sec:ego-data}
\label{sec:data}

\benchmark{} pairs human demonstrations with simulation tasks through the atomic actions they share. The human dataset comprises over 1,000 hours of annotated first-person video across 135 household task types. Collected in diverse household settings, the demonstrations cover all 11 atomic actions used across the benchmark's 20 simulation tasks.

\subsection{Data Collection and Quality Control}

JD's Nuwa team recorded people performing household activities. Every demonstration in the dataset passed both AI-based quality checks and human review. Checks documented for one delivery batch included comparing the timing of the two camera views, inspecting selected video frames, and reviewing subtask boundaries. The team produced fine-grained annotations, including natural-language descriptions and temporal boundaries for individual subtasks, as well as frame-by-frame pose estimates for both hands.

\subsection{Episode Structure and Annotations}

Each demonstration forms one LeRobot~\cite{cadene2026lerobot} episode. Separate MP4 files store the rectified left and right camera views at 30~fps. The calibration metadata specifies each camera's intrinsics and the relative pose between the cameras. Task labels in Chinese and English identify the activity category, the task group, and the specific task performed.

Each subtask instruction is associated with an inclusive frame interval and a duration in frames and seconds. The frame indices locate the subtask in both video streams and link it to the corresponding time-stamped camera and hand poses in the episode's Parquet table.

For each hand, the annotations provide 21 estimated 3D keypoints, their 2D locations in both camera views, MANO hand-model parameters, and hand-occlusion predictions. A 78-dimensional vector represents both hands. It contains each wrist's position relative to the camera, its orientation in a 6D representation, and the position and direction of each fingertip. The \texttt{observation.state} and \texttt{action} fields store the same vector. Table~\ref{tab:ego-annotations} summarizes the main annotation fields.

\begin{table}[!ht]
    \centering
    \caption{\textbf{Selected annotation fields in a human egocentric episode.}}
    \label{tab:ego-annotations}
    \medskip
    \small
    \renewcommand{\arraystretch}{1.25}
    \begin{tabular}{@{}p{0.43\linewidth}@{\hspace{0.01\linewidth}}p{0.56\linewidth}@{}}
        \hline
        \textbf{Field} & \textbf{Meaning} \\
        \hline
        \texttt{first\_scene\_en}  & Activity category. \\
        \texttt{second\_scene\_en} & Task group within the category. \\
        \texttt{third\_scene\_en}  & Specific task performed. \\[3pt]
        \texttt{language\_instruction} & Natural-language instruction for one subtask. \\
        \texttt{start\_frame}, \texttt{end\_frame} & First and last frames of the subtask, both inclusive. \\
        \texttt{duration\_frames}, \texttt{duration\_seconds} & Subtask duration in frames and seconds. \\[3pt]
        \texttt{observation.state} & Wrist poses and fingertip positions and directions for both hands. \\
        \texttt{left\_kp3d} & Estimated 3D positions of the 21 left-hand keypoints. \\
        \texttt{leftcam\_left\_kp2d} & Left-hand keypoint locations in the left camera view. \\
        \texttt{hand\_occlusion\_pred} & Predicted hand occlusion. \\
        \hline
    \end{tabular}
    \par\smallskip
    \parbox{\linewidth}{\raggedright
        The corresponding \texttt{\_cn} fields give the Chinese task labels.
        Keypoints are available for both hands, with 2D locations in both camera views.}
\end{table}

\subsection{Dataset Scale and Diversity}

Household organization is the largest activity category, with 77 task types, followed by food preparation with 13 and cleaning with 12.

The tasks also vary in spatial extent. Of the 135 task types, 85 take place within one room and 50 span multiple rooms. To promote scene diversity, the team collected at most ten demonstrations for any one household task. Table~\ref{tab:paired-data-statistics} summarizes the human dataset. The reported duration covers annotated human recordings; the FastSim robot demonstrations are described in Section~\ref{sec:simulation-data}.

\begin{table}[!ht]
    \centering
    \caption{\textbf{Scale, scene diversity, and atomic action coverage of the human egocentric dataset.}}
    \label{tab:paired-data-statistics}
    \smallskip
    \small
    \renewcommand{\arraystretch}{1.16}
    \begin{tabular*}{0.68\linewidth}{@{}l@{\extracolsep{\fill}}r@{}}
        \hline
        \textbf{Dataset statistic} & \textbf{Value} \\
        \hline
        Human task types & 135 \\
        Task types within one room / across multiple rooms & 85 / 50 \\
        Annotated human demonstration episodes (Appendix~\ref{sec:appendix-ego}) & 48,284 \\
        Annotated demonstration time (hours) & $>1{,}000$ \\
        Distinct collection scenes & 1,734 \\
        Subtask segments with language annotations & 456,312 \\
        Atomic actions present in human demonstrations & 11 of 11 \\
        \hline
    \end{tabular*}
\end{table}

\subsection{Atomic Action Alignment with Simulation}

An \emph{atomic action} is a single behavior, such as picking up an object, turning the body, or waiting. We use the same 11 action labels across human and simulated tasks, allowing the objects, goals, and trajectories to differ. For example, the human task type \emph{place a drink on a refrigerator shelf} and the simulated \emph{Place Cola in Fridge} task both require picking up a drink and placing it on a refrigerator shelf. The human annotation may cover the sequence in one interval, whereas the simulation task lists the steps as separate instructions.

\paragraph{Atomic actions in simulation tasks.}
We counted each numbered or lettered item in a simulation task definition as one instruction. The 20 tasks contain 132 instructions in total. The ten single-room fixed-base tasks account for 39, the five single-room mobile tasks for 38, and the five cross-room mobile tasks for 55. Five instructions specify two atomic actions, such as grasping a box and turning it face up. The other 127 specify one action each, giving 137 action mentions in total.

Of these mentions, 92 describe object manipulation. They comprise pickup (38), placement (33), opening and closing (6 each), insertion and pressing (4 each), and object rotation (1). The remaining 45 describe navigation (38), reaching (3), waiting (3), or turning the body (1).

To measure coverage across tasks, we reviewed the numbered instructions together with the benchmark task descriptions. Each task contributes one \emph{task--action pair} for every distinct atomic action it requires. Loading a plate into a dishwasher rack, for instance, contributes one pair each to pickup, insertion, and placement. Repeating an action within the same task adds no further pair. The 20 simulation tasks yield 77 distinct task--action pairs. All 20 require pickup, and all ten mobile tasks require navigation.

\paragraph{Atomic actions in human demonstrations.}
The human demonstrations include all 11 atomic actions. To link them to specific task types, we reviewed the task group and instruction for each of the 135 human task types, together with the subtask annotations for one matched episode. We counted actions explicitly named in the instructions and those required by the stated goal. For example, taking tableware from the kitchen and setting it on the dining table requires pickup, navigation, and placement. The task contributes once to each action, regardless of how many items are carried or how many trips are made. The simulated cross-room \emph{Set the Table} task shares these three requirements.

\begin{figure}[!ht]
    \centering
    \includegraphics[width=\linewidth]{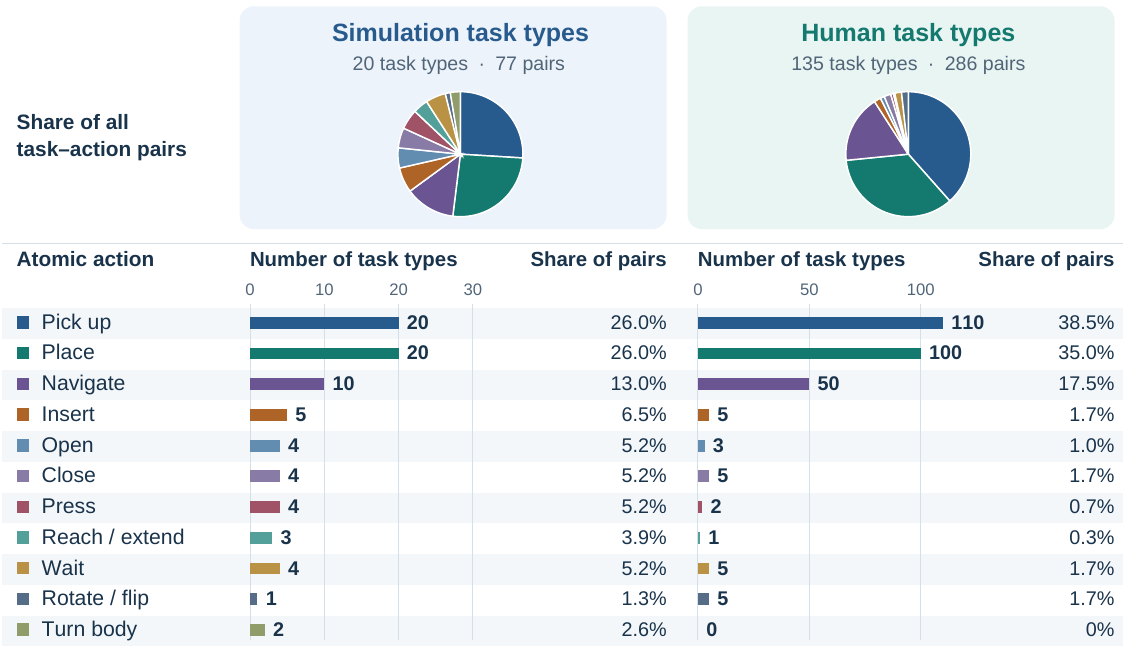}
    \caption{Atomic actions documented for simulation and human task types.
    Bars give the number of distinct task types associated with each action.
    Pie slices show each action's share of the 77 simulation or 286 human
    task--action pairs. Human counts combine task descriptions with subtask
    annotations from one matched episode. Body turning appears in subtask
    annotations but is not named in any task description, hence its zero
    task-type count.}
    \label{fig:simulation-action-coverage}
    \label{fig:instruction-actions}
\end{figure}

The human task descriptions establish 285 task--action pairs across 120 task types. The other 15 descriptions leave the specific movements open. The matched episode provides evidence for one additional pair. In the bedside book-arranging task, two separate subtask annotations describe reaching for a book. Both belong to the same task type, so together they add one pair for reaching. This brings the human total to 286 documented pairs. Body turning appears in the subtask annotations but is not named in any task description, so it contributes no task--action pair (Figure~\ref{fig:instruction-actions}).

The subtask annotations also preserve the order and repetition of actions within a demonstration. Across the 12 annotated segments of the book-arranging episode, pickup is mentioned four times and placement eight times. One segment describes the sequence \emph{place, pick up, place}. Its frame boundaries locate all three actions in the stereo video and the corresponding hand poses.

\section{Experiments}
\label{sec:experiments}

We evaluate three methods on JoyBench: task-specific \pizerofive~\cite{pi2025pi05} and \groot~\cite{nvidia2026gr00t17} policies and a \gptastra~\cite{openai2026gpt6astra} agentic method. Each method is trained or prompted per task and evaluated on the 20 tasks in Section~\ref{sec:task-taxonomy}. We report whole-task success (SR) and a graded completion rate (CR) that combines task completion with execution quality; Table~\ref{tab:benchmark-results} reports the results.

\begin{table}[!htb]
    \centering
    \caption{\textbf{Benchmark evaluation on 20 long-horizon household tasks.} Each method is evaluated for 20 episodes per task. SR is the strict success rate; CR is the graded completion rate. All values are percentages. Overall SR and CR are weighted sums of the corresponding per-task rates, using the weights in Appendix~\ref{sec:appendix-tasks}.}
    \label{tab:benchmark-results}
    \small
    \setlength{\tabcolsep}{6pt}
    \renewcommand{\arraystretch}{1.1}
    \begin{adjustbox}{max width=\textwidth}
        \begin{tabular}{lcccccc}
            \toprule
            Task & \multicolumn{2}{c}{\pizerofive~\cite{pi2025pi05}} & \multicolumn{2}{c}{\groot~\cite{nvidia2026gr00t17}} & \multicolumn{2}{c}{\gptastra~\cite{openai2026gpt6astra}} \\
            \cmidrule(lr){2-3}\cmidrule(lr){4-5}\cmidrule(lr){6-7}
             & SR $\uparrow$ & CR $\uparrow$ & SR $\uparrow$ & CR $\uparrow$ & SR $\uparrow$ & CR $\uparrow$ \\
            \midrule
            \multicolumn{7}{l}{\textbf{Single-room fixed-base manipulation}} \\
            Arrange Cups and Plates & 5 & 53.5 & 0 & 11.3 & 0 & 9.5 \\
            Load Plates into Dishwasher & 75 & 82.0 & 25 & 56.0 & 25 & 19.5 \\
            Place Cola in Fridge & 90 & 88.4 & 25 & 47.5 & 10 & 40.5 \\
            Place Milk in Microwave & 90 & 94.0 & 10 & 54.0 & 40 & 32.0 \\
            Dispense Coffee & 0 & 11.0 & 0 & 0.0 & 0 & 24.6 \\
            Place Fruit on Plate & 55 & 75.0 & 0 & 25.0 & 100 & 100.0 \\
            Place Parcel Boxes & 90 & 93.8 & 0 & 11.0 & 90 & 89.3 \\
            Flip Parcel Box & 90 & 92.5 & 5 & 5.0 & 30 & 62.5 \\
            Place Cosmetics in Slots & 20 & 69.5 & 0 & 2.5 & 0 & 15.4 \\
            Connect Phone Charger & 0 & 16.2 & 0 & 0.0 & 0 & 14.9 \\
            \addlinespace[2pt]
            \midrule
            \multicolumn{7}{l}{\textbf{Single-room mobile manipulation}} \\
            Set the Table & 0 & 13.6 & 0 & 0.0 & 0 & 7.9 \\
            Clean Up After Meal & 0 & 18.6 & 0 & 20.7 & 0 & 4.3 \\
            Restock the Fridge & 0 & 34.3 & 0 & 37.1 & 0 & 32.9 \\
            Heat Food in Microwave & 0 & 56.0 & 0 & 42.0 & 0 & 33.0 \\
            Prepare and Serve Coffee & 0 & 23.4 & 0 & 30.7 & 0 & 5.7 \\
            \addlinespace[2pt]
            \midrule
            \multicolumn{7}{l}{\textbf{Cross-room mobile manipulation}} \\
            Set the Table & 0 & 12.1 & 0 & 2.3 & 0 & 18.6 \\
            Clean Up After Meal & 0 & 0.0 & 0 & 0.0 & 0 & 6.4 \\
            Restock the Fridge & 0 & 3.5 & 0 & 0.5 & 0 & 11.5 \\
            Heat Food in Microwave & 0 & 0.9 & 0 & 0.6 & 0 & 9.0 \\
            Prepare and Serve Coffee & 0 & 17.9 & 0 & 29.9 & 0 & 10.7 \\
            \addlinespace[2pt]
            \midrule
            \textbf{Overall (Weighted Sum)} & 15.1 & 32.1 & 2.0 & 16.9 & 7.3 & 21.0 \\
            \bottomrule
        \end{tabular}
    \end{adjustbox}
    \par\smallskip
\end{table}

\subsection{Experimental Setup}
\label{sec:experimental-setup}

\paragraph{Policy training.}
For each task, we fine-tune \pizerofive~\cite{pi2025pi05} and \groot~\cite{nvidia2026gr00t17} from their respective official pretrained checkpoints using 300 simulated robot demonstrations of that task. Table~\ref{tab:training-hyperparameters} lists the training and inference hyperparameters shared across all 20 tasks for each policy.

Let $\mathcal{D}_k$ denote the robot demonstration split for task $k$. Each sample pairs the policy input $c$ (images, language instruction, and robot state after preprocessing) with an action chunk $A\in\mathbb{R}^{H\times d}$, where $H$ and $d$ denote the action horizon and dimension. For each model family $m$, the continuous-action fine-tuning loss is
\begin{equation}
    \mathcal{L}^{(m)}_k(\theta)
    = \mathbb{E}_{\mathcal{B}\sim\mathcal{D}_k^{B},\,\epsilon,\,\tau}
    \left[\widehat{\mathcal{L}}_{\mathrm{FM}}^{(m)}(\theta;\mathcal{B},\epsilon,\tau)\right],
    \qquad \theta_{k,0}^{(m)}=\theta_{\mathrm{pre}}^{(m)}.
    \label{eq:task-training-objective}
\end{equation}
Here $\mathcal{B}$ is a minibatch of $B$ demonstration samples, $\epsilon$ is Gaussian action noise, $\tau$ is the sampled flow time, and $\theta_{\mathrm{pre}}^{(m)}$ is the official pretrained initialization. The flow-matching loss supervises the velocity field used to recover demonstration actions from noise. For \pizerofive, we jointly optimize the flow-matching loss and a cross-entropy loss on tokenized actions, with equal weights. Appendix~\ref{sec:appendix-training-objectives} gives the interpolation conventions, masks, and loss reductions.

\paragraph{Policy observations and control.}
The policy receives the current RGB images from the head and both wrist cameras, a task instruction, and measured robot state. The executor converts predicted end-effector targets through inverse kinematics, applies gripper commands, and controls base motion for mobile tasks. We use a 30\,Hz action-target clock and a 60\,Hz simulation clock. Policy inference details are provided in Appendix~\ref{sec:appendix-policy-inference}.

\paragraph{Agentic method.}
We use \gptastra~\cite{openai2026gpt6astra} as a frozen vision-language controller in a closed-loop tool-calling framework. At each decision step, the model receives the task instruction, head and wrist RGB images, measured robot state, and interaction history. It reasons about task progress and issues a structured command specifying absolute end-effector poses and gripper targets. An execution layer validates the command and converts it into joint trajectories through inverse kinematics and motion planning. Updated images, measured poses, and motion-status feedback then inform the next decision, allowing the model to revise unsuccessful actions. Further implementation details are given in Appendix~\ref{sec:appendix-agentic-configuration}.

\paragraph{Evaluation protocol.}
\label{sec:evaluation}
We evaluate each method for 20 simulation episodes per task, using evaluation instances separate from the training demonstrations. Before each batch, we fix the initial conditions, scoring specifications, model checkpoints, and execution settings. Scene-generation seeds are specified in each task configuration. The simulation deadline is the smaller of the configured task duration and the scoring-profile cap in Appendix~\ref{sec:appendix-evaluation-hyperparameters}.

\paragraph{Metrics.}
We report strict whole-task success rate (SR) and graded completion rate (CR). SR is the percentage of valid evaluation episodes satisfying all necessary goals, process constraints, and final-state conditions within budget. CR averages the graded task scores over the same episodes, expressed as a percentage of the maximum task score, and measures completion and execution quality. Successful episodes can receive less than full quality scores, while unsuccessful episodes can receive partial credit.

Atomic scores reflect physical success and execution quality; long-horizon scores combine goal completion, atomic performance, and process constraints (Equations~\ref{eq:atomic-score} and~\ref{eq:long-horizon-score}). Both use the common score maximum $S_{\max}$ and the hyperparameters in Appendix~\ref{sec:appendix-evaluation-hyperparameters}. Overall SR and CR are computed separately as weighted averages of the 20 per-task rates, using the same difficulty-based task weights, which sum to 100\% (Appendix~\ref{sec:appendix-tasks}).

\subsection{Benchmark Results}
\label{sec:benchmark-results}

The evaluation results support the effectiveness of \benchmark's difficulty design. Averaged within each difficulty tier in Appendix~\ref{sec:appendix-tasks}, the SR of both \pizerofive and \gptastra decreases as difficulty rises, and both reach 0 at the Moderate tier, confirming that the tiers distinguish different capability requirements.

The capability boundaries of the two methods are complementary: \gptastra outperforms the \pizerofive VLA policy on simple tasks but still falls short of state-of-the-art VLA models on difficult, precision-critical tasks. The per-task comparison shows that \gptastra's gap is concentrated in confined-space manipulation and precise alignment rather than in task length. Place Cola in Fridge, Load Plates into Dishwasher, and Flip Parcel Box require reaching into an enclosed space or precisely aligning objects and grippers; \pizerofive leads clearly on all three, and \gptastra's SR is at most one third of \pizerofive's. Conversely, on Place Fruit on Plate, which requires repeated pick-and-place, \gptastra succeeds on every episode, whereas \pizerofive typically places the first two fruits and fails on the third. Errors from individual grasps therefore accumulate across consecutive operations and remain a major bottleneck for VLA policies on long-horizon tasks.

Mobile manipulation exposes a more fundamental limitation. Across all five single-room and five cross-room mobile manipulation tasks, all three methods have an SR of 0: none completes a whole task in any evaluation episode. The unweighted mean CR across the five single-room tasks is 29.2\% for \pizerofive, 26.1\% for \groot, and 16.8\% for \gptastra; across the five cross-room tasks, it falls to 6.9\%, 6.7\%, and 11.2\%, respectively. These results show that partial progress and execution-quality credit do not translate into successful completion of long-horizon mobile manipulation tasks.

\FloatBarrier

\section{Conclusion}
\label{sec:conclusion}

We introduce \benchmark, a simulation benchmark for long-horizon household manipulation, and provide over 1,000 hours of human egocentric demonstrations paired with its tasks. The benchmark comprises 20 tasks spanning single-room fixed-base manipulation, single-room mobile manipulation, and cross-room mobile manipulation. The evaluation framework reports two metrics. Success rate (SR) measures the proportion of episodes in which the robot satisfies all task requirements, while completion rate (CR) uses graded scores to capture both task progress and execution quality. FastSim provides a unified platform for simulation data generation and policy evaluation, integrating a configuration-driven core, task and control plugins, physical outcome checks, and trajectory recording and replay. We evaluate \pizerofive~\cite{pi2025pi05} and \groot~\cite{nvidia2026gr00t17} policies trained separately for each task, along with an agentic method based on \gptastra~\cite{openai2026gpt6astra}. Although \gptastra leads on simple pick-and-place tasks, it falls short on precision-critical ones, and no method completes a long-horizon mobile manipulation task. Through atomic actions shared by humans and robots, \benchmark links the human egocentric demonstrations to the household tasks that robots perform in simulation. Together, the paired data and benchmark provide the research community with a common experimental platform for studying the downstream benefits of egocentric pretraining, how those benefits scale with data volume, and how efficiently pretraining methods use human demonstrations.

\section{Authors}
\label{sec:authors}

\subsection{Core Contributors}
Dongjiang Li$^{1,\dagger}$, Chenshuo Wang$^{1}$, Yang Zhang$^{1}$, Zimu Han$^{3}$, Wenshuo Zhou$^{1}$, Ning Qiao$^{1}$, Lei Kang$^{1}$, Fei Hu$^{1}$, Wenxuan Feng$^{1}$

\subsection{Contributors}
Shuguang Chu$^{1}$, Xiang Liu$^{1}$, Jiawei Li$^{1}$, Junwu Xiong$^{1}$, Chenguang Gui$^{1}$, Xiaotian Wang$^{1}$, Hao Dong$^{2}$, Yicheng Gong$^{1}$, Peng Cao$^{1,\dagger}$

\begingroup
\renewcommand\thefootnote{}%
\footnotetext{$^{1}$JD.com,  $^{2}$Peking University, $^{3}$Xi'an Jiaotong University.}%
\footnotetext{$^{\dagger}$Correspondence to: Dongjiang Li (\email{lidongjiang5@jd.com}), Peng Cao.}%
\endgroup
\clearpage
\bibliographystyle{plainnat}
\bibliography{joybench-references}
\clearpage
\appendix
\section{Task Details}
\label{sec:appendix-tasks}

Each task card includes an illustration, a language instruction, a brief description, a difficulty rating (Basic, Low, Moderate-low, Moderate, Moderate-high, High, Very high, or Highest), and a weight in the overall score. The cards also report the number of subtasks in the training procedure, the number of objects the robot interacts with, and the mean task duration.

\newcommand{\joytaskstats}[3]{%
    \textbf{Subtasks:} #1\quad\textbf{Objects:} #2\quad\textbf{Mean duration:} #3%
}

\newcommand{\joytaskcard}[9][0.23]{%
    \begingroup
    \tcbset{joytaskspacing/.style={}}%
    \if\relax\detokenize{#4}\relax\else
        \tcbset{joytaskspacing/.style={
            boxsep=0pt, top=0.75mm, bottom=0.75mm,
            before skip=1mm, after skip=1mm
        }}%
    \fi
    \begin{tcolorbox}[
        colback=white, colframe=black!15, boxrule=0.4pt,
        arc=1mm, left=2mm, right=2mm, top=2mm, bottom=2mm,
        before skip=2mm, after skip=2mm, joytaskspacing
    ]
        \begin{minipage}[c]{#1\linewidth}
            \if\relax\detokenize{#4}\relax
                \begingroup
                \setlength{\fboxsep}{0pt}%
                \color{black!20}%
                \fbox{\parbox[c][2.5cm][c]{\dimexpr\linewidth-2\fboxrule\relax}{\mbox{}}}%
                \endgroup
            \else
                #4%
            \fi
        \end{minipage}\hfill
        \begin{minipage}[c]{\dimexpr0.96\linewidth-#1\linewidth\relax}
            \hypertarget{task-#2}{}%
            {\color{jingdongred}\textbf{#3}}\par\smallskip
            {\small\textbf{Difficulty:} #7\quad\textbf{Weight:} #8\par #9\par}\smallskip
            \small\textbf{Instruction:} #5\par\smallskip
            \textbf{Description:} #6\par
        \end{minipage}
    \end{tcolorbox}%
    \endgroup
}

\tcbset{
    joy sequence text font/.store in=\joysequencetextfont,
    joy sequence opener/.style={
        left=3.5mm, right=3.5mm, top=4mm, bottom=4mm,
        before skip=4mm, after skip=9mm,
        height from={0.43\textheight} to {\textheight}, valign=center,
        joy sequence text font=\normalsize,
        before upper={\setlength{\smallskipamount}{7pt}}
    }
}

\newcommand{\joytasksequencecard}[9][]{%
    \begin{tcolorbox}[
        colback=white, colframe=black!15, boxrule=0.4pt,
        arc=1mm, boxsep=0pt, left=2mm, right=2mm, top=1.25mm, bottom=1.25mm,
        before skip=1mm, after skip=1mm, joy sequence text font=\small, #1
    ]
        \hypertarget{task-#2}{}%
        {\color{jingdongred}\textbf{#3}}\par\smallskip
        {\small\textbf{Difficulty:} #7\quad\textbf{Weight:} #8\qquad #9\par}\smallskip
        \noindent#4\par\joysequencetextfont
        \if\relax\detokenize{#5}\relax\else
            \smallskip\textbf{Instruction:} #5\par
        \fi
        \if\relax\detokenize{#6}\relax\else
            \smallskip\textbf{Description:} #6\par
        \fi
    \end{tcolorbox}%
}

\subsection{Single-Room Fixed-Base Manipulation}
\label{sec:appendix-fixed-base}

\joytaskcard[0.35]{fixed-base-arrange-cups-and-plates}{Arrange Cups and Plates}
    {\includegraphics[width=\linewidth]{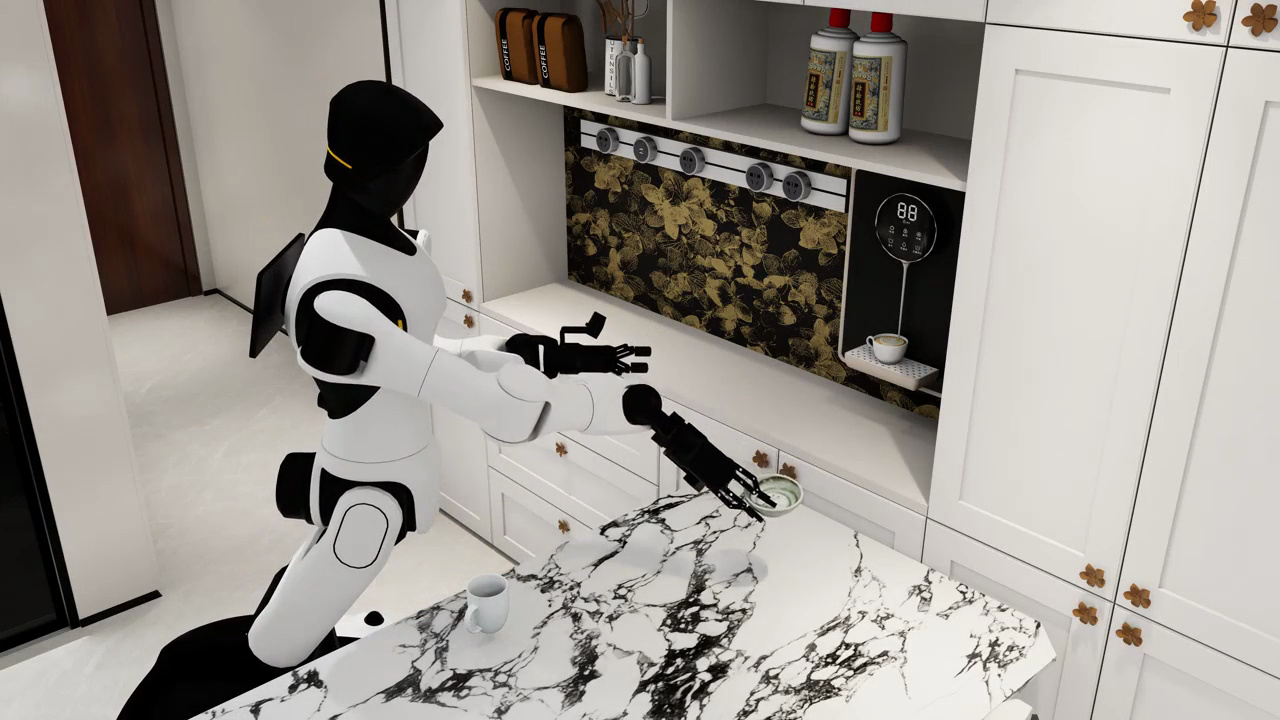}} 
    {Pick up the mug and the dish and place them on the target table.} 
    {There are a mug and a plate on the kitchen counter, with a target table nearby. The robot needs to pick up both objects and place them on the table while keeping its base stationary.} 
    {Low} 
    {3\%} 
    {\joytaskstats{4}{3}{33.92~s}}

\joytaskcard[0.35]{fixed-base-load-plates-into-dishwasher}{Load Plates into Dishwasher}
    {\includegraphics[width=\linewidth]{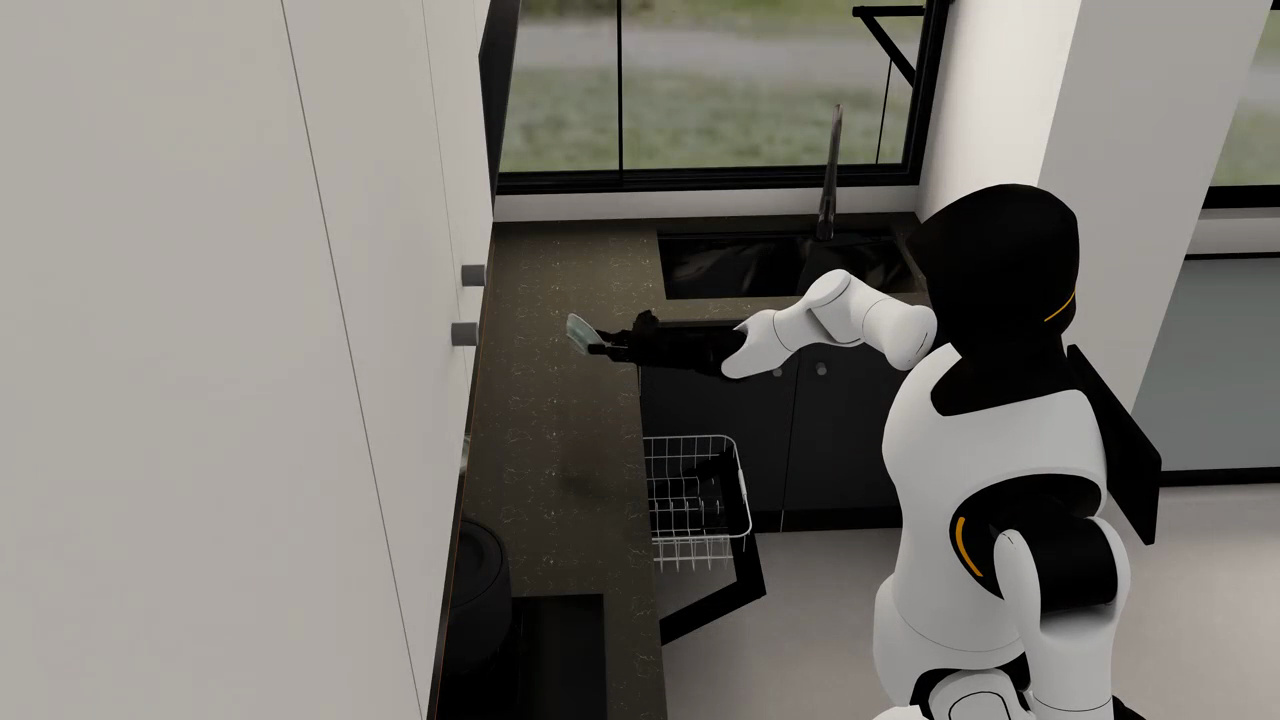}} 
    {Pick up the dirty dish and place it in the open dishwasher.} 
    {There is a dirty plate on the counter beside an open dishwasher. The robot needs to grasp the plate by its rim, align it with the dishwasher rack, and lower it into the rack before releasing it.} 
    {Low} 
    {3\%} 
    {\joytaskstats{2}{2}{11.30~s}}

\joytaskcard[0.35]{fixed-base-place-cola-in-fridge}{Place Cola in Fridge}
    {\includegraphics[width=\linewidth]{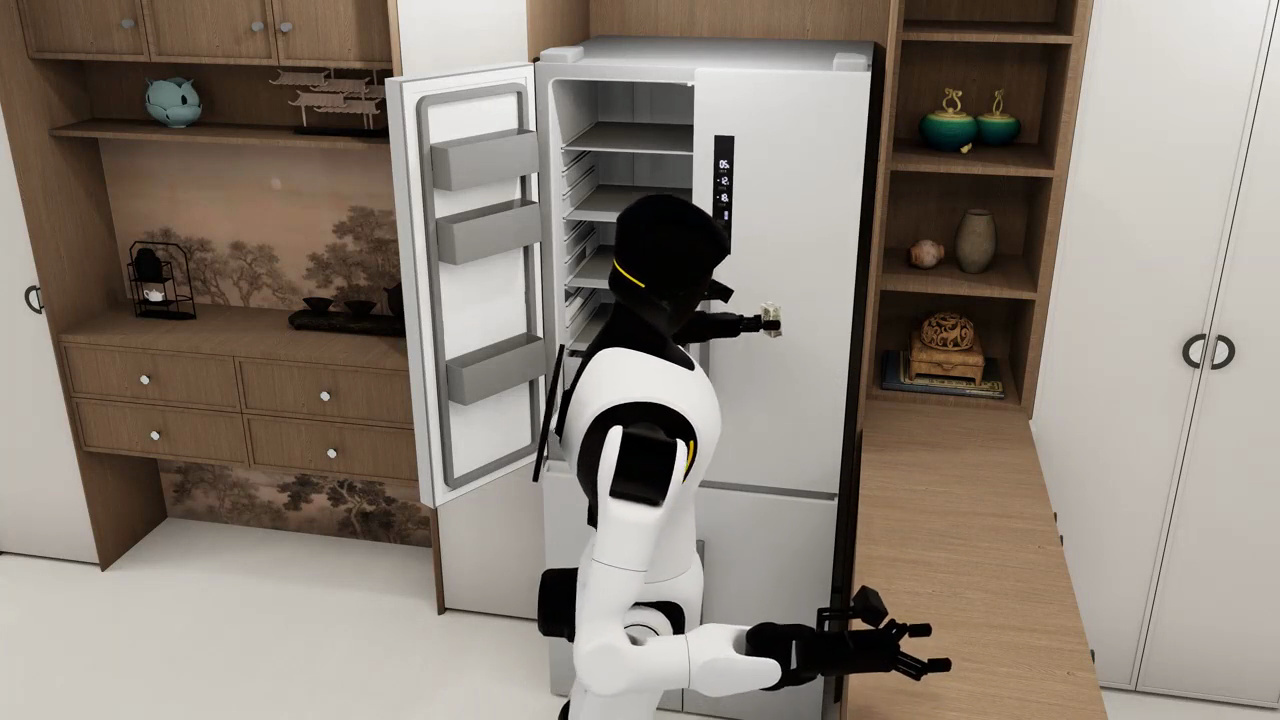}} 
    {Place the boxed beverage into the refrigerator.} 
    {There is a boxed beverage on the counter beside an open refrigerator. The robot needs to pick up the beverage, turn its upper body toward the refrigerator, and place the beverage upright on an interior shelf.} 
    {Low} 
    {3\%} 
    {\joytaskstats{3}{2}{18.53~s}}

\joytaskcard[0.35]{fixed-base-place-milk-in-microwave}{Place Milk in Microwave}
    {\includegraphics[width=\linewidth]{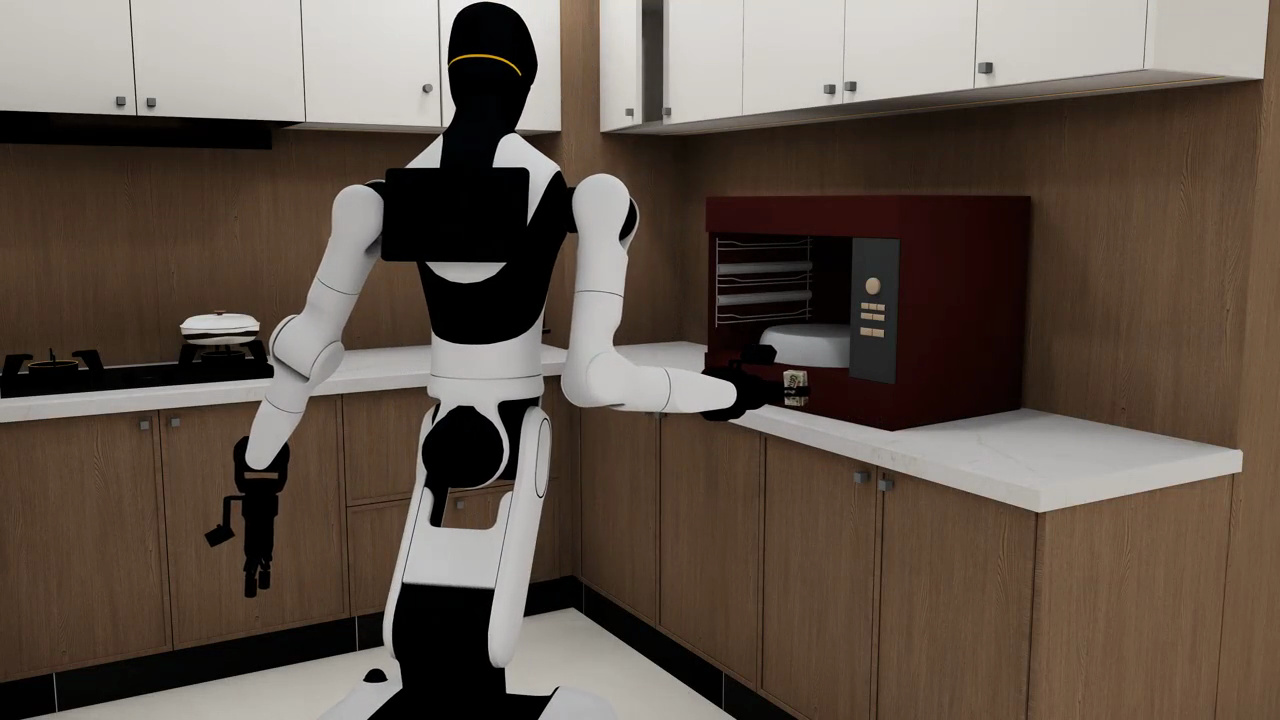}} 
    {Pick up the boxed beverage and place it in the microwave.} 
    {There is a boxed beverage on the counter beside an open microwave. The robot needs to grasp the beverage, move it through the microwave opening, and place it upright inside before releasing it.} 
    {Low} 
    {3\%} 
    {\joytaskstats{2}{2}{18.86~s}}

\joytaskcard[0.35]{fixed-base-dispense-coffee}{Dispense Coffee}
    {\includegraphics[width=\linewidth]{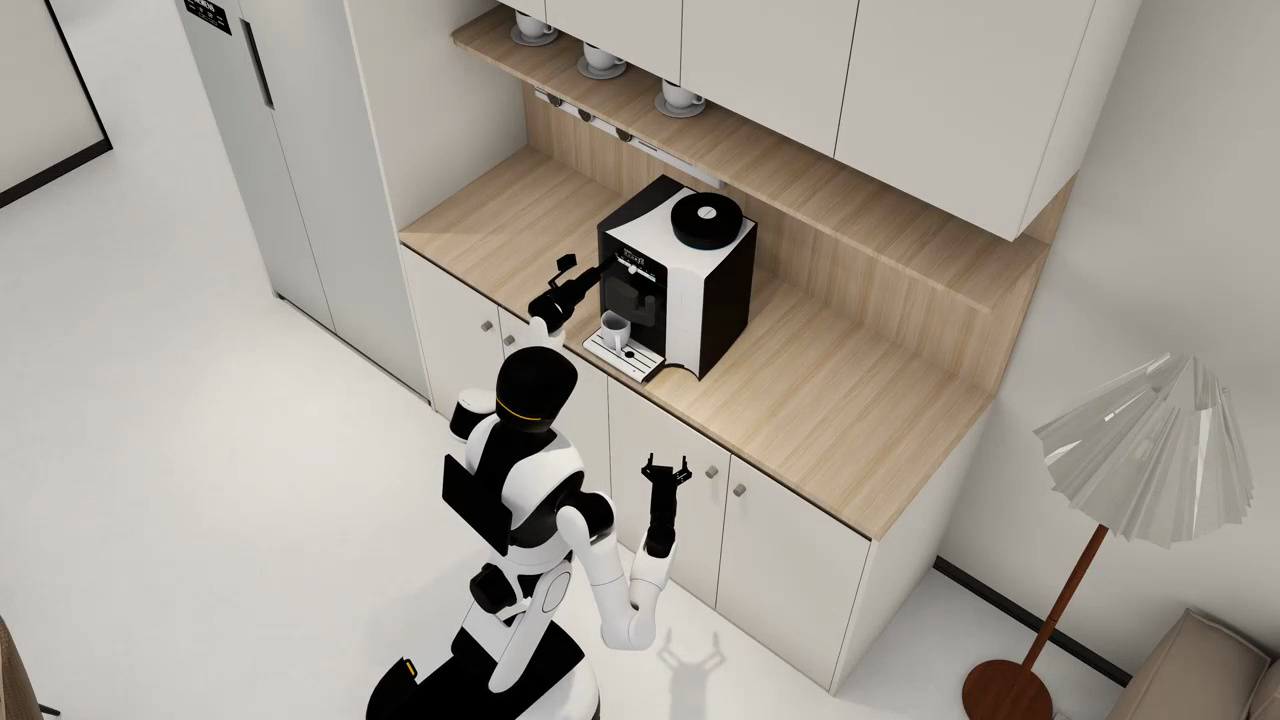}} 
    {Pick up the cup, make coffee with the coffee machine, and place the cup back on the table.} 
    {There is an empty cup beside a coffee machine. The robot needs to place the cup beneath the outlet, press the dispensing button, and wait for the coffee to finish dispensing. It then retrieves the filled cup and places it back on the table.} 
    {Moderate} 
    {5\%} 
    {\joytaskstats{5}{3}{74.29~s}}

\clearpage
\joytaskcard[0.35]{fixed-base-place-fruit-on-plate}{Place Fruit on Plate}
    {\includegraphics[width=\linewidth]{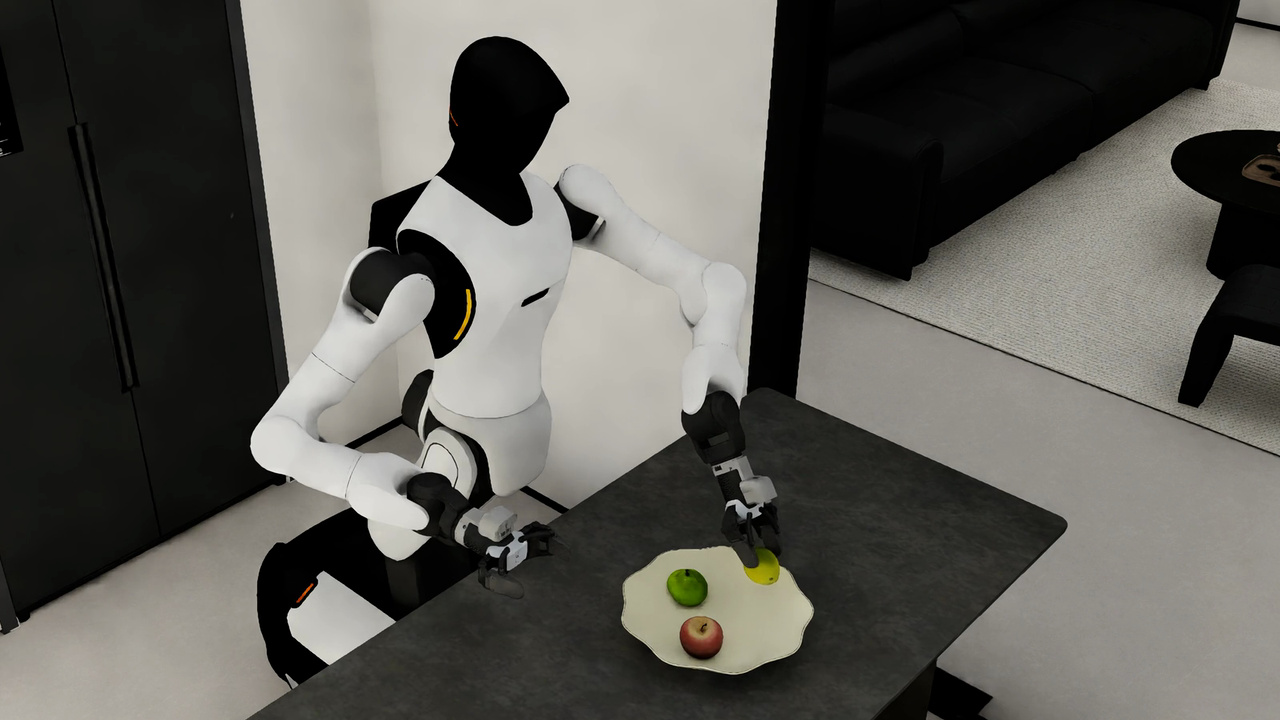}} 
    {Pick up the fruits and place them on the plate.} 
    {There are an apple, a pear, and a lemon around an empty plate on the table. The robot needs to pick up the three fruits one piece at a time and place all of them on the plate without displacing the pieces already placed.} 
    {Basic} 
    {2\%} 
    {\joytaskstats{6}{4}{35.67~s}}

\vfill
\joytaskcard[0.35]{fixed-base-place-parcel-boxes}{Place Parcel Boxes}
    {\includegraphics[width=\linewidth]{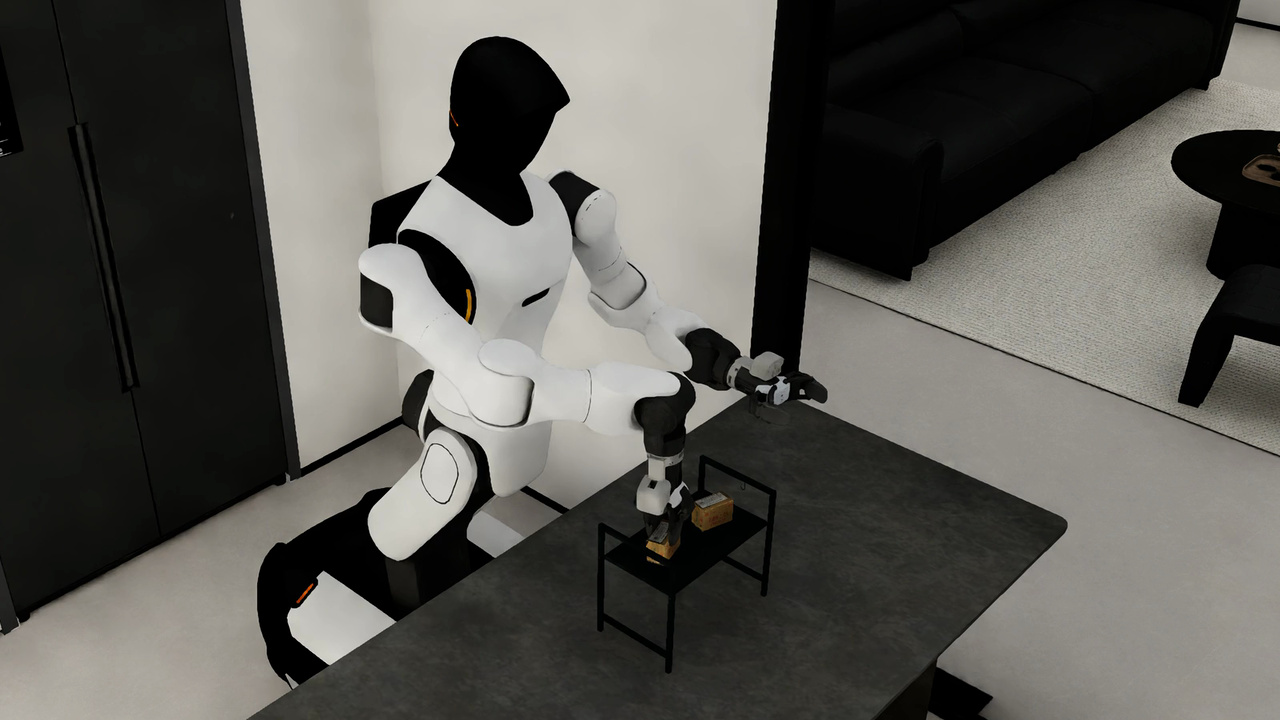}} 
    {Move the two cardboard boxes onto the upper shelf.} 
    {There are two cardboard boxes in front of a shelf on the table. The robot needs to grasp and lift each box, then place both boxes securely on the upper shelf.} 
    {Basic} 
    {2\%} 
    {\joytaskstats{4}{3}{41.82~s}}

\vfill
\joytaskcard[0.35]{fixed-base-flip-parcel-box}{Flip Parcel Box}
    {\includegraphics[width=\linewidth]{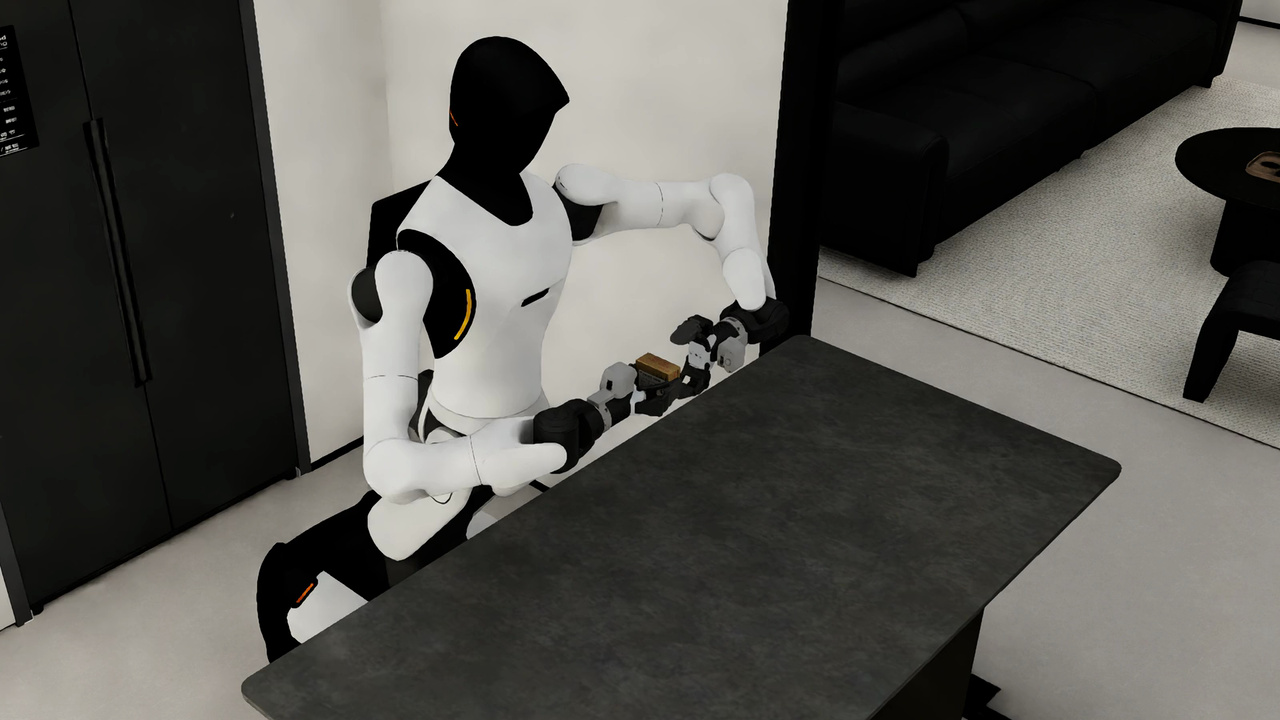}} 
    {Flip the cardboard box so that its label faces up.} 
    {There is a cardboard box with its label facing down on the table. The robot is required to lift the box with the left gripper, transfer it to the right gripper while turning it over, and place it back with the label facing up.} 
    {Moderate-low} 
    {4\%} 
    {\joytaskstats{3}{2}{25.37~s}}

\vfill
\joytaskcard[0.35]{fixed-base-place-cosmetics-in-slots}{Place Cosmetics in Slots}
    {\includegraphics[width=\linewidth]{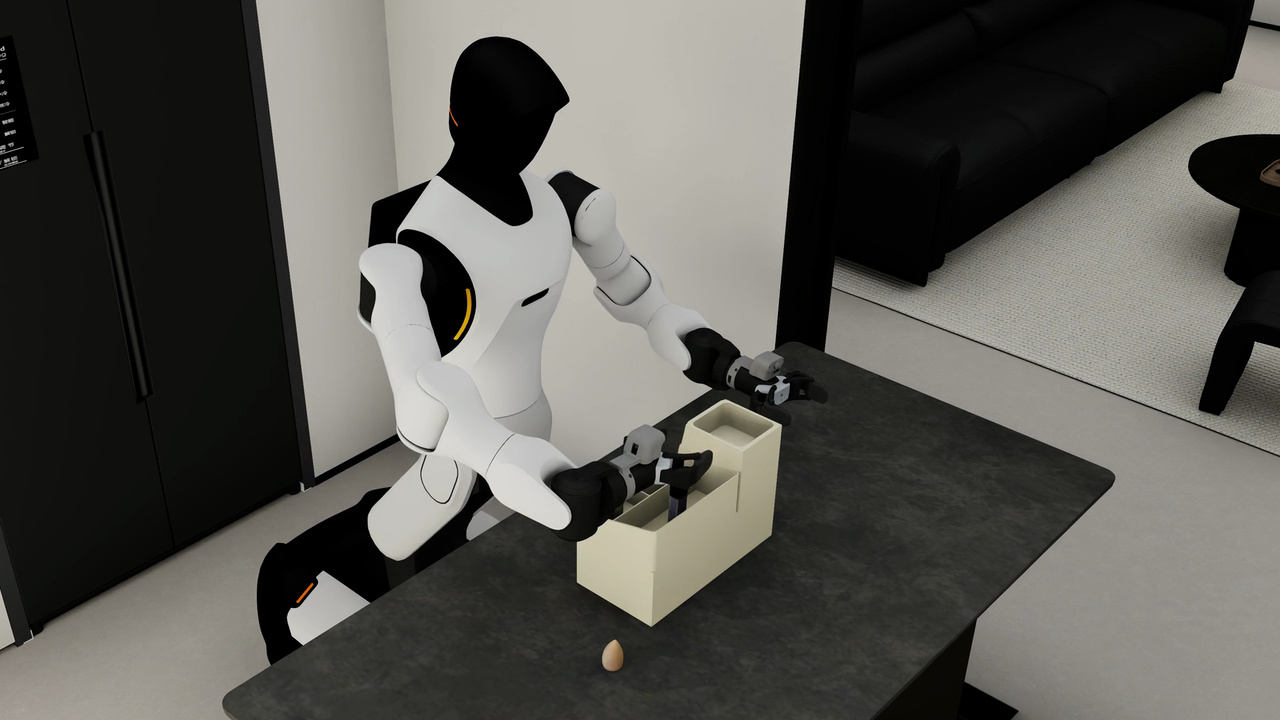}} 
    {Organize the three cosmetics.} 
    {There are cosmetic items and a compartmentalized organizer on the table. The robot needs to pick up the target cosmetics individually, align each item with its designated slot, and place it inside the organizer.} 
    {Moderate-low} 
    {4\%} 
    {\joytaskstats{6}{4}{20.15~s}}

\vfill
\joytaskcard[0.35]{fixed-base-connect-phone-charger}{Connect Phone Charger}
    {\includegraphics[width=\linewidth]{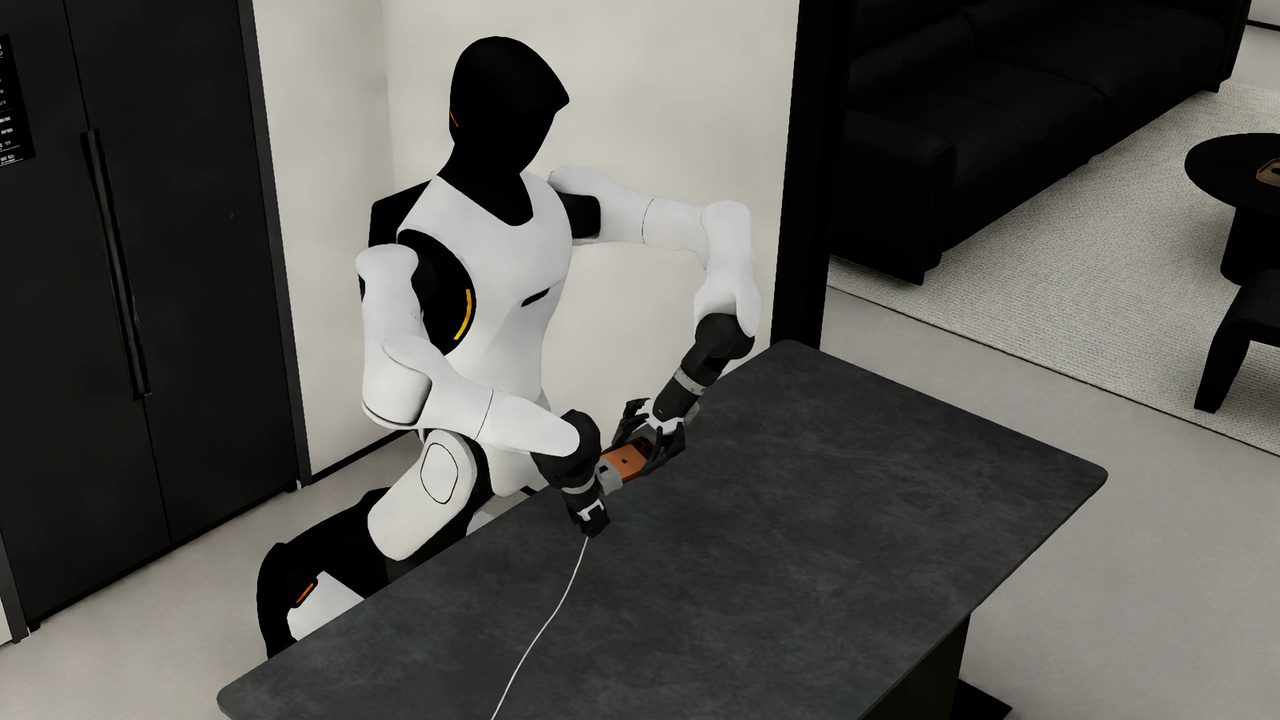}} 
    {Pick up the charging cable and insert its connector into the phone charging port.} 
    {There are a phone and a charging cable on the table. The robot needs to grasp the connector with the right gripper and hold the phone with the left. It then aligns and inserts the connector into the charging port before releasing it and returning the phone to the table.} 
    {Moderate} 
    {5\%} 
    {\joytaskstats{4}{3}{60.70~s}}

\clearpage
\subsection{Single-Room Mobile Manipulation}
\label{sec:appendix-single-room}

\joytasksequencecard[joy sequence opener]{single-room-set-the-table}{Set the Table}
    {%
        \includegraphics[width=0.192\linewidth]{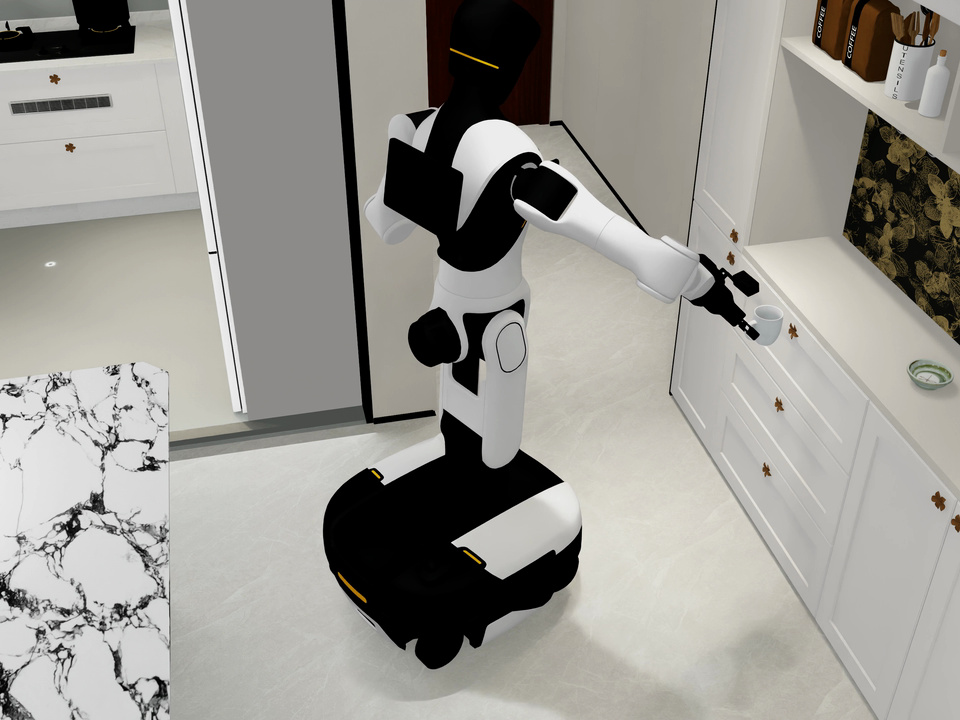}\hfill%
        \includegraphics[width=0.192\linewidth]{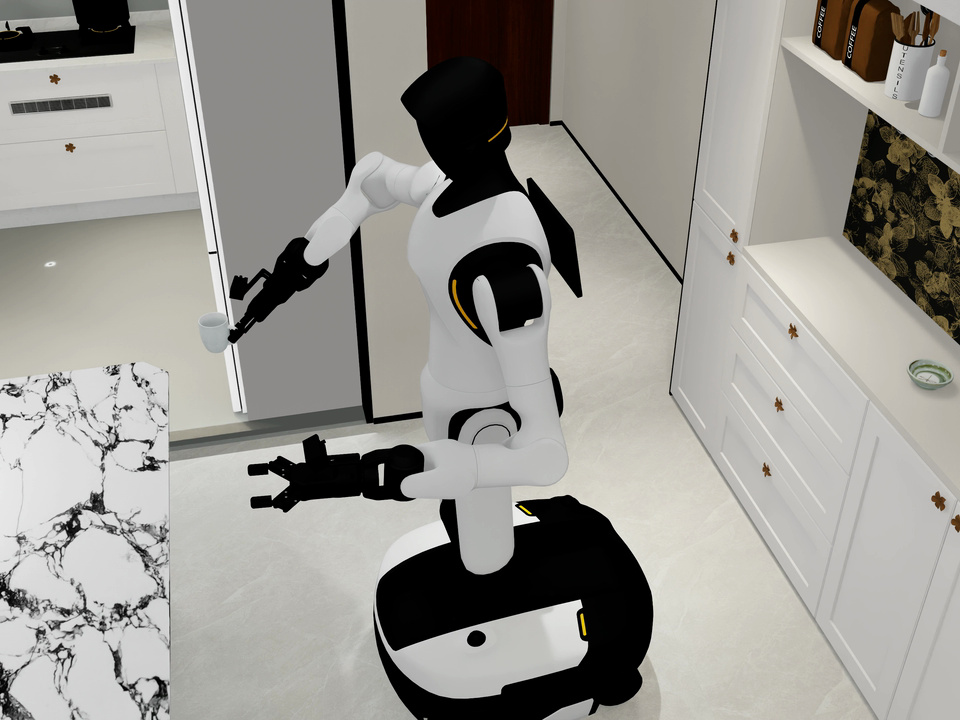}\hfill%
        \includegraphics[width=0.192\linewidth]{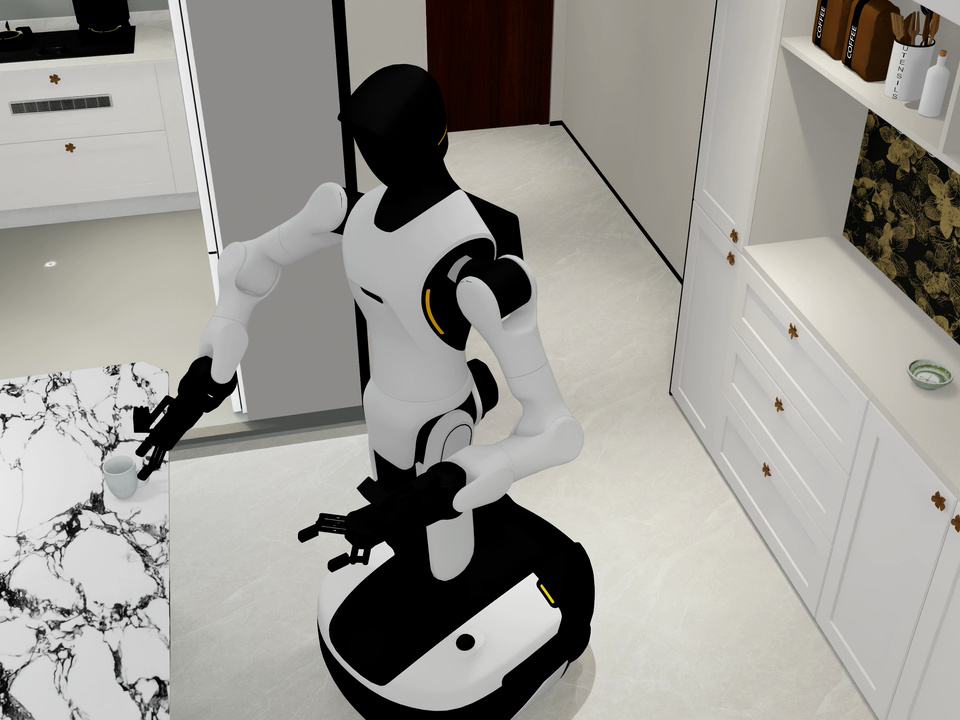}\hfill%
        \includegraphics[width=0.192\linewidth]{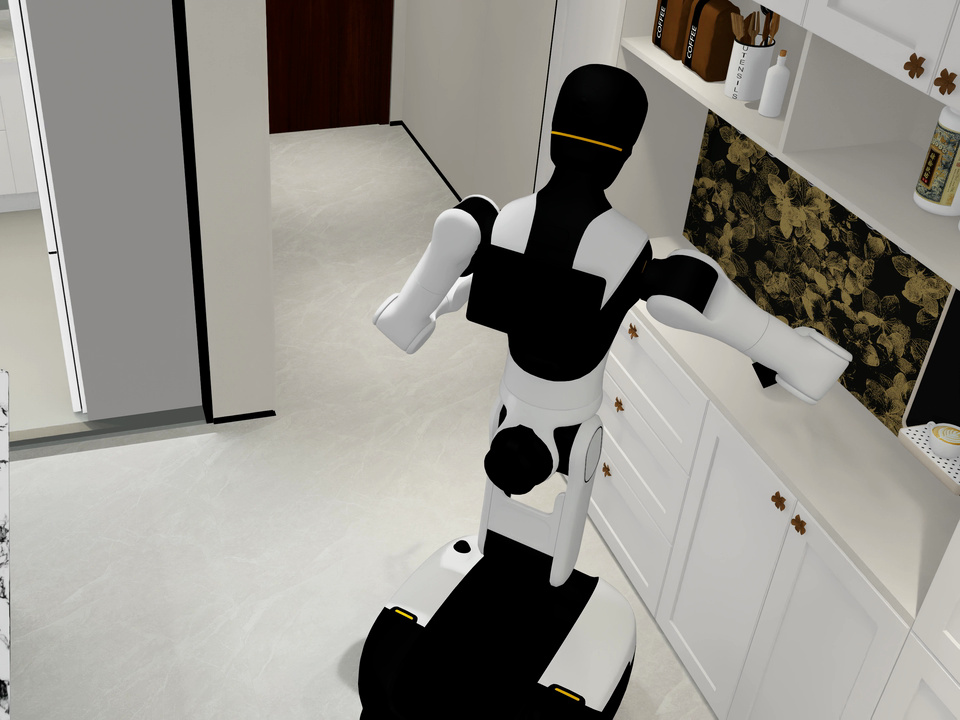}\hfill%
        \includegraphics[width=0.192\linewidth]{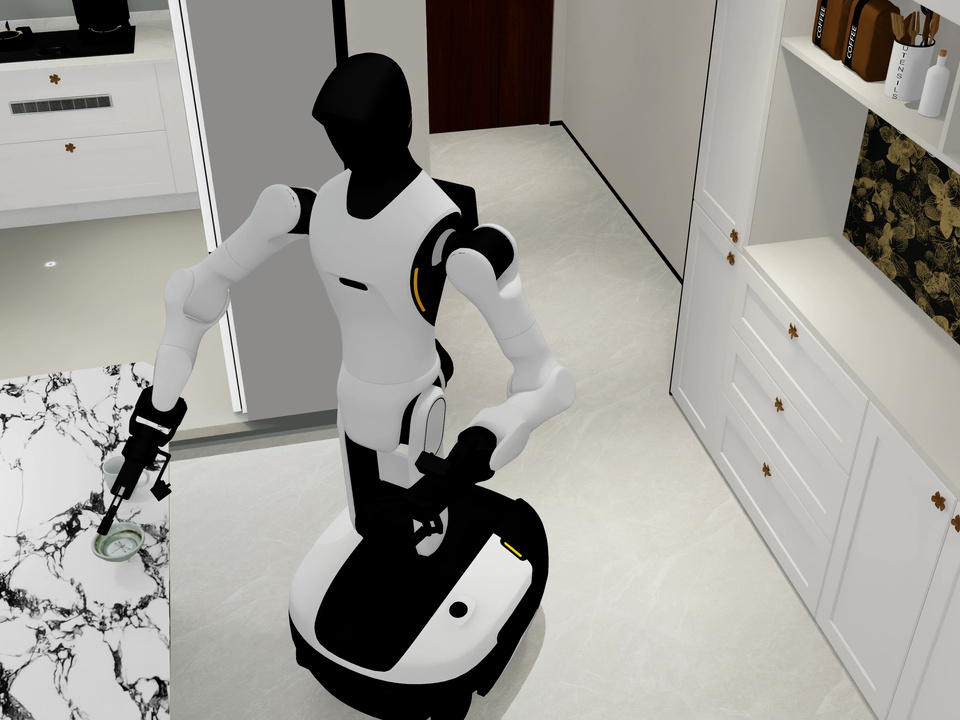}%
    } 
    {Set the dining table with the two cups. Approach the first cup, open the right gripper, grasp the cup by its handle, and lift it upright. Navigate within the room to the dining table, avoiding furniture and obstacles. Place the first cup upright at the upper-right place on the table, open the right gripper to release it, and withdraw the arm clear. Return to the pickup area for the second cup. Grasp the second cup by its handle with the right gripper and carry it upright to the dining table. Place the second cup upright at the center of the table, release it, and move the arm clear. Keep the cups stable throughout transport and placement.} 
    {There are two cups in a pickup area and a dining table in the same room. The robot needs to carry the cups to the table one at a time, returning to the pickup area between deliveries. Both cups must be placed upright at their designated positions while the robot navigates around furniture.} 
    {Moderate} 
    {5\%} 
    {\joytaskstats{8}{3}{58.42~s}}

\joytasksequencecard[joy sequence opener]{single-room-clean-up-after-meal}{Clean Up After Meal}
    {%
        \includegraphics[width=0.192\linewidth]{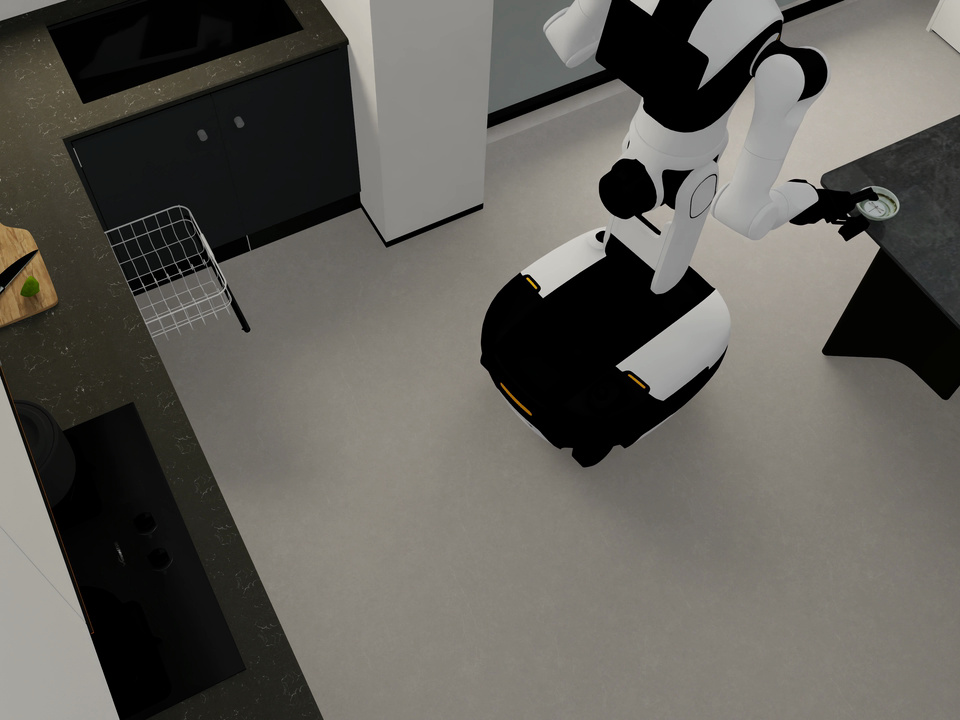}\hfill%
        \includegraphics[width=0.192\linewidth]{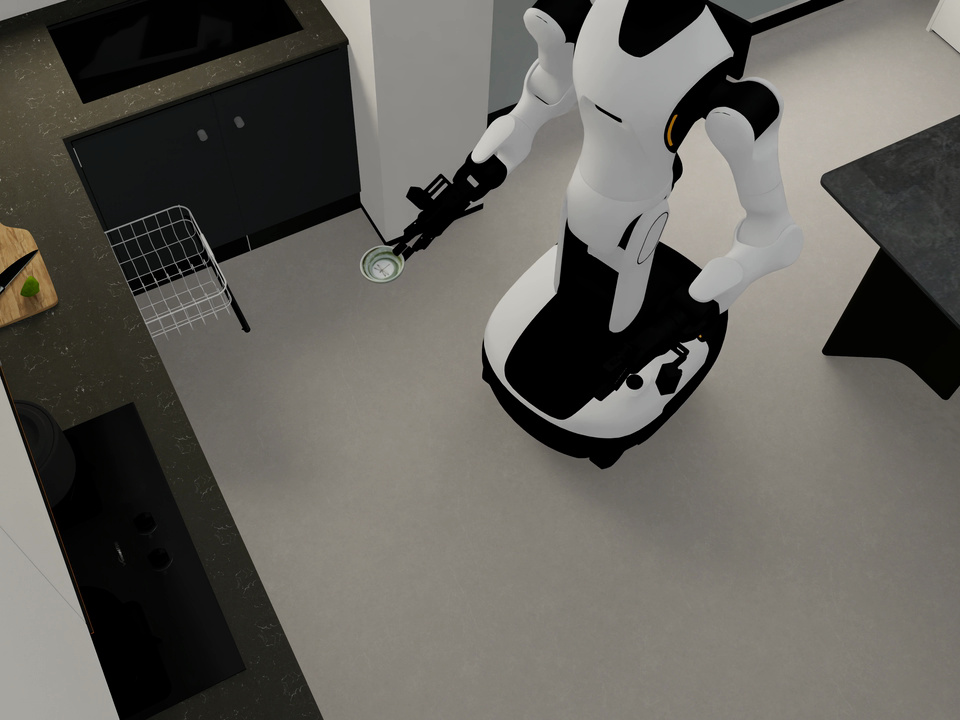}\hfill%
        \includegraphics[width=0.192\linewidth]{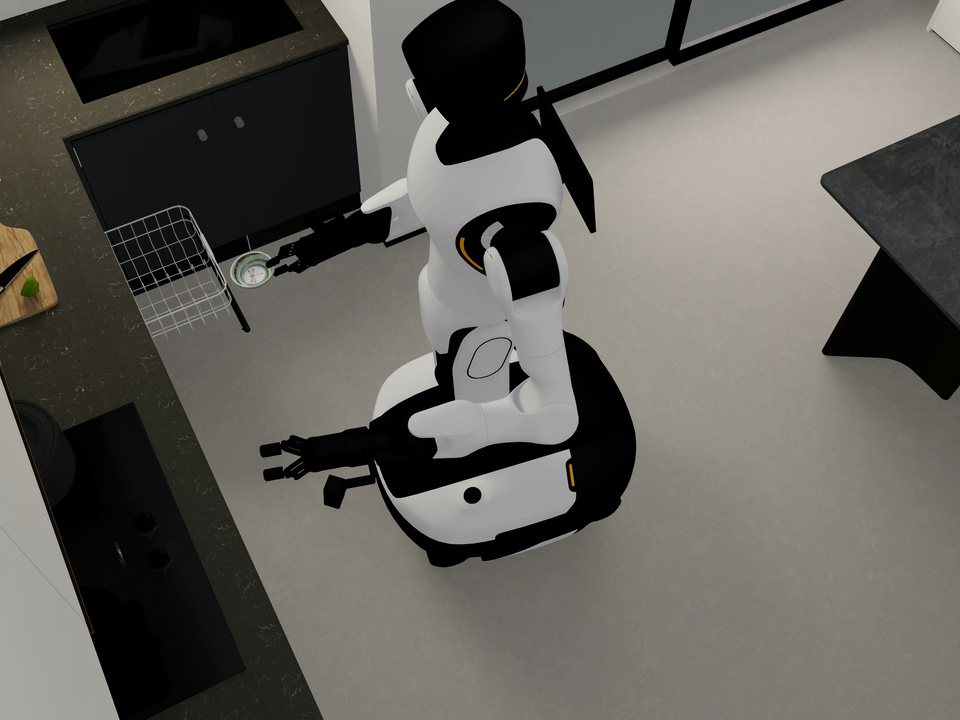}\hfill%
        \includegraphics[width=0.192\linewidth]{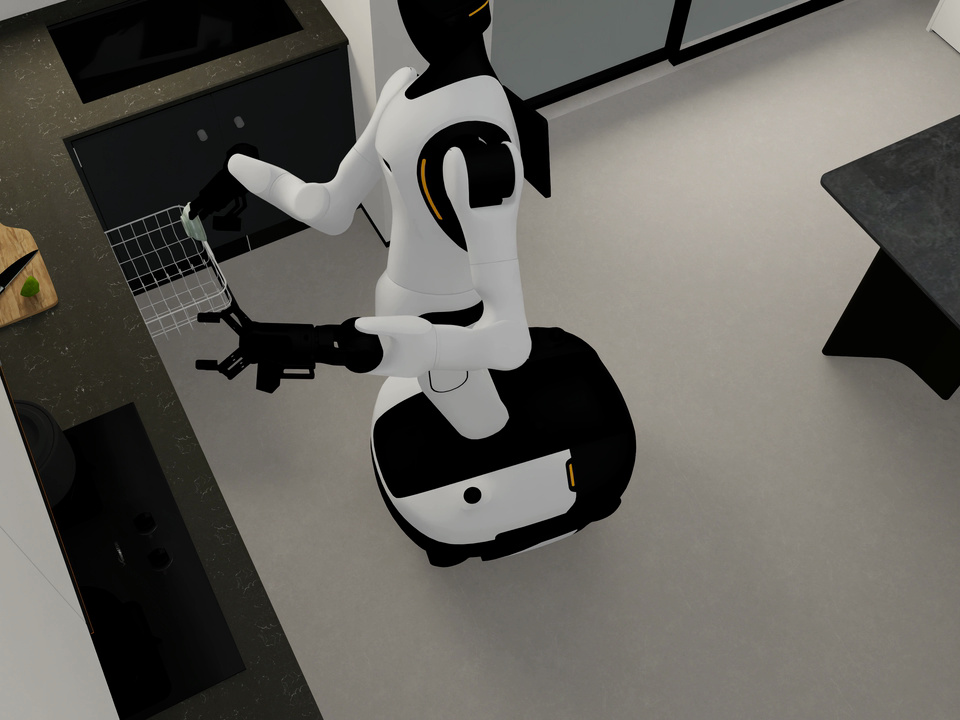}\hfill%
        \includegraphics[width=0.192\linewidth]{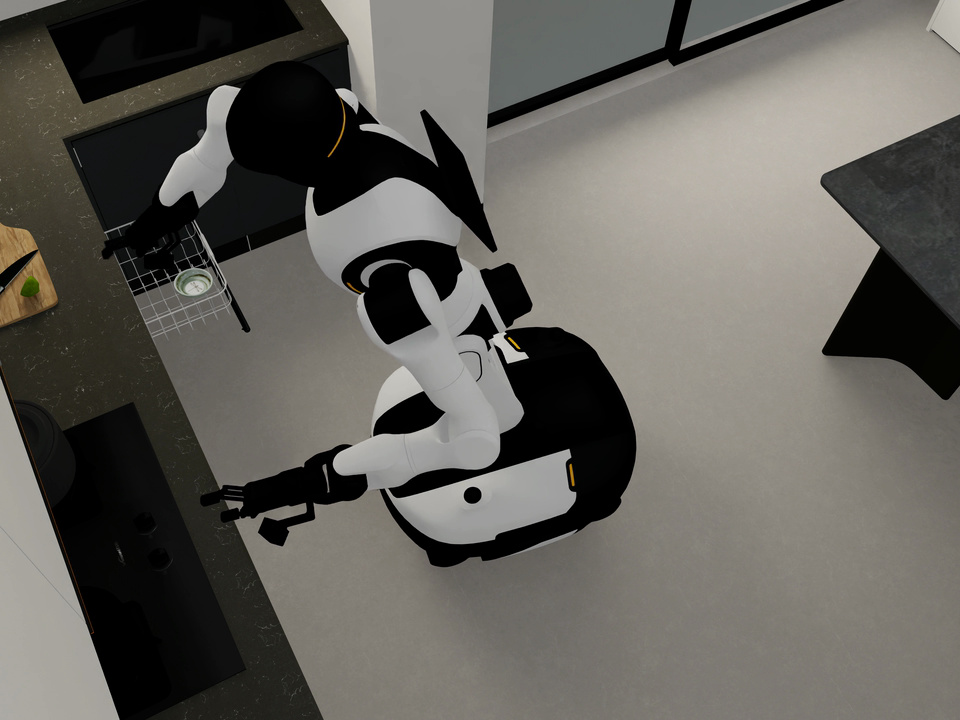}%
    } 
    {Clear the dishes after the meal. Navigate within the room to the plate pickup counter while avoiding furniture and obstacles. Open the right gripper, grasp the dirty plate by its rim, and lift it clear of the counter. Move the plate carefully to the dish rack, align it with the rack slot, lower it into place, release it, and withdraw the arm. Navigate to the cup pickup area, open the right gripper, grasp the dirty cup by its handle, and lift it upright. Carry the cup upright to the filter basket, lower it into the basket and release it. Keep the dishes stable throughout grasping, navigation, and placement.} 
    {There are a dirty plate and a dirty cup at pickup locations in the room, with a dish rack and a filter basket nearby. The robot needs to carry the plate to the rack and place it in a slot, then collect the cup and place it in the basket. The dishes must remain stable during transport and placement.} 
    {Moderate} 
    {5\%} 
    {\joytaskstats{8}{4}{58.60~s}}

\joytasksequencecard{single-room-restock-the-fridge}{Restock the Fridge}
    {%
        \includegraphics[width=0.192\linewidth]{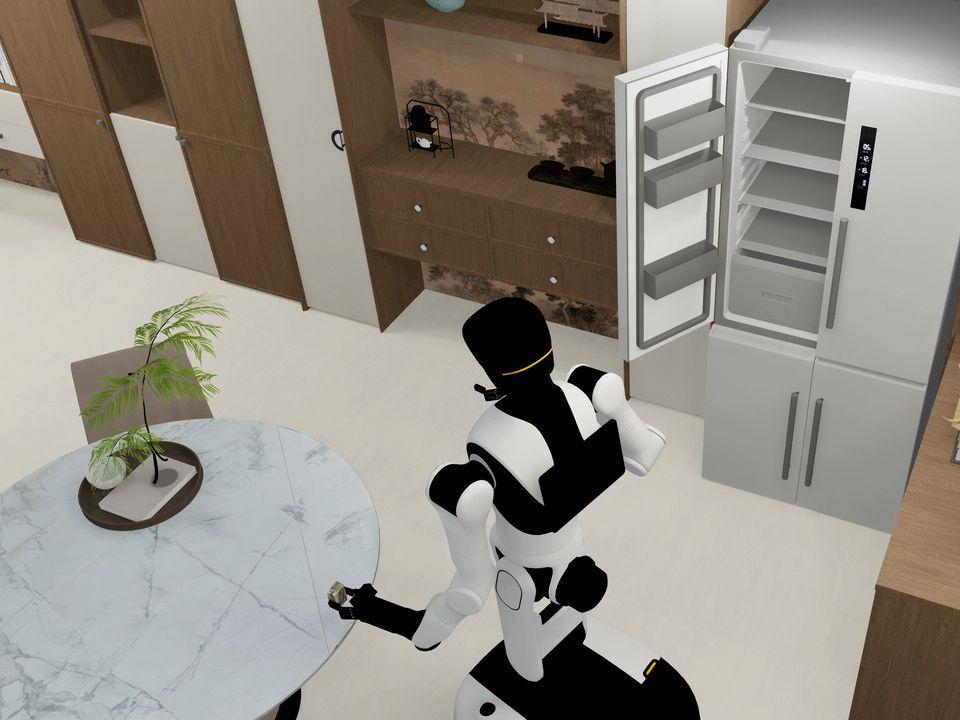}\hfill%
        \includegraphics[width=0.192\linewidth]{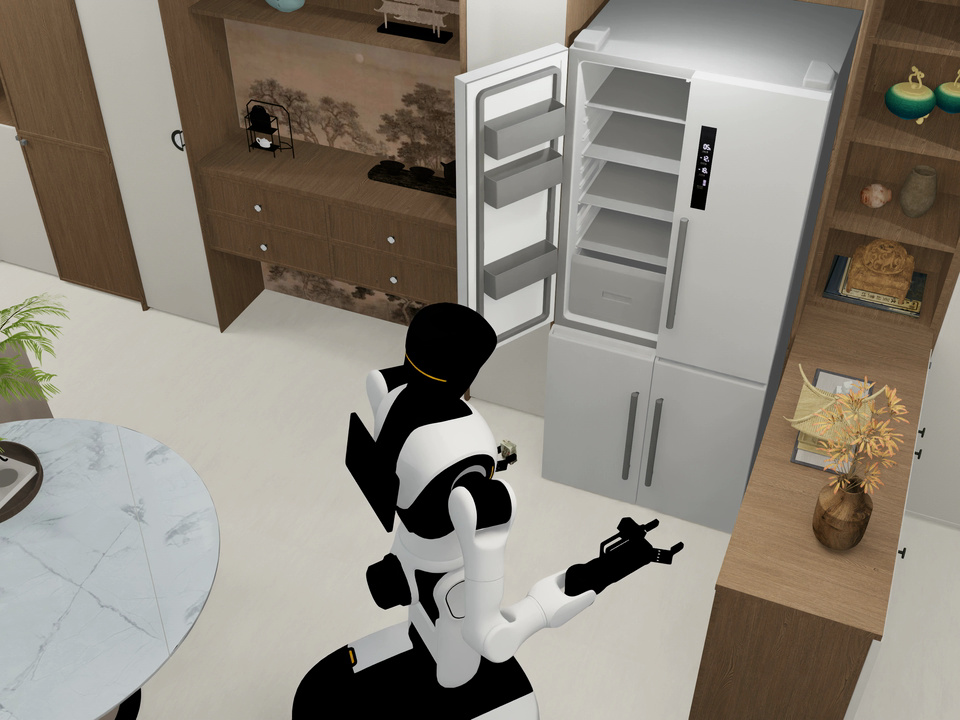}\hfill%
        \includegraphics[width=0.192\linewidth]{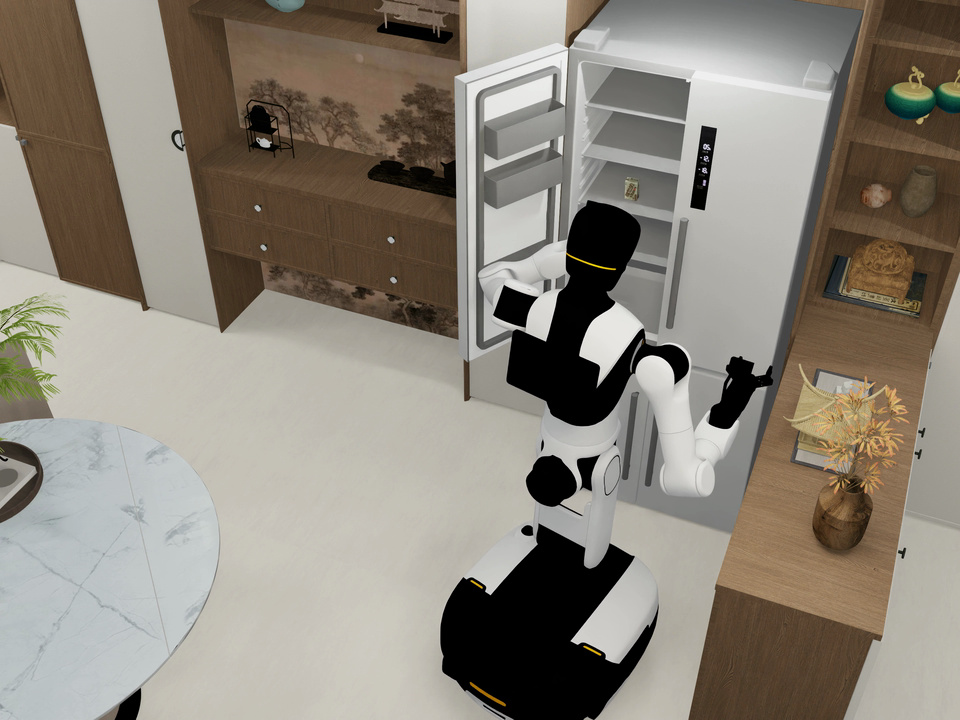}\hfill%
        \includegraphics[width=0.192\linewidth]{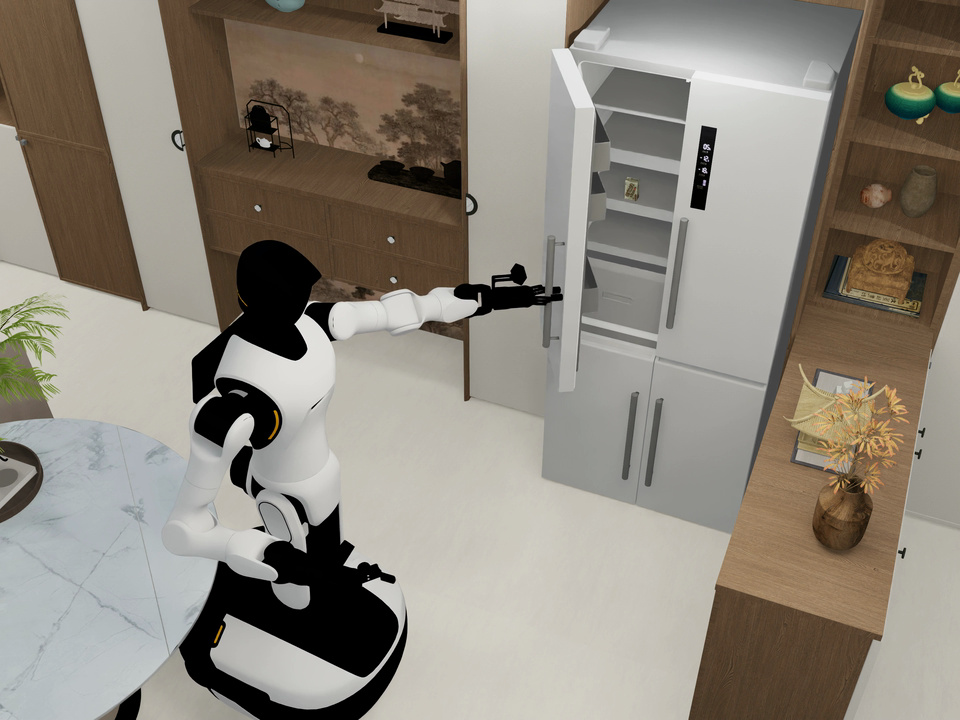}\hfill%
        \includegraphics[width=0.192\linewidth]{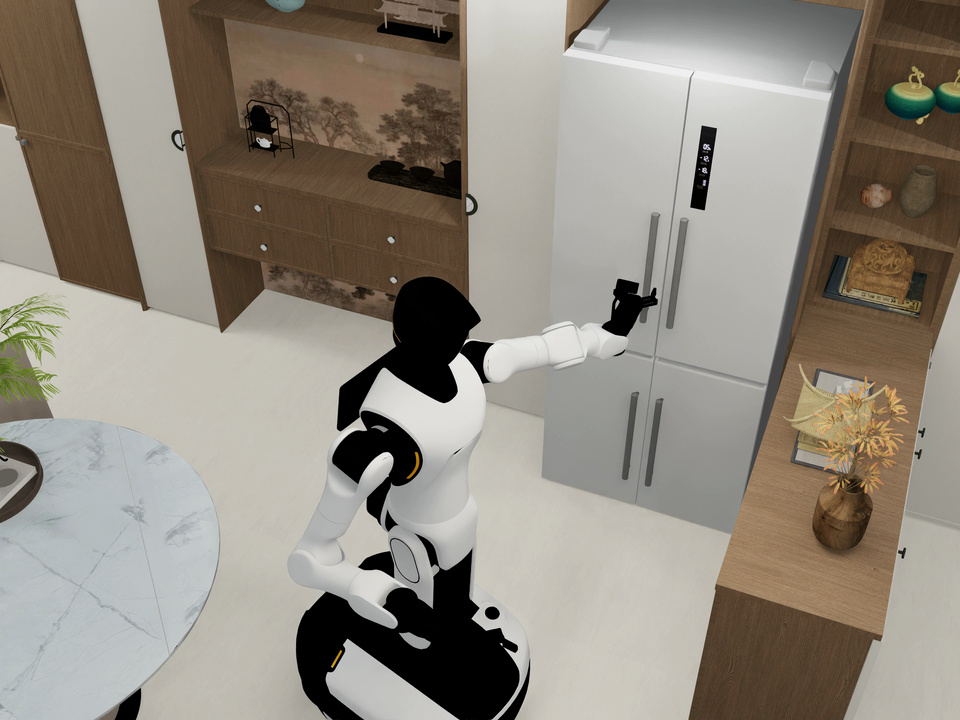}%
    } 
    {Restock the refrigerator with the boxed beverage. Open the left gripper, grasp the boxed beverage on the pickup counter with the left hand, lift it, and hold it securely for travel. Navigate to the refrigerator while avoiding furniture and obstacles. Use the right hand to grasp the refrigerator door handle, open the door, release the handle, and withdraw the right arm. Keep holding the beverage with the left hand, move to the placement position, align the beverage with the refrigerator shelf, insert it, lower it into place, release it, and withdraw the left arm. Move to the door-closing position, grasp the door handle with the left hand, close the refrigerator door, and release the handle.} 
    {There is a boxed beverage on a pickup counter and a refrigerator in the same room. The robot carries the beverage in its left hand and opens the refrigerator with its right. It places the beverage on the shelf, then closes the door with its left hand.} 
    {Moderate-high} 
    {6\%} 
    {\joytaskstats{5}{2}{149.30~s}}

\joytasksequencecard{single-room-heat-food-in-microwave}{Heat Food in Microwave}
    {%
        \includegraphics[width=0.192\linewidth]{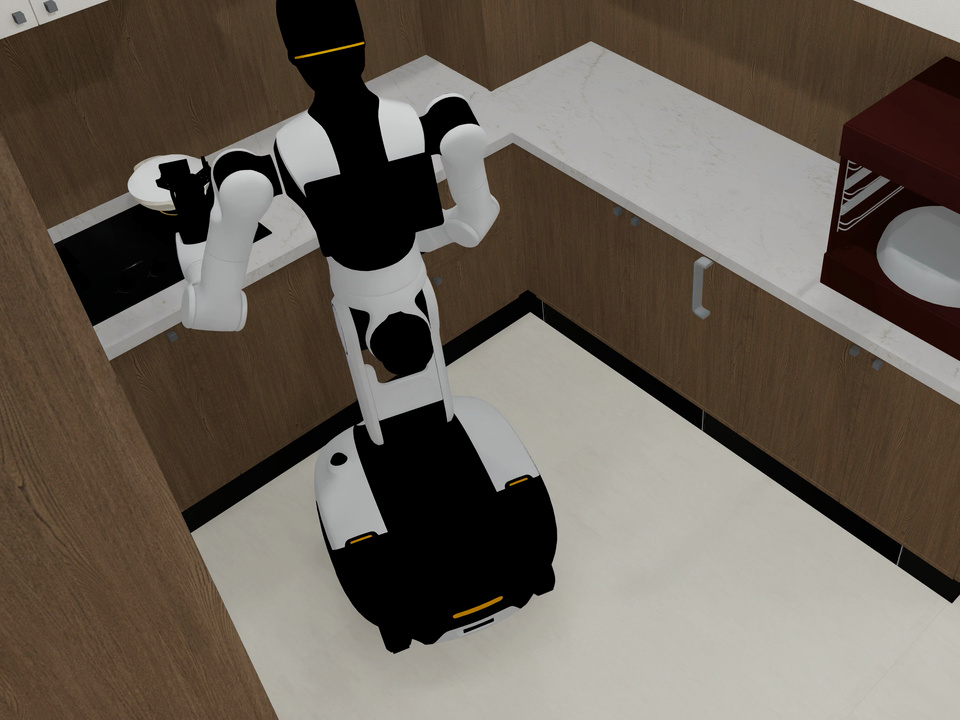}\hfill%
        \includegraphics[width=0.192\linewidth]{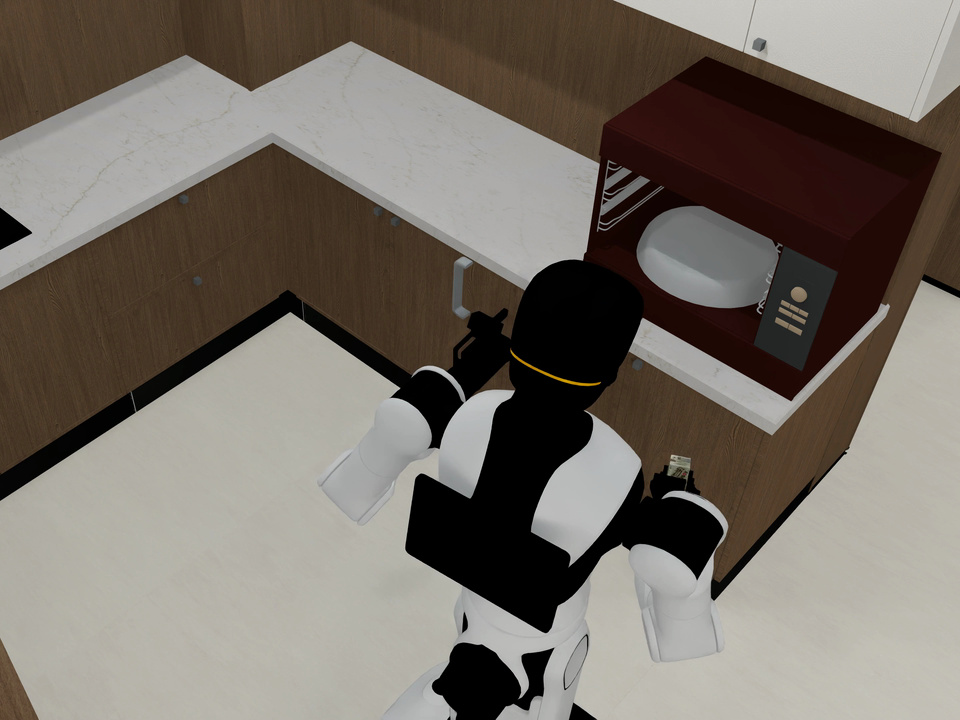}\hfill%
        \includegraphics[width=0.192\linewidth]{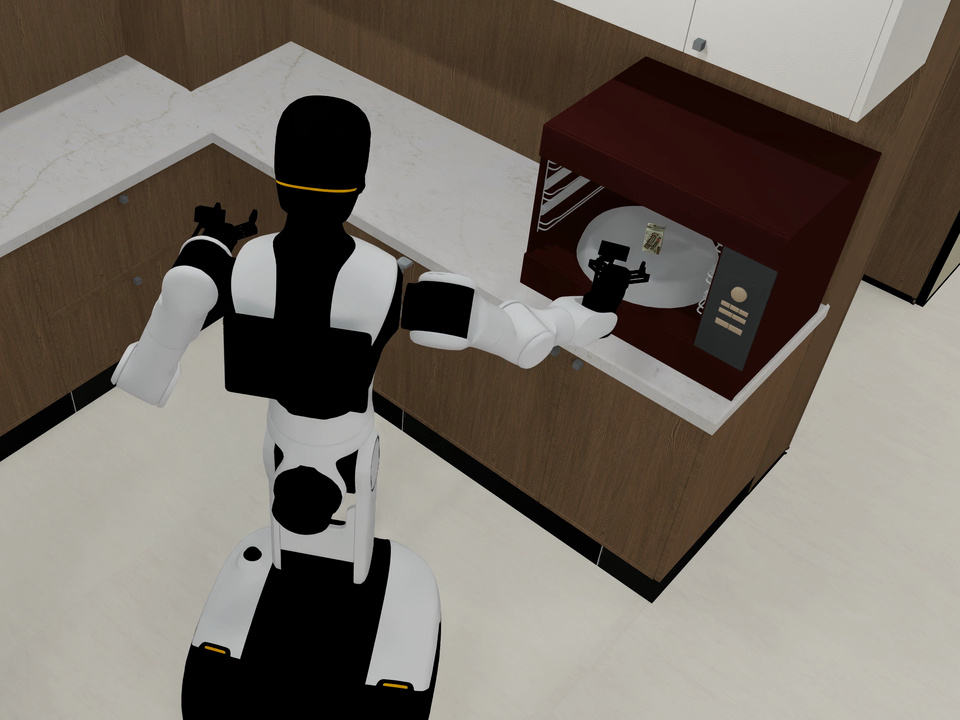}\hfill%
        \includegraphics[width=0.192\linewidth]{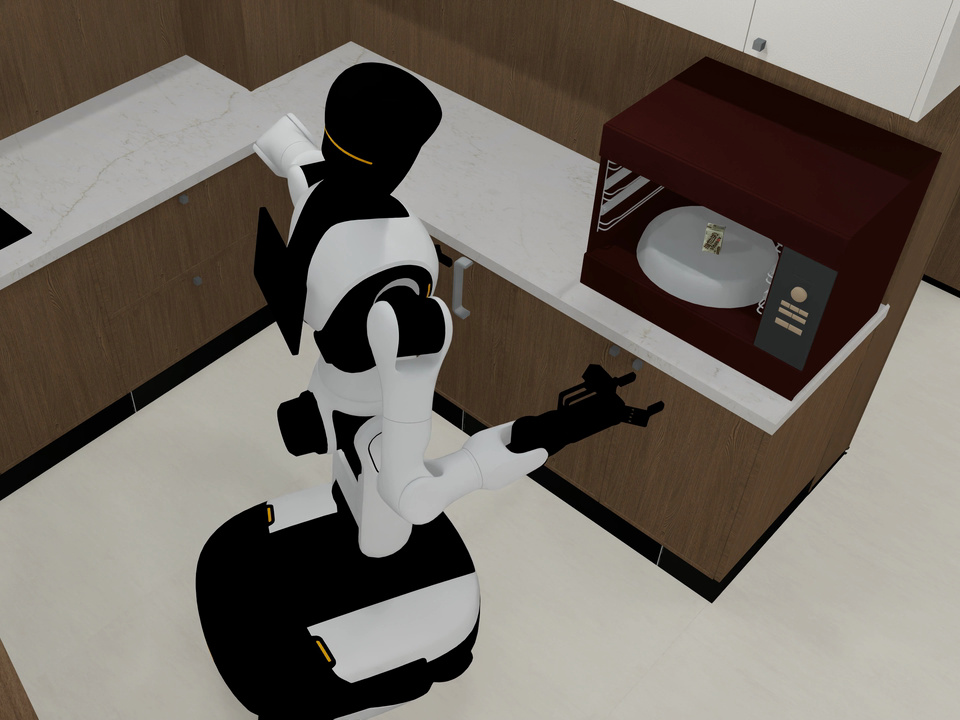}\hfill%
        \includegraphics[width=0.192\linewidth]{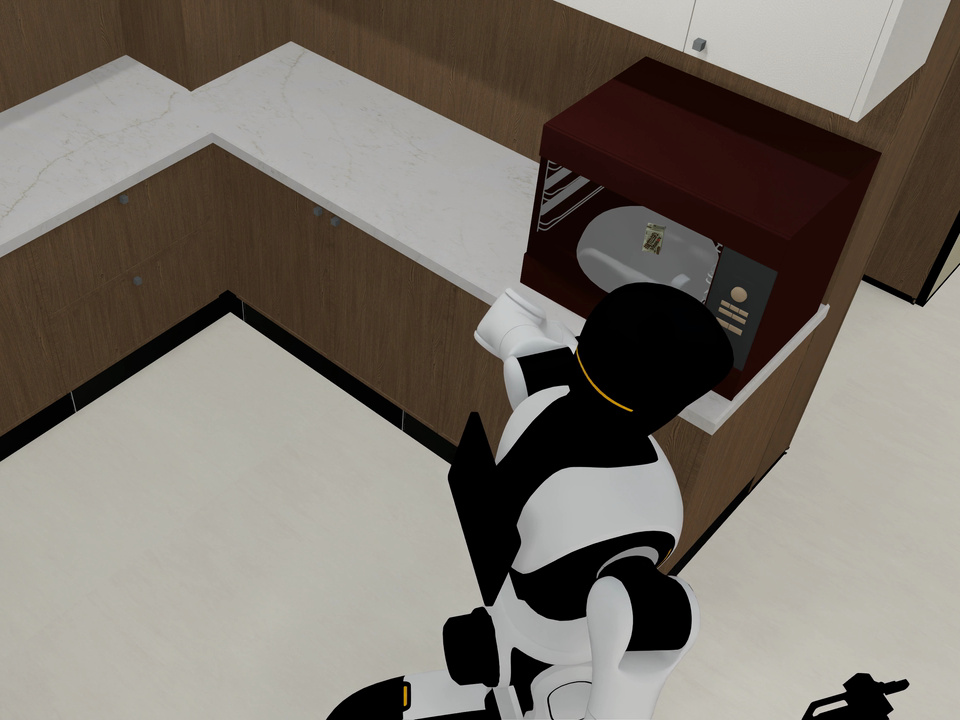}%
    } 
    {Place the boxed beverage inside the microwave and close its door. Pick up the boxed beverage with the right gripper and carry it upright to the microwave in the same room. Position the base for safe access, grasp the microwave handle with the left gripper, and pull the door open. Release the handle and move the left arm clear. Move the right hand into the microwave, place the beverage upright inside, open the right gripper to release it, and withdraw the right arm. Reposition safely, use the left gripper to grasp the handle and close the microwave door, then release the handle and move the arm clear. Navigate around furniture and obstacles without collisions.} 
    {There are a boxed beverage and a microwave at separate locations in the same room. The robot needs to carry the beverage to the microwave with the right gripper and open the door with the left. It then places the beverage upright inside, withdraws the right arm, and closes the door.} 
    {Moderate-high} 
    {6\%} 
    {\joytaskstats{6}{2}{81.30~s}}

\joytasksequencecard{single-room-prepare-and-serve-coffee}{Prepare and Serve Coffee}
    {%
        \includegraphics[width=0.192\linewidth]{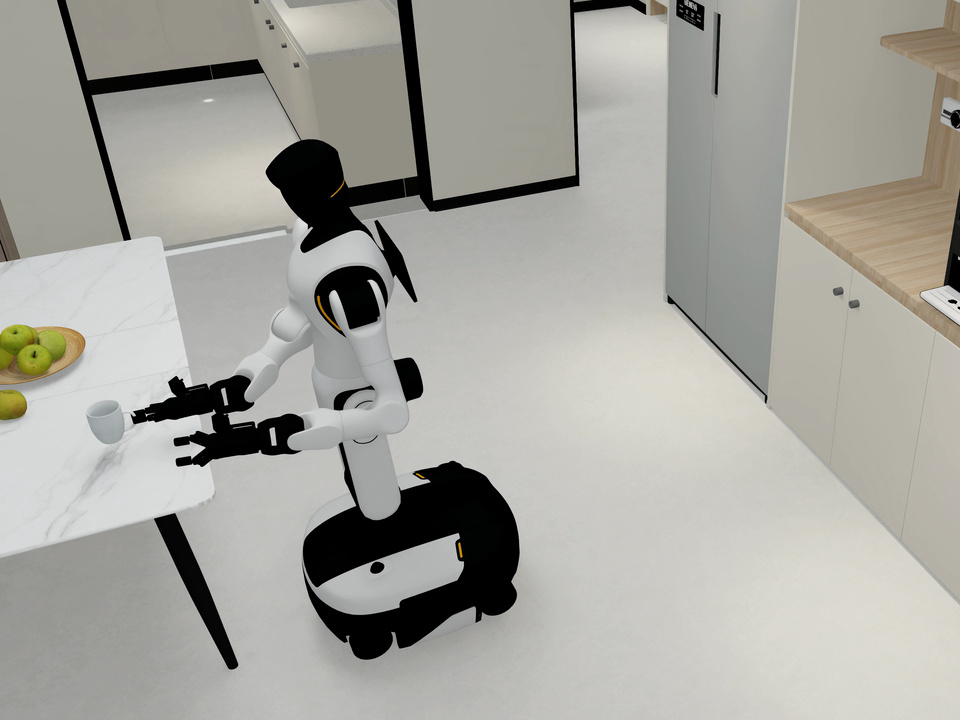}\hfill%
        \includegraphics[width=0.192\linewidth]{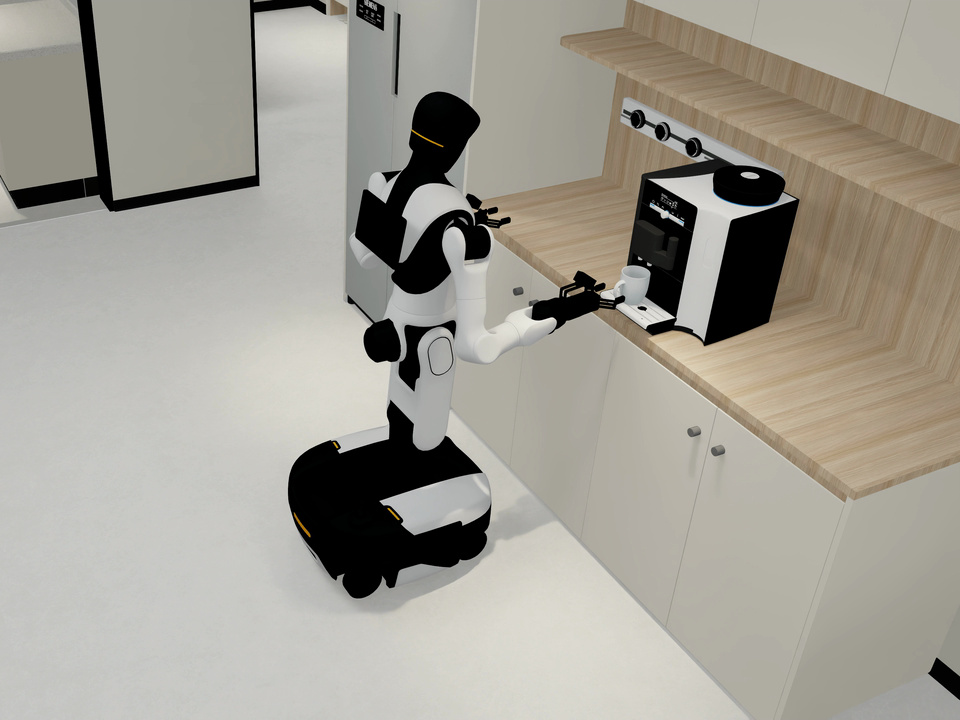}\hfill%
        \includegraphics[width=0.192\linewidth]{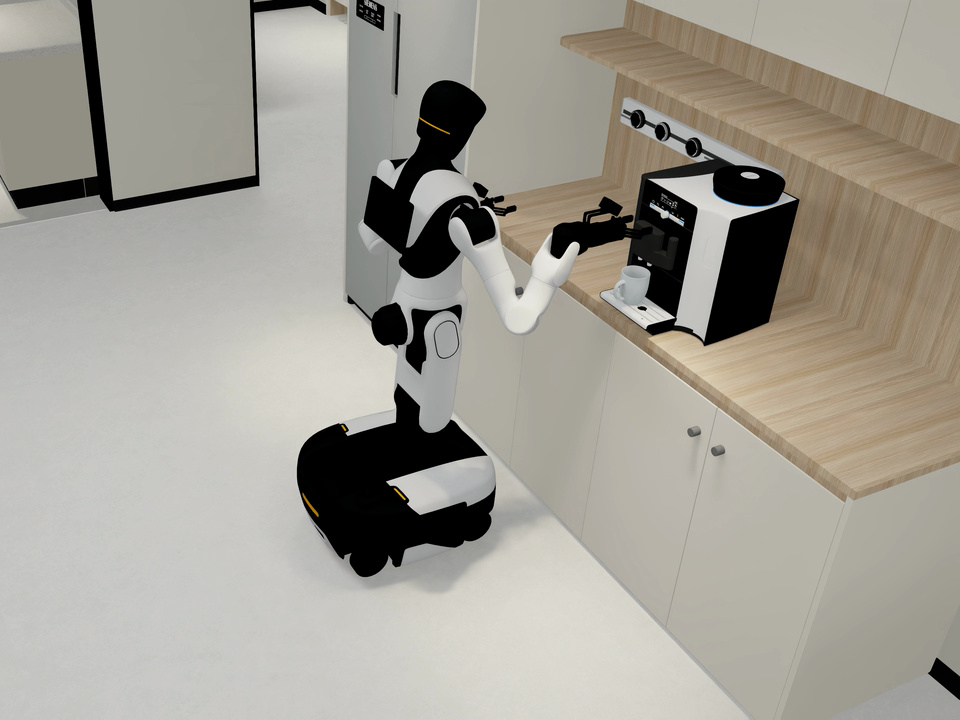}\hfill%
        \includegraphics[width=0.192\linewidth]{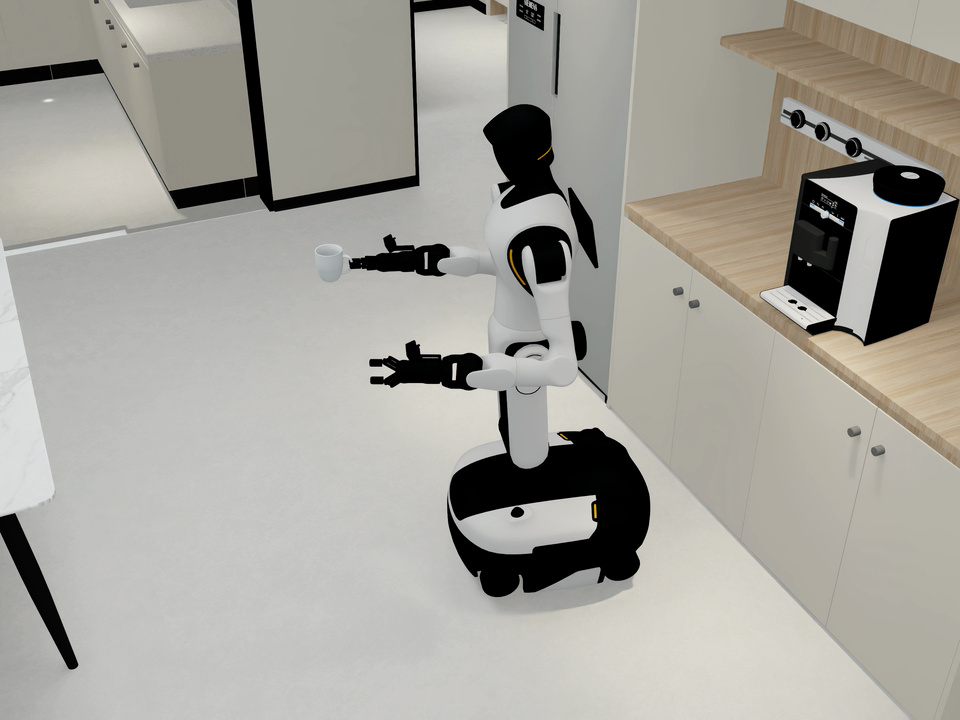}\hfill%
        \includegraphics[width=0.192\linewidth]{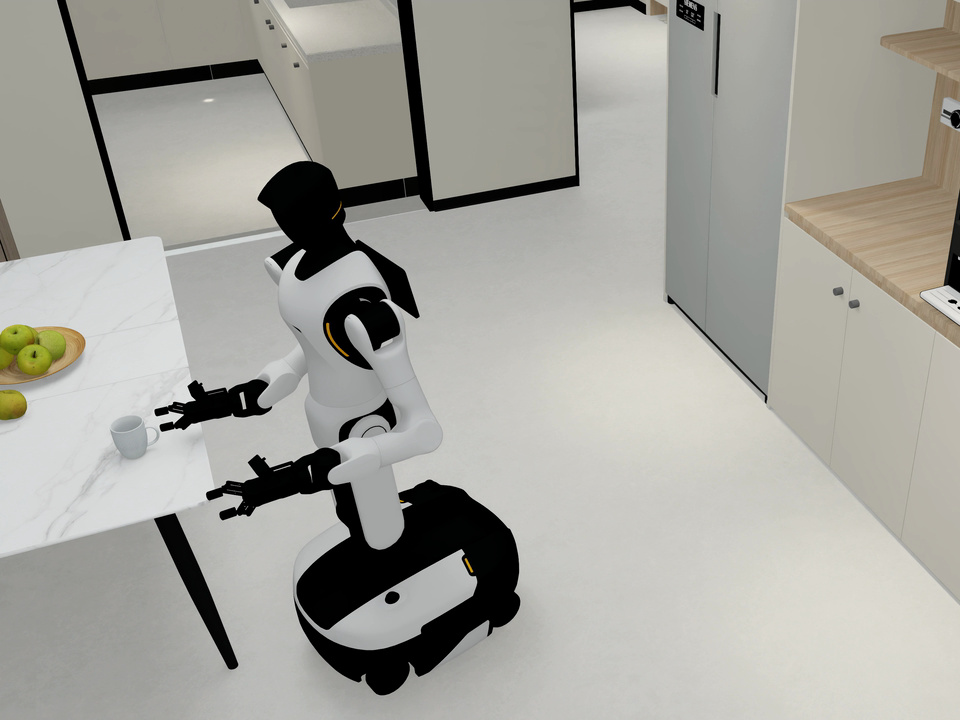}%
    } 
    {Make a cup of coffee and return it to the dining table in the same room. Grasp the cup on the dining table with the right gripper, carry it upright to the coffee machine, place it upright on the drip tray beneath the dispenser, and release it. Operate the coffee machine and wait for the coffee to finish dispensing. Grasp the filled cup again with the right gripper, carry it upright back to the dining table without spilling, place it on the table, and open the gripper to release it. Navigate around the furniture without collisions.} 
    {There is an empty cup on a dining table and a coffee machine in the same room. The robot needs to carry the cup to the machine, place it beneath the outlet, and operate the dispensing button. After dispensing, it retrieves the filled cup and returns it to the table while keeping it upright.} 
    {High} 
    {7\%} 
    {\joytaskstats{9}{3}{103.82~s}}

\clearpage
\subsection{Cross-Room Mobile Manipulation}
\label{sec:appendix-cross-room}

\joytasksequencecard[joy sequence opener]{cross-room-set-the-table}{Set the Table}
    {%
        \includegraphics[width=0.192\linewidth]{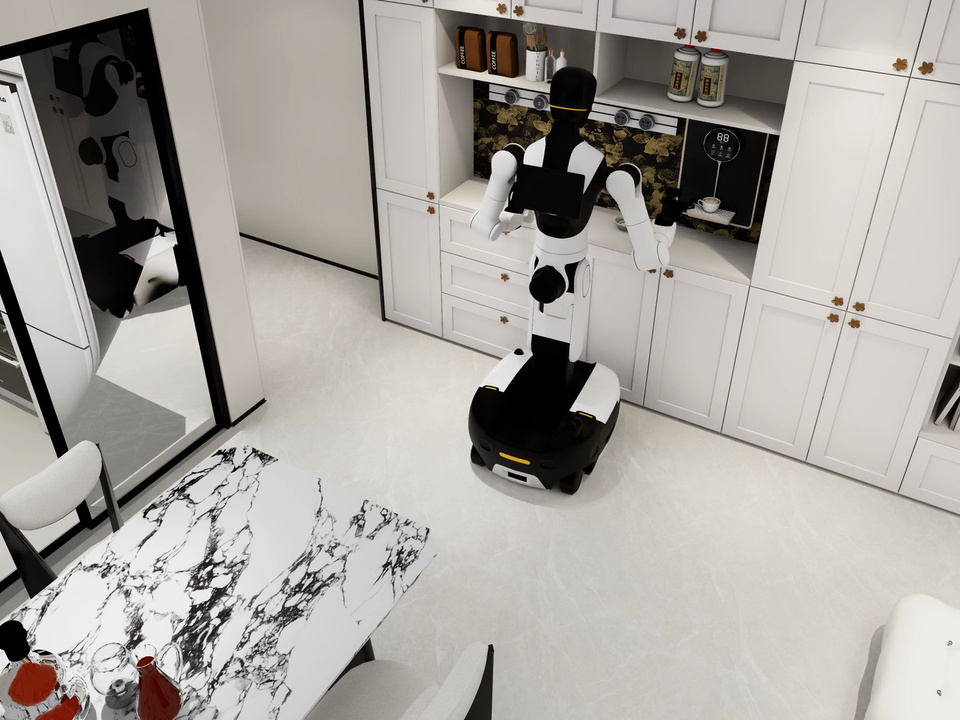}\hfill%
        \includegraphics[width=0.192\linewidth]{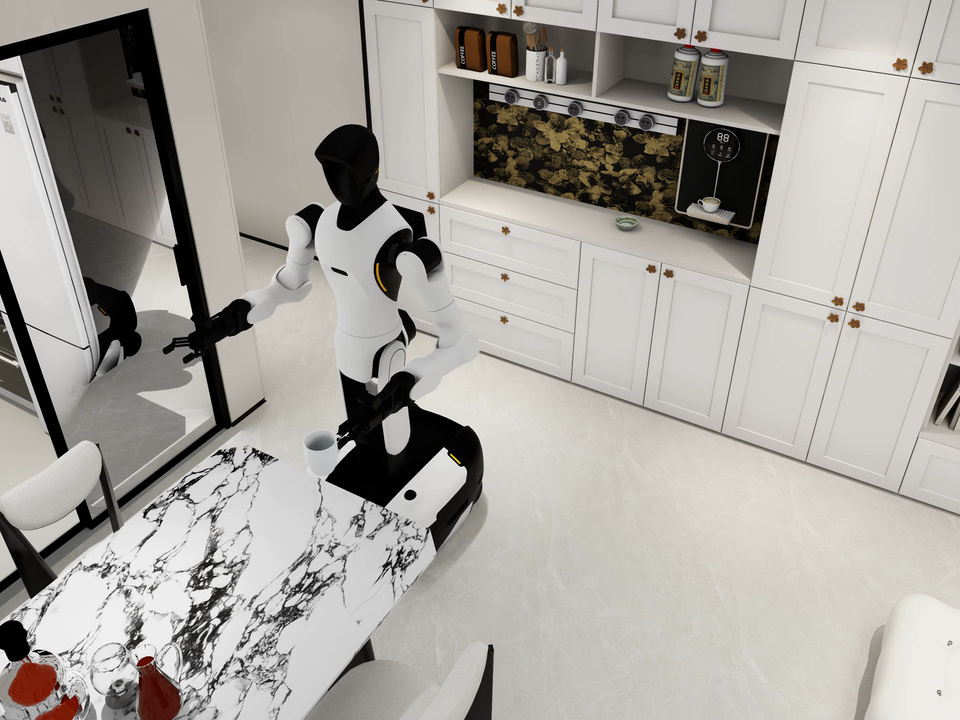}\hfill%
        \includegraphics[width=0.192\linewidth]{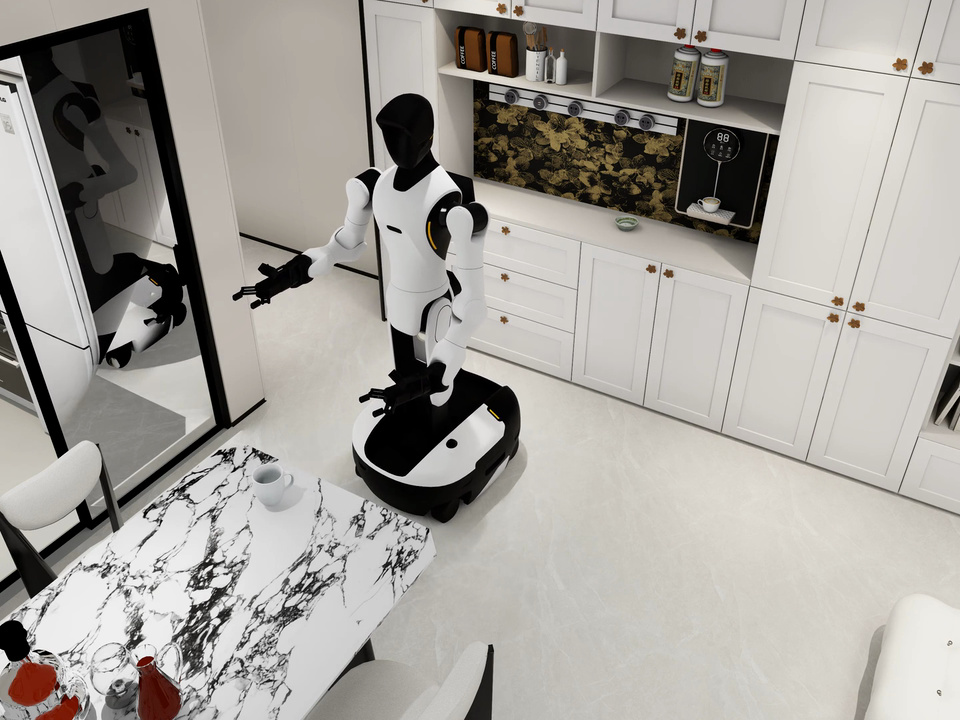}\hfill%
        \includegraphics[width=0.192\linewidth]{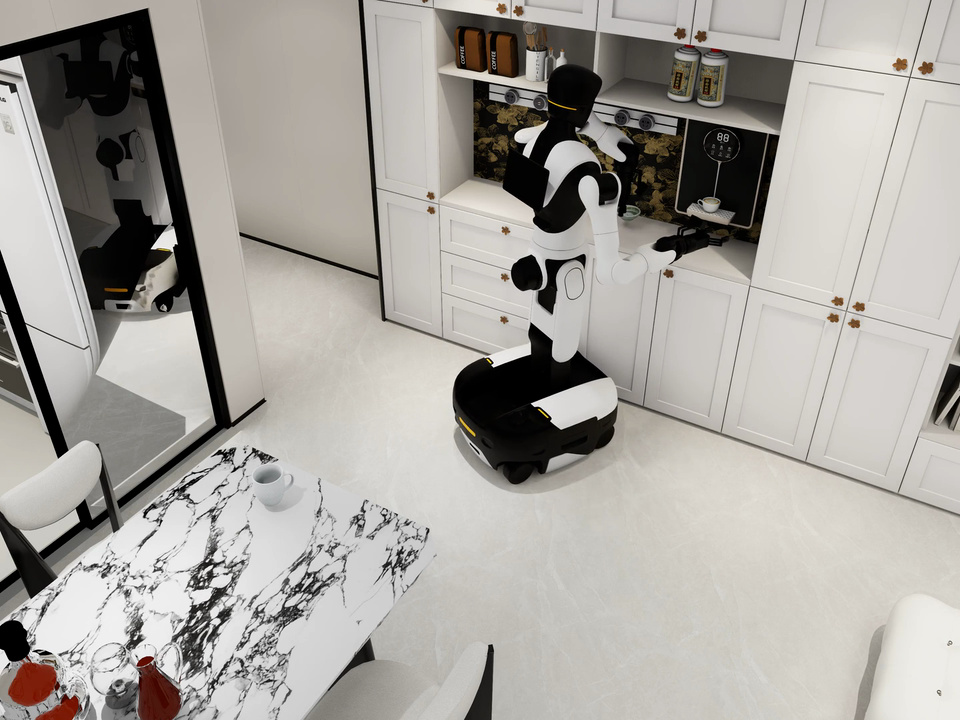}\hfill%
        \includegraphics[width=0.192\linewidth]{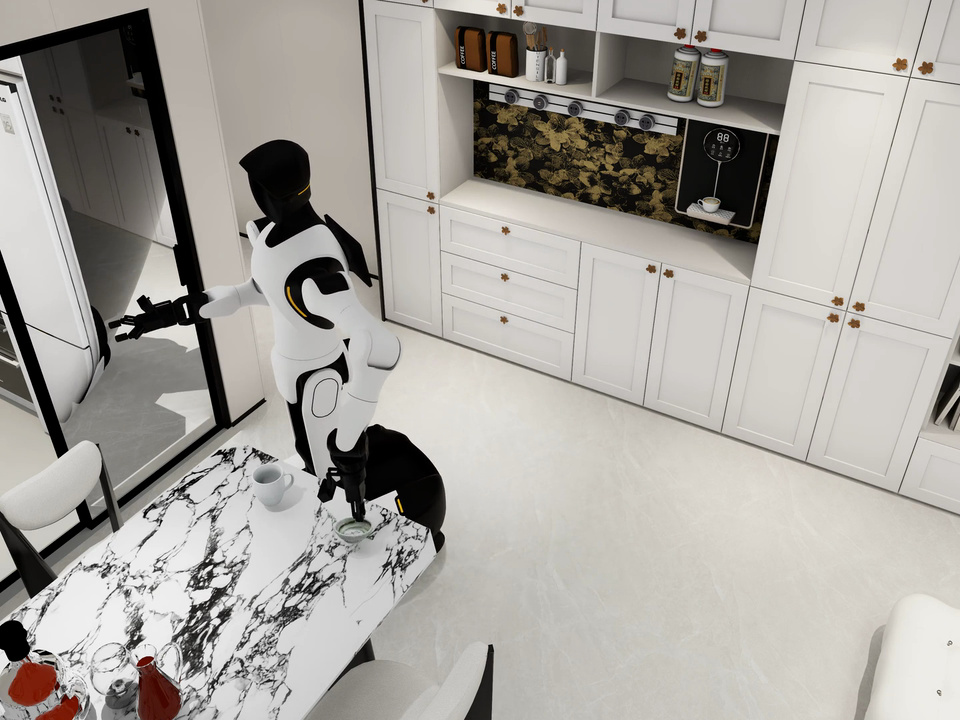}%
    } 
    {Move the two cups from the kitchen counter to their designated places on the dining table, one cup at a time. Use the right gripper to grasp the first cup by its handle, lift it clear of the counter, and hold it securely while moving. Turn away from the counter and leave the kitchen through the doorway. Follow the open floor passage around the wall and dining chairs to reach the table; do not cut through the wall or move into the furniture. Position yourself facing the first designated place, lower the cup onto the tabletop, release it, and withdraw the hand. Return through the doorway to the kitchen counter and grasp the second cup by its handle. Carry it through the same doorway to the dining area, move around the chairs to face the second designated place near the table center, and put it down without disturbing the first cup. Release the cup and withdraw the hand.} 
    {There are two cups on the kitchen counter and designated placement positions on a dining table outside the kitchen. The robot needs to carry each cup through the doorway to the dining area, place it upright, and return for the remaining cup. The robot is required to avoid walls and furniture throughout both deliveries.} 
    {Moderate-high} 
    {6\%} 
    {\joytaskstats{8}{3}{119.36~s}}

\joytasksequencecard[joy sequence opener]{cross-room-clean-up-after-meal}{Clean Up After Meal}
    {%
        \includegraphics[width=0.192\linewidth]{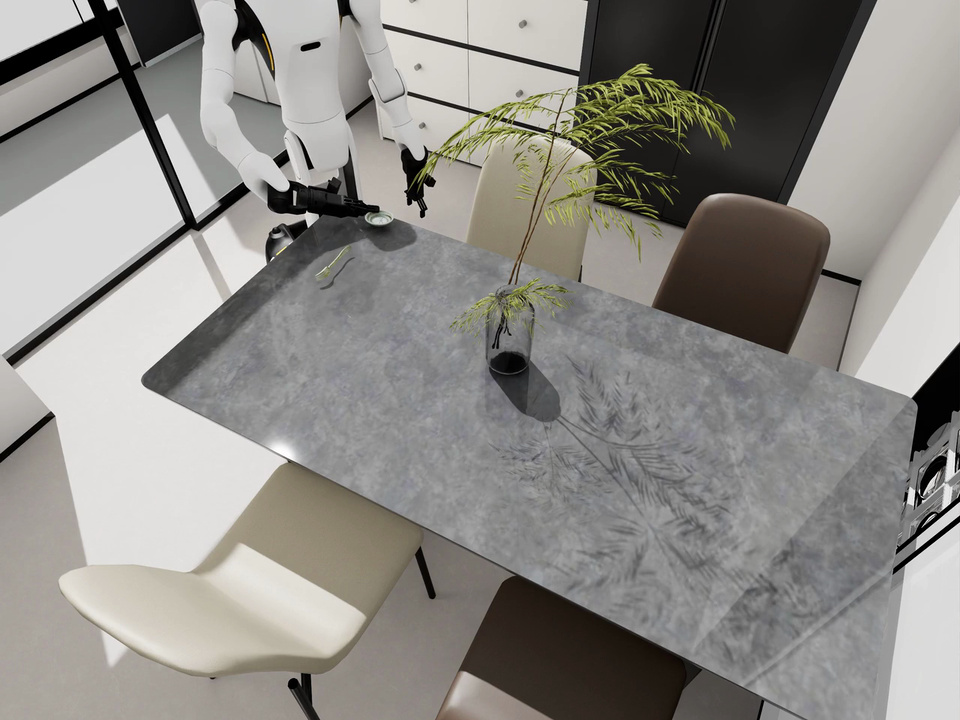}\hfill%
        \includegraphics[width=0.192\linewidth]{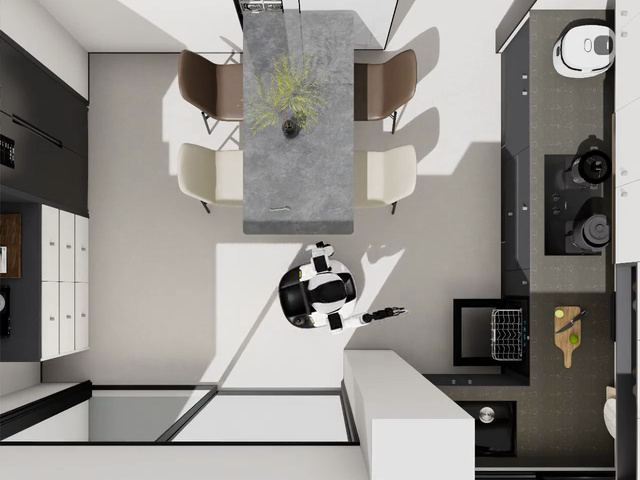}\hfill%
        \includegraphics[width=0.192\linewidth]{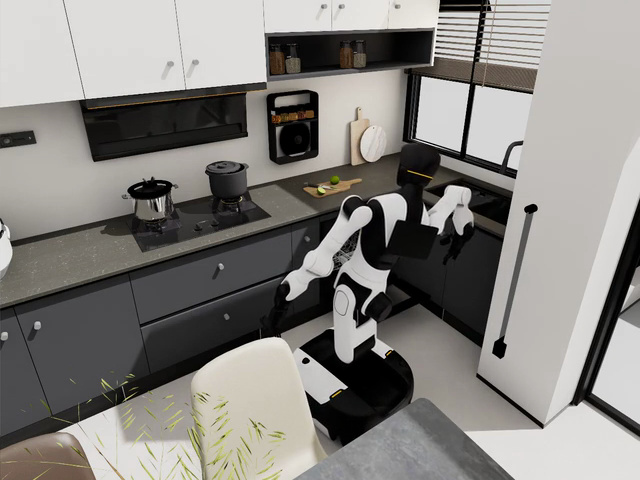}\hfill%
        \includegraphics[width=0.192\linewidth]{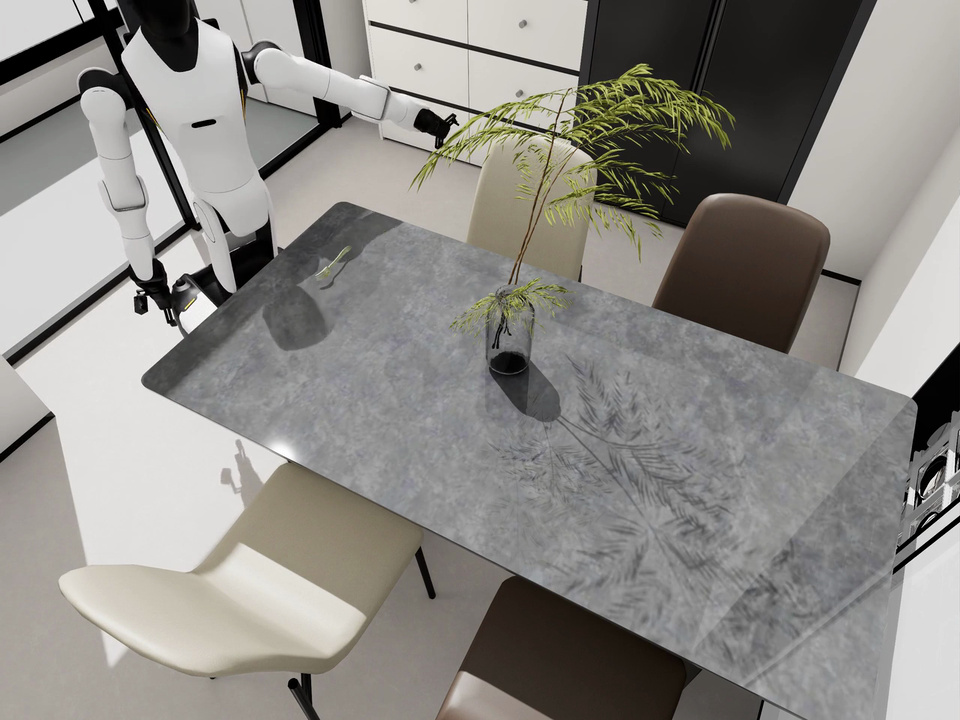}\hfill%
        \includegraphics[width=0.192\linewidth]{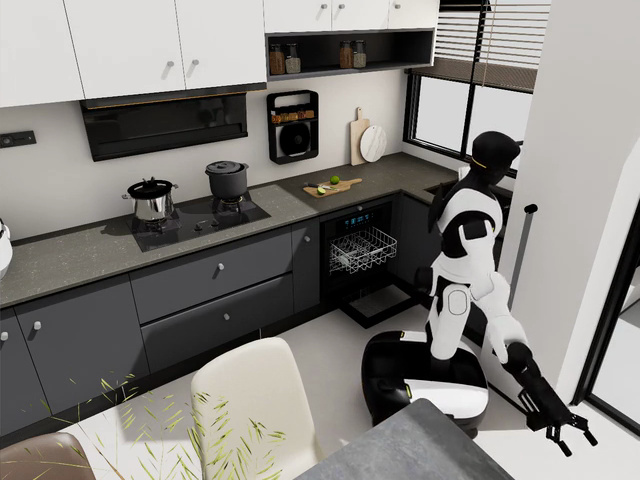}%
    } 
    {Clear the dishes after the meal. Navigate to the dining table while avoiding furniture and obstacles. Open the right gripper, grasp the dirty plate by its rim, and lift it clear of the table. Carry the plate securely through the doorway to the kitchen, align it with the dish-rack slot, lower it into place, release it, and withdraw the arm. Return through the doorway to the dining table, grasp the dirty cup by its handle with the right gripper, and lift it upright. Carry the cup upright to the designated filter basket, lower it into the basket, release it, and move the arm clear. Keep the dishes stable during grasping, cross-room navigation, and placement.} 
    {There are a dirty plate and a dirty cup on the dining table, with a dish rack and a filter basket in the kitchen. The robot needs to carry the plate through the doorway and place it in the rack, then return for the cup and transport it to the basket. Both dishes must remain stable during navigation and placement.} 
    {Moderate-high} 
    {6\%} 
    {\joytaskstats{8}{4}{71.77~s}}

\joytasksequencecard[joy sequence opener]{cross-room-restock-the-fridge}{Restock the Fridge}
    {%
        \includegraphics[width=0.192\linewidth]{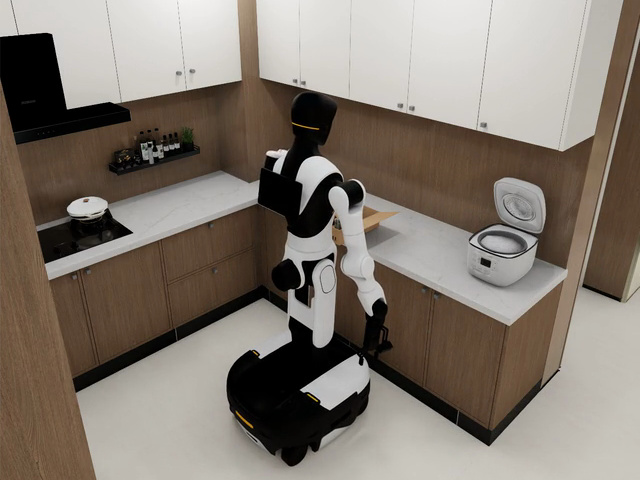}\hfill%
        \includegraphics[width=0.192\linewidth]{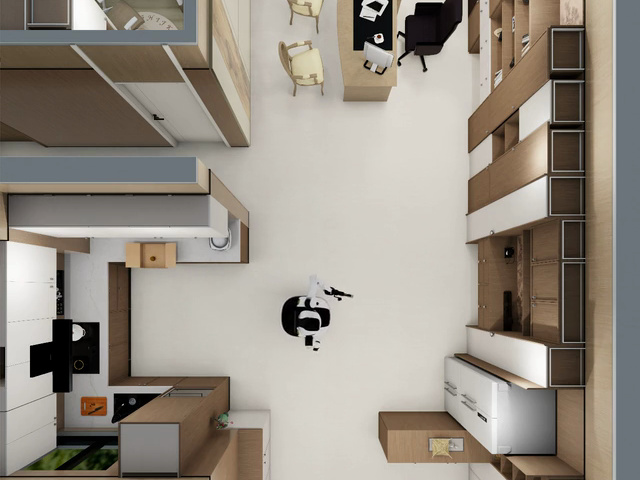}\hfill%
        \includegraphics[width=0.192\linewidth]{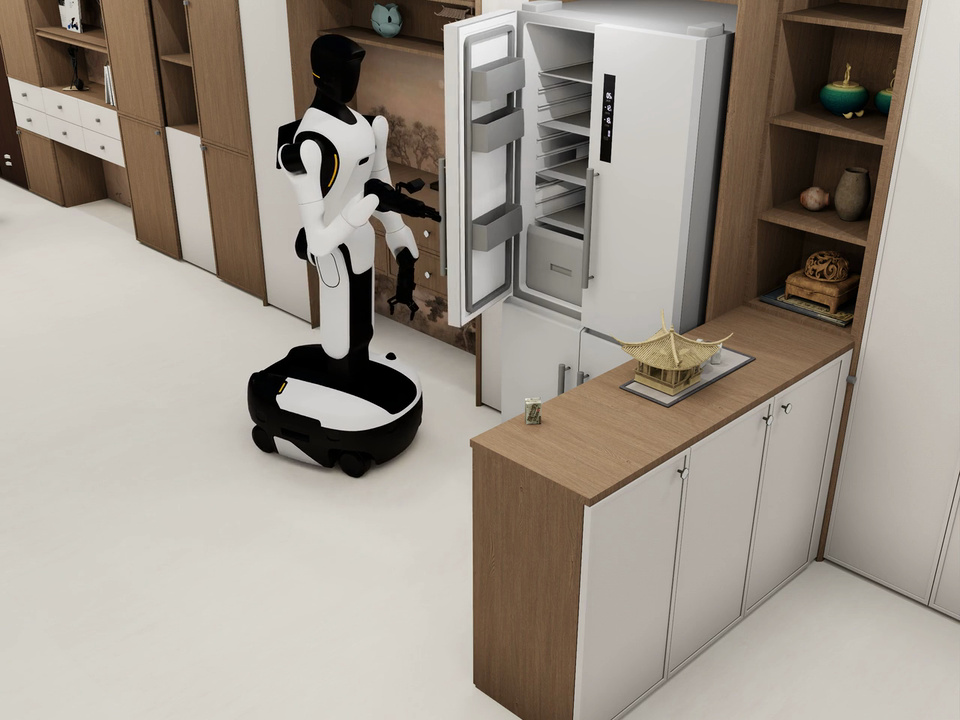}\hfill%
        \includegraphics[width=0.192\linewidth]{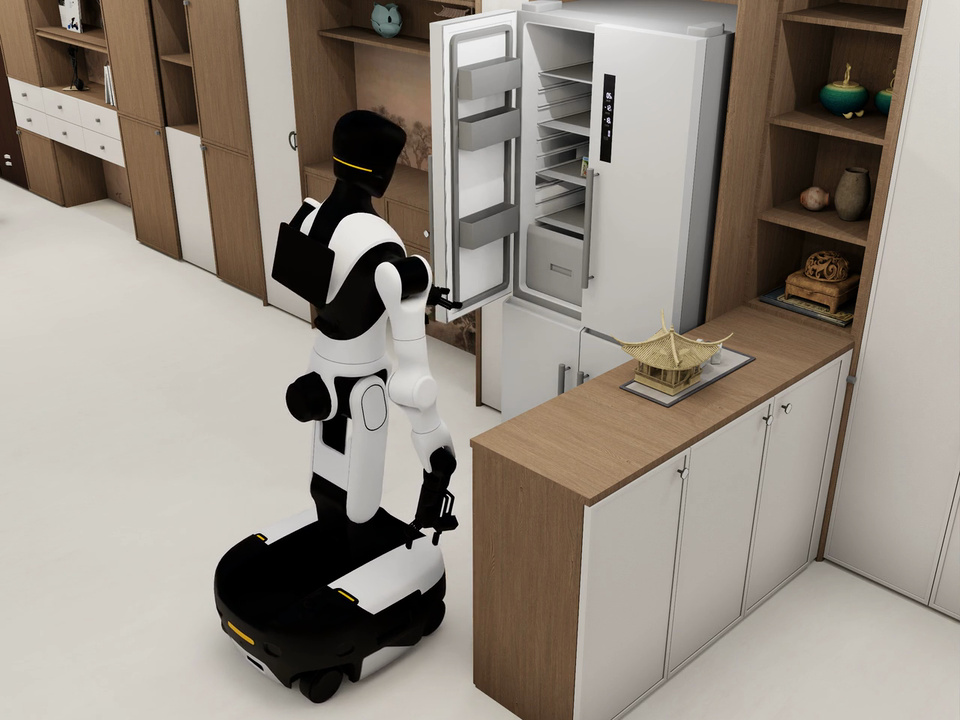}\hfill%
        \includegraphics[width=0.192\linewidth]{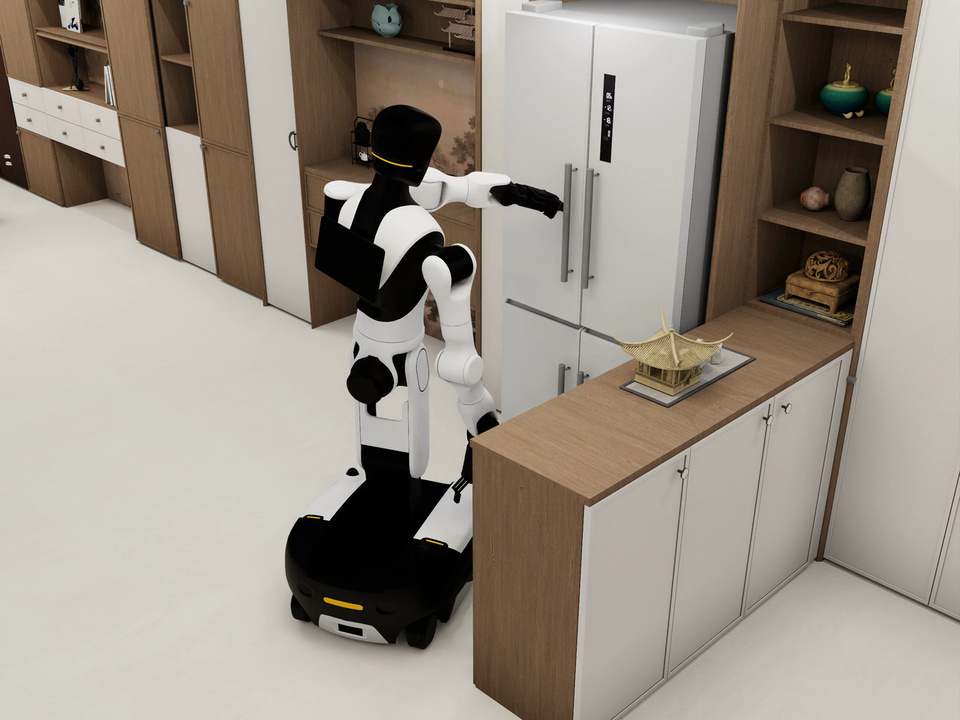}%
    } 
    {Restock the refrigerator with the boxed beverage, using the island counter for a right-to-left hand transfer. Grasp the boxed beverage on the pickup counter with the right hand, lift it, and hold it securely for travel. Navigate to the island counter while avoiding walls, furniture, and obstacles. Lower the beverage onto the island, release it, and withdraw the right hand. Regrasp the beverage from the island with the left hand, lift it, and hold it securely. Navigate to the refrigerator opening position. Use the right hand to grasp the door handle, open the refrigerator door, release the handle, and withdraw the right arm. Keep the beverage in the left hand, move to the placement position, align it with the refrigerator shelf, insert it, lower it into place, release it, and withdraw the left arm. Move to the door-closing position, grasp the door handle with the left hand, close the refrigerator door, and release the handle.} 
    {There is a boxed beverage on a pickup counter. The robot carries it in its right hand to an island counter, sets it down, and picks it up with its left hand. It then carries the beverage to the refrigerator, opens the door with its right hand, and uses its left hand to place the beverage on the shelf and close the door.} 
    {Very high} 
    {8\%} 
    {\joytaskstats{8}{3}{224.30~s}}

\joytasksequencecard[joy sequence opener]{cross-room-heat-food-in-microwave}{Heat Food in Microwave}
    {%
        \includegraphics[width=0.192\linewidth]{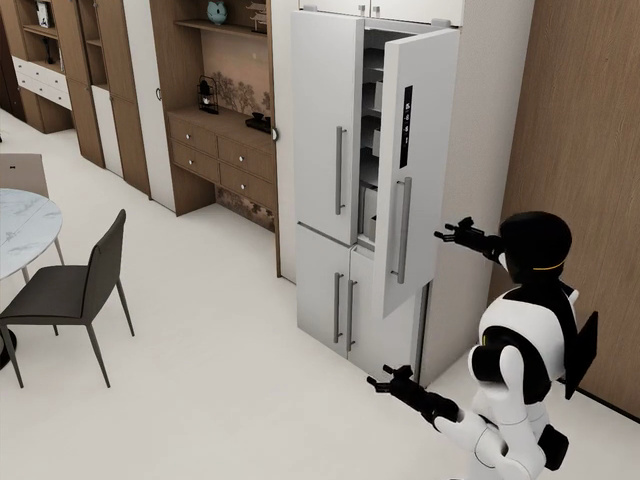}\hfill%
        \includegraphics[width=0.192\linewidth]{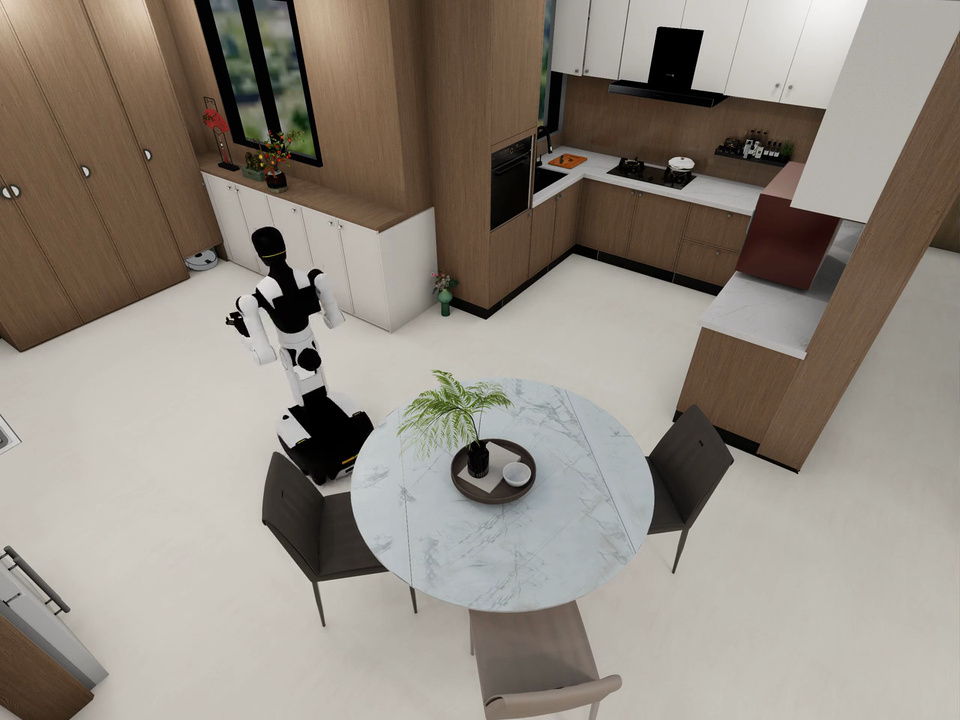}\hfill%
        \includegraphics[width=0.192\linewidth]{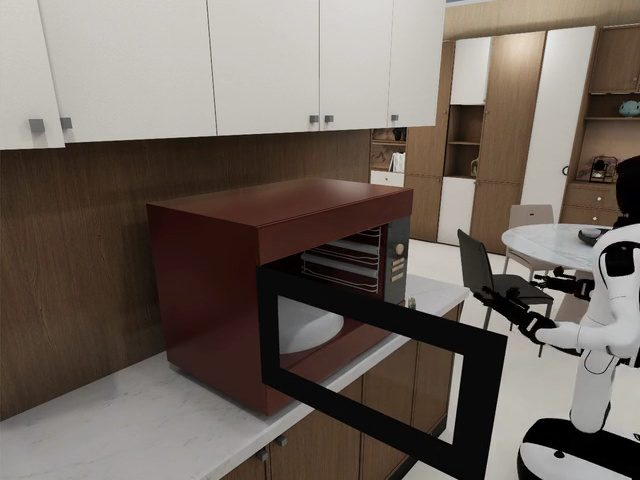}\hfill%
        \includegraphics[width=0.192\linewidth]{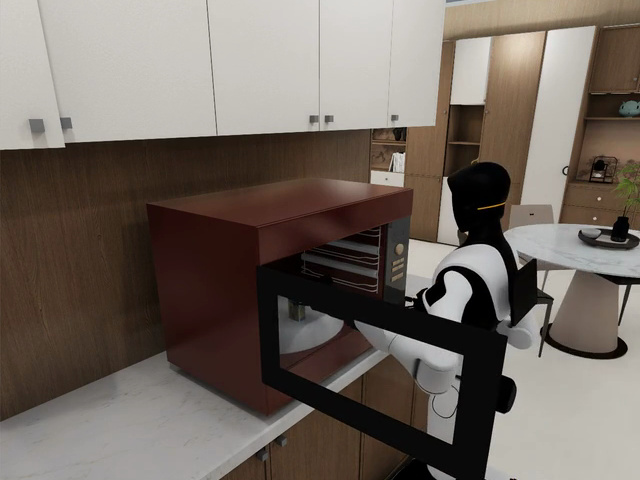}\hfill%
        \includegraphics[width=0.192\linewidth]{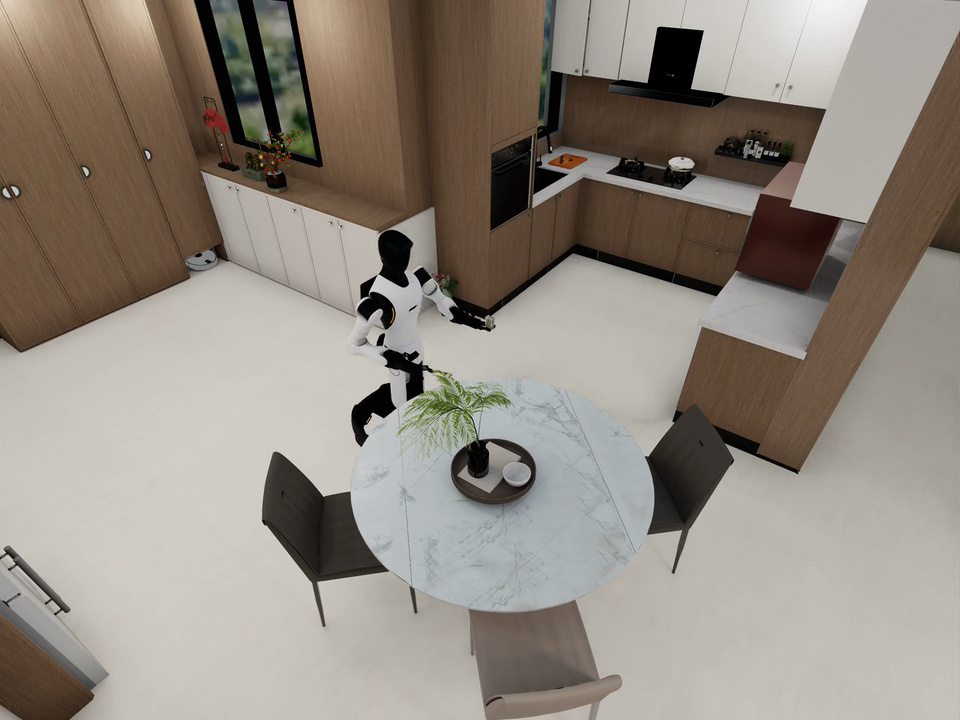}%
    } 
    {Open the refrigerator with your right hand and take out the milk carton. Carry it to the designated staging counter and set it down, then return to close the refrigerator. Go to the microwave and open its door with your left hand. Return to the staging counter, pick up the milk carton with your right hand, carry it to the microwave, and place it inside. Close the microwave door with your left hand and press the microwave button.} 
    {There is a milk carton inside a refrigerator, with a staging counter and a microwave at separate workstations. The robot needs to open the refrigerator, retrieve the carton, and place it on the staging counter before returning to close the refrigerator. It then opens the microwave with its left hand, returns to collect the carton with its right hand, and carries it to the microwave. Finally, it places the carton inside, closes the microwave door with its left hand, and presses the button to start the microwave.} 
    {Very high} 
    {8\%} 
    {\joytaskstats{14}{3}{308.42~s}}

\joytasksequencecard{cross-room-prepare-and-serve-coffee}{Prepare and Serve Coffee}
    {%
        \includegraphics[width=0.192\linewidth]{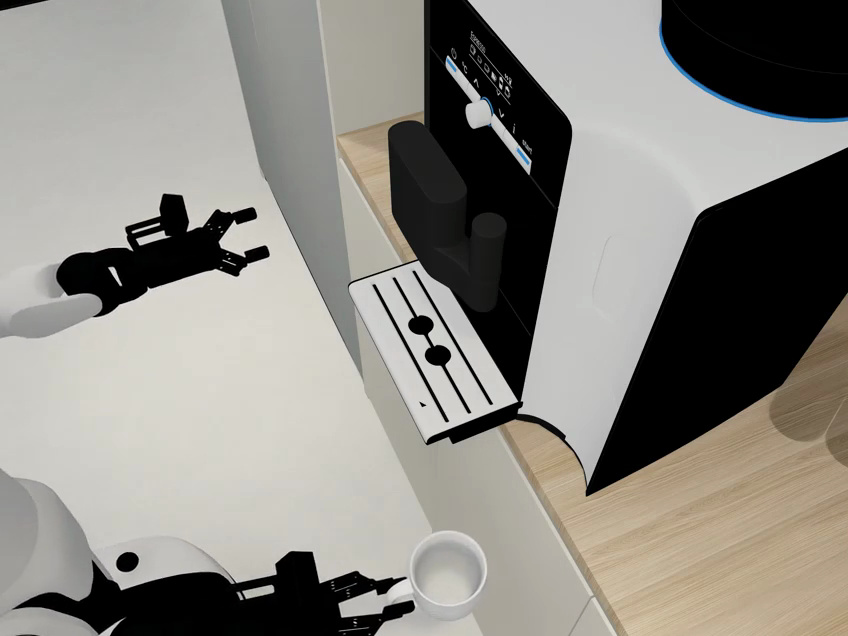}\hfill%
        \includegraphics[width=0.192\linewidth]{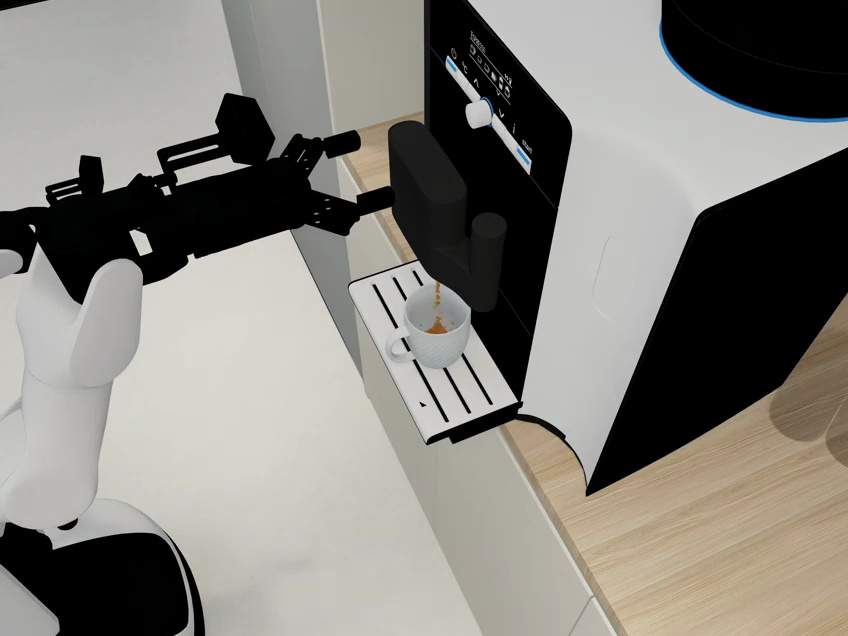}\hfill%
        \includegraphics[width=0.192\linewidth]{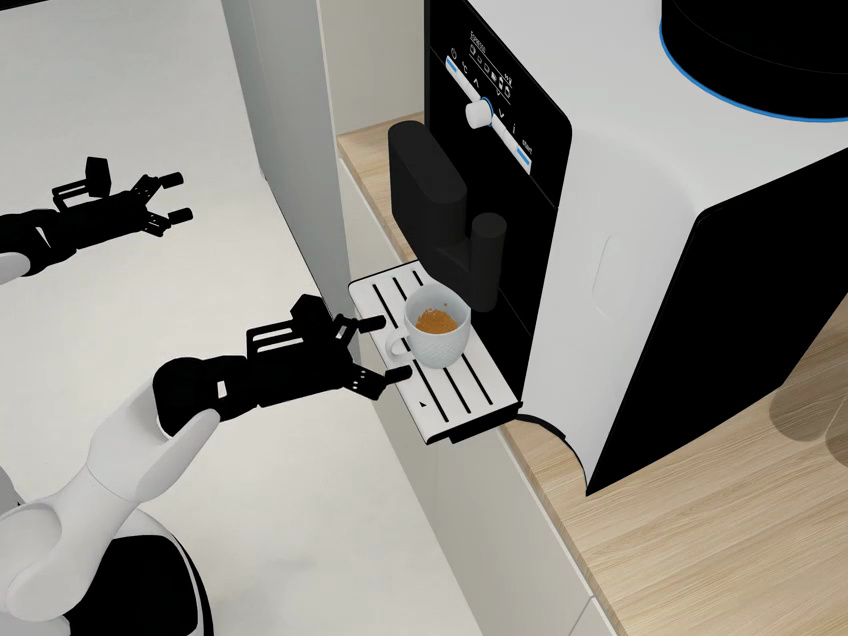}\hfill%
        \includegraphics[width=0.192\linewidth]{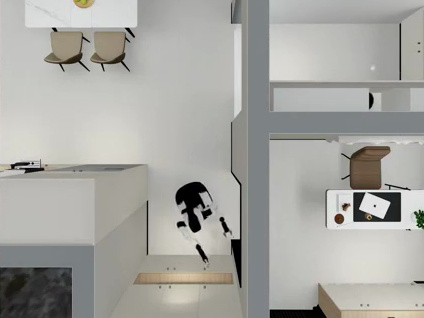}\hfill%
        \includegraphics[width=0.192\linewidth]{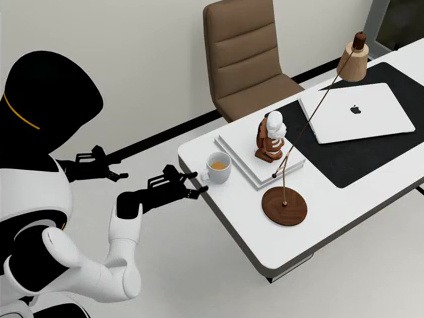}%
    } 
    {Serve a drink using the coffee machine. Grasp the mug by its handle with the right gripper and lift it upright from the pickup counter. Keep the mug upright and navigate through the doorway to the coffee workstation, avoiding walls, furniture, and obstacles. Align the mug under the outlet, lower it onto the coffee-machine tray, release it, and withdraw the gripper. Operate the coffee-machine button and wait while the drink is dispensed into the mug. Regrasp the mug by its handle after dispensing, lift it clear of the tray, and carry it upright through the doorway to the delivery table. Lower the mug onto the designated delivery area, release it, and withdraw the arm.} 
    {There are a mug at a pickup location, a coffee workstation in another room, and a delivery table. The robot needs to carry the mug through the doorway, place it beneath the coffee outlet, and operate the machine. After dispensing, it retrieves the filled mug and carries it upright to the designated delivery area on the table.} 
    {Highest} 
    {9\%} 
    {\joytaskstats{9}{3}{151.85~s}}

\section{Paired Human Egocentric Dataset Details}
\label{sec:appendix-ego}
The human egocentric dataset had 48,284 annotated episodes across 135 task types. Table~\ref{tab:ego-collection-scope} shows how many episodes reached each stage of collection and annotation. Cross-room tasks account for 14,790 annotated episodes (30.6\%).

\begin{table}[!ht]
    \centering
    \caption{\textbf{Human egocentric episodes by spatial scope and collection stage.}
        Each episode is counted at every stage it reached.}
    \label{tab:ego-collection-scope}
    \small
    \begin{tabular*}{\linewidth}{@{}l@{\extracolsep{\fill}}rrrr@{}}
        \toprule
        \textbf{Spatial scope} & \textbf{Task types} & \textbf{Collected} & \textbf{Passed quality checks} & \textbf{Annotated} \\
        \midrule
        Single-room & 85 & 36,085 & 34,538 & 33,494 \\
        Cross-room  & 50 & 18,377 & 18,192 & 14,790 \\
        \midrule
        Total       & 135 & 54,462 & 52,730 & 48,284 \\
        \bottomrule
    \end{tabular*}
\end{table}

\begin{figure}[!ht]
    \centering
    \begin{tikzpicture}[x=0.01\linewidth,y=1pt,
        every node/.style={font=\footnotesize,inner sep=0pt,outer sep=0pt}]
        \definecolor{episodeblue}{HTML}{466F93}
        \definecolor{taskteal}{HTML}{36776D}
        \node[anchor=west] at (0,143) {\textbf{(a) Annotated episodes by activity}};
        \node[anchor=west] at (59,143) {\textbf{(b) Task types by annotation count}};

        \foreach \activity/\episodes/\displaycount [count=\i from 0] in {
            Household organization/26998/{26,998},
            Food preparation/4598/{4,598},
            Tool and appliance use/4072/{4,072},
            Cleaning/3901/{3,901},
            Pickup and delivery/2741/{2,741},
            Personal care/2455/{2,455},
            Arrangement and display/1391/{1,391},
            Home safety/927/927,
            Repair and maintenance/737/737,
            Animal care/282/282,
            Gardening/182/182} {
            \node[anchor=west] at (0,{125-12*\i}) {\activity};
            \fill[episodeblue] (23,{122-12*\i})
                rectangle ({23+(\the\numexpr2400*\episodes/26998\relax)/100},{128-12*\i});
            \node[anchor=east] at (54,{125-12*\i}) {\displaycount};
        }

        \node[anchor=west] at (59,125) {Number of task types};
        \foreach \tick in {0,20,40,60,80} {
            \draw[black!15,line width=0.3pt] (62,{27+\tick}) -- (100,{27+\tick});
            \node[anchor=east,text=black!70] at (61,{27+\tick}) {\tick};
        }
        \foreach \bin/\ntasks [count=\i from 0] in {
            {$<200$}/7,{200--299}/31,{300--399}/71,{400--499}/15,{$\geq 500$}/11} {
            \fill[taskteal] ({63.6+7.6*\i},27) rectangle ({68+7.6*\i},{27+\ntasks});
            \node[anchor=south] at ({65.8+7.6*\i},{29+\ntasks}) {\ntasks};
            \node[anchor=north] at ({65.8+7.6*\i},24) {\bin};
        }
        \node at (81,5) {Annotated episodes per task type};
    \end{tikzpicture}
    \caption{\textbf{Distribution of annotated human demonstrations.}
        Panel (a) groups episodes by their task's activity category.
        Panel (b) counts task types in each range. For example, 71 of the 135 task types have 300--399 annotated episodes each.}
    \label{fig:ego-episode-distribution}
\end{figure}
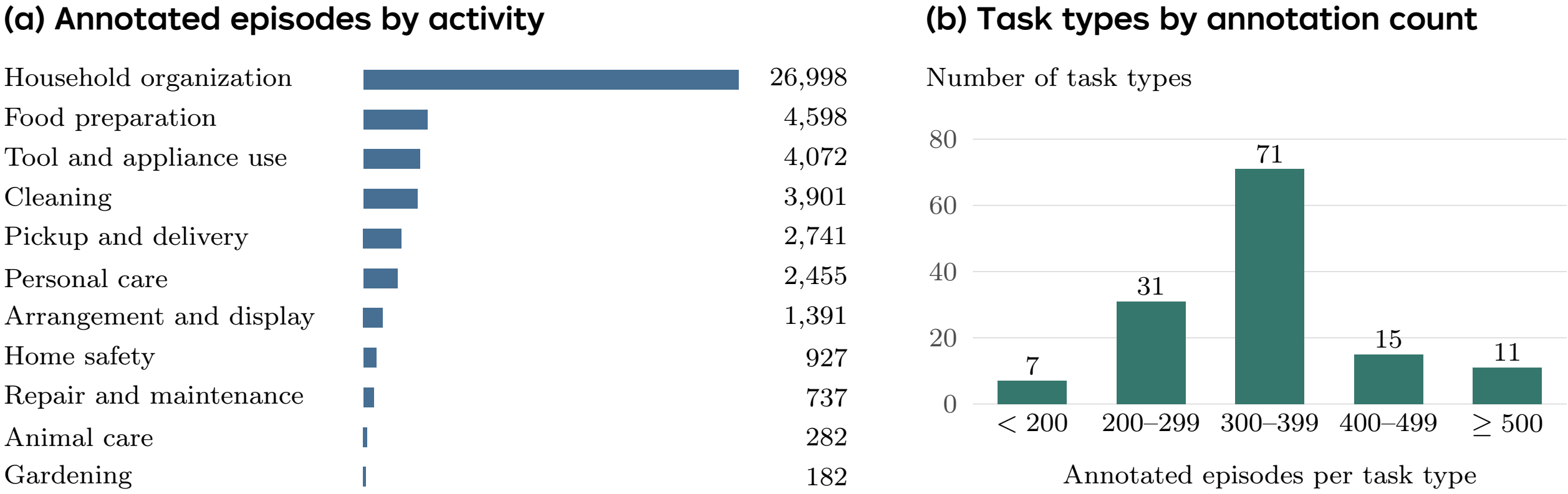

Household organization accounts for 55.9\% of annotated episodes (Figure~\ref{fig:ego-episode-distribution}a). Across task types, the number of annotated episodes ranges from 155 to 1,460, with a median of 341 (Figure~\ref{fig:ego-episode-distribution}b).

\FloatBarrier

\clearpage
\section{Evaluation Details}
\label{sec:appendix-evaluation-details}

\subsection{Evaluation Hyperparameter Setting}
\label{sec:appendix-evaluation-hyperparameters}

Table~\ref{tab:evaluation-hyperparameters} supplies the weights and scales left symbolic in Equations~\ref{eq:atomic-score} and~\ref{eq:long-horizon-score}, together with termination timing settings. The allocation emphasizes physical success for atomic actions and final-goal completion for long-horizon tasks.

\begin{table}[htbp]
    \centering
    \caption{Evaluation hyperparameters.}
    \label{tab:evaluation-hyperparameters}
    \small
    \setlength{\tabcolsep}{5pt}
    \renewcommand{\arraystretch}{1.15}
    \begin{tabular}{@{}p{0.16\textwidth}p{0.62\textwidth}p{0.14\textwidth}@{}}
        \toprule
        \textbf{Parameter} & \textbf{Role} & \textbf{Value} \\
        \midrule
        $S_{\max}$ & Common maximum for atomic and long-horizon scores & 100 \\
        $\lambda_{\mathrm{s}}$ & Atomic physical-success weight & 60 \\
        $\lambda_{\mathrm{q}}$ & Atomic execution and object-state quality weight & 40 \\
        $q_{\max}$ & Maximum quality-indicator grade & 5 \\
        $\lambda_G$ & Long-horizon final-goal completion weight & 50 \\
        $\lambda_A$ & Long-horizon normalized atomic-performance weight & 30 \\
        $\lambda_C$ & Long-horizon process-constraint weight & 20 \\
        \midrule
        $T_{\mathrm{cap}}$ & General simulation-duration cap & 300\,s \\
        $T_{\mathrm{obs}}$ & Maximum observation duration after an eligible placement fault & 1\,s \\
        \bottomrule
    \end{tabular}
    \par\vspace{4pt}
    {\footnotesize\raggedright The episode deadline is the smaller of the configured task duration and its scoring-profile cap; the general profile uses $T_{\mathrm{cap}}$.\par}
\end{table}

\FloatBarrier

\subsection{Exceptions, Missing Evidence, and Retries}
\label{sec:appendix-evaluation-exceptions}

Table~\ref{tab:evaluation-exception-handling} turns the outcome and evidence principles in Section~\ref{sec:physical-evaluation} into procedures for interrupted episodes. The procedures preserve verified progress and record the interruption cause, while observation and retries follow the original episode budget.

\begin{table}[htbp]
    \centering
    \caption{Exception handling. Records keep atomic stage, evidence validity, and termination cause as separate fields.}
    \label{tab:evaluation-exception-handling}
    \small
    \setlength{\tabcolsep}{4.5pt}
    \renewcommand{\arraystretch}{1.15}
    \begin{tabular}{@{}p{0.3\textwidth}p{0.65\textwidth}@{}}
        \toprule
        \textbf{Event or condition} & \textbf{Evaluation handling} \\
        \midrule
        Verified physical failure & Record failure and the supported quality measurements. \\
        Missing or inconsistent physical evidence & Record affected judgments as unknown, evidence as invalid, and the associated evidence errors. \\
        Prerequisite blocks activation & Record the inactive stage and blocking prerequisite. \\
        Required action omitted & Record the omission after activation under the task specification. \\
        Controller or IK failure & Save the explicit runtime error and verified atomic outcomes. Preserve success when physical completion precedes the fault; otherwise settle remaining goals at termination. \\
        Placement stability pending at IK failure & When all remaining atoms are released placements in their target regions, suspend model actions, hold joints, set base velocity to zero, and continue physical observation and recording for up to $T_{\mathrm{obs}}$ within the episode deadline. \\
        Retryable execution failure & Mission recovery admits simulator-requested retries within its attempt allowance. Record each new attempt boundary, recheck object and effector bindings and current prerequisites, and retain the original episode deadline. \\
        Input, driver, or camera fault & Record the system or evidence error, affected component, and runtime status. \\
        Simulation budget reached & Settle the terminal physical state and atomic scores; record budget termination. \\
        User stop & Record cancellation and save available artifacts. \\
        Manual review & Save reviewer, reason, evidence, and reviewed outcome alongside the automated result. \\
        \bottomrule
    \end{tabular}
\end{table}

\FloatBarrier

\subsection{Task-Specific Physical Measurements}
\label{sec:appendix-fastsim}
Section~\ref{sec:physical-evaluation} expresses success through task-dependent physical predicates. Table~\ref{tab:evaluation-physical-measurements} identifies the measurements used to instantiate them, selecting evidence that captures each interaction's required physical effect.

\begin{table}[htbp]
    \centering
    \caption{Task-specific physical measurements used to instantiate the evaluation predicates.}
    \label{tab:evaluation-physical-measurements}
    \small
    \setlength{\tabcolsep}{5pt}
    \renewcommand{\arraystretch}{1.15}
    \begin{tabular}{@{}p{0.15\textwidth}p{0.8\textwidth}@{}}
        \toprule
        \textbf{Interaction} & \textbf{Physical measurement} \\
        \midrule
        Navigation & Base position and heading relative to one candidate goal over a continuous arrival window. \\
        Placement & Source-bound receiving surface or authored container-interior geometry. \\
        Cup grasp & Active contact from both finger groups, with cup contact confined to the gripper. \\
        Fruit placement & Current plate-interior containment and support for each source fruit, updated during execution. \\
        Object flip & Stable tilt relative to the object's initial orientation. \\
        Coffee dispensing & Dispensing onset and cessation from synchronized in-cup particle-count changes. \\
        Heating & Task-declared thermal-state change accompanying device operation. \\
        \bottomrule
    \end{tabular}
\end{table}

\FloatBarrier

\section{Training Details and Method Configurations}
\label{sec:appendix-training}
This appendix gives the policy and agentic method configurations used in Section~\ref{sec:experimental-setup}.

\subsection{Policy Training Protocol}
\label{sec:appendix-training-protocol}

\paragraph{State and action representation.}
We convert FastSim Record demonstrations to LeRobot format. The 23-dimensional G2 state comprises planar base position and yaw in the robot-root frame (3), an end-effector pose in the mobile-base frame for each arm (3D position and 6D rotation), and two gripper positions. The 24-dimensional action comprises body-frame base velocities (forward, lateral, and yaw), a pose increment per arm (3D translation and 6D rotation), two gripper commands, and one auxiliary arm/base mode label. Each pose increment updates the preceding end-effector target.

\paragraph{Flow-matching objective.}
\label{sec:appendix-training-objectives}
For each demonstration action sequence $A_b$ and Gaussian noise sample $\epsilon_b$ in Equation~\ref{eq:task-training-objective}, the two policies use opposite interpolation directions. At sampled flow time $\tau_b$, the noisy input $X_b$ and target velocity $U_b$ are
\begin{equation}
    \begin{aligned}
        X_b^{\pi} &= (1-\tau_b)A_b+\tau_b\epsilon_b,
        & U_b^{\pi} &= \epsilon_b-A_b,\\
        X_b^{G} &= (1-\tau_b)\epsilon_b+\tau_b A_b,
        & U_b^{G} &= A_b-\epsilon_b,
    \end{aligned}
    \label{eq:training-flow-paths}
\end{equation}
where $\pi$ denotes \pizerofive and $G$ denotes \groot. For policy $m$, let $R_b^{(m)}=v_\theta^{(m)}(X_b^{(m)},\tau_b,c_b)-U_b^{(m)}$ be the velocity error given observation $c_b$. The binary mask $M_{bhj}^{(m)}$ selects the supervised entries across samples $b$, action steps $h$, and coordinates $j$. The continuous-action loss for each policy is the masked mean squared error
\begin{equation}
    \widehat{\mathcal{L}}_{\mathrm{FM}}^{(m)}
    = \frac{\sum_{b,h,j} M_{bhj}^{(m)} (R_{bhj}^{(m)})^2}
           {\sum_{b,h,j} M_{bhj}^{(m)} + \delta_m},
    \qquad \delta_{\pi}=10^{-8},\quad \delta_G=10^{-6}.
    \label{eq:policy-flow-loss}
\end{equation}
For \pizerofive, the mask excludes padded steps and coordinates wherever the adapter supplies padding information. Its action-token cross-entropy averages over all token positions in the minibatch, with padding contributing zero. For \groot, the mask selects the first 16 action steps and the 24 G2 action coordinates.

\subsection{Policy Inference Configuration}
\label{sec:appendix-policy-inference}

At each planning step, the policy uses the current observation to predict an action sequence by integrating its learned velocity field from noise with the explicit Euler method. The executor applies the first $K$ actions (Table~\ref{tab:training-hyperparameters}), then acquires fresh images and robot state to replan.

\noindent\begin{minipage}{\linewidth}
    \centering
    \captionsetup{type=table,position=top}
    \caption{Policy training and inference hyperparameters across the 20 JoyBench tasks.}
    \label{tab:training-hyperparameters}
    \small
    \setlength{\tabcolsep}{6pt}
    \renewcommand{\arraystretch}{1.1}
    \begin{tabular}{@{}p{0.42\textwidth}p{0.25\textwidth}p{0.27\textwidth}@{}}
        \toprule
        Hyperparameter & \pizerofive~\cite{pi2025pi05} & \groot~\cite{nvidia2026gr00t17} \\
        \midrule
        \multicolumn{3}{@{}l}{\textbf{Optimization}} \\
        Optimizer & AdamW~\cite{loshchilov2019adamw} & AdamW~\cite{loshchilov2019adamw} \\
        Peak learning rate & $2.5\times10^{-5}$ & $1.0 \times 10^{-4}$ \\
        Learning-rate schedule & Linear warmup + Cosine & Linear warmup + Cosine \\
        Warmup steps / ratio & 1,000 / 1\% & 5,000 / 5\% \\
        Weight decay & $10^{-10}$ & $10^{-5}$ \\
        Gradient clipping (global norm) & 10.0 & 1.0 \\
        \midrule
        \multicolumn{3}{@{}l}{\textbf{Training configuration}} \\
        Effective batch size & 64 & 128 \\
        Microbatch size per GPU & 4 & 4 \\
        Gradient accumulation steps & 1 & 2 \\
        Training steps & 100,000 & 100,000 \\
        Visual/language backbone & Fine-tuned & Frozen \\
        \midrule
        \multicolumn{3}{@{}l}{\textbf{Training inputs and supervision}} \\
        Input image resolution ($H\times W$) & $224\times224$ & $224\times224$ \\
        Observation history length & 1 per camera & 1 per camera \\
        Supervised action horizon & 50 & 16 \\
        Padded action width & 32 & 132 \\
        Flow time ($u\sim\mathrm{Beta}(1.5,1)$) & $\tau=0.001+0.999u$ & $\tau=0.999(1-u)$ \\
        \midrule
        \multicolumn{3}{@{}l}{\textbf{Policy inference}} \\
        Euler integration steps & 10 & 4 \\
        Predicted actions per sequence & 50 & 40 \\
        Actions executed before replanning ($K$) & 32 & 16 \\
        \bottomrule
    \end{tabular}
    \par\vspace{4pt}
\end{minipage}\par

\subsection{Agentic Method Configuration}
\label{sec:appendix-agentic-configuration}

The following details supplement the closed-loop method in Section~\ref{sec:experimental-setup}.

\paragraph{Action conventions.}
The arm-control tool exposes 14 scalars: three position coordinates, three orientation angles, and one gripper target per arm. Positions specify world-frame grasp centers in meters; angles use degrees relative to a straight-down grasp. Gripper targets range from 0 (closed) to 1 (open).

\paragraph{Context and information access.}
Each episode starts a new conversation with the task instruction and robot/tool conventions. Image and text history, tool calls, and execution feedback are retained within the episode. Measured end-effector states use the same coordinates as action targets. The model receives RGB and proprioception; depth maps, ground-truth object poses, scene-layout metadata, and evaluator internals are excluded.

\paragraph{Validation and recovery.}
The executor checks argument names, finite values, and bounds. Invalid requests receive corrective feedback; three invalid responses within a decision trigger failure. Unreachable targets prompt replanning without motion, and execution feedback reports pose errors. Corrections consume the model-call budget.

\end{document}